\pdfoutput=1

\documentclass[10pt,twocolumn,letterpaper]{article}

\usepackage[pagenumbers]{cvpr}

\IfFileExists{microtype.sty}{\usepackage{microtype}}{}

\usepackage{multirow}
\usepackage{tikz}
\usetikzlibrary{positioning,arrows.meta,fit,backgrounds,calc,shapes}
\newcommand{\method}{LinearSpec\xspace}

\newcommand{\na}{\textcolor{algray}{--}}

\definecolor{cvprblue}{rgb}{0.21,0.49,0.74}
\definecolor{algray}{gray}{0.40}
\usepackage{array}
\usepackage[pagebackref,breaklinks,colorlinks,allcolors=cvprblue]{hyperref}
\hypersetup{pdftitle={LinearSpec: Drafting from the Target's Memory for Long-Context Speculative Decoding in Hybrid Vision-Language Models},pdfauthor={Haiyu Wang, Sai Qian Zhang, Steven Li}}

\def\confName{CVPR}
\def\confYear{2027}

\title{LinearSpec: Drafting from the Target's Memory for Long-Context\\Speculative Decoding in Hybrid Vision-Language Models}

\author{Haiyu Wang$^{1,2}$\qquad Sai Qian Zhang$^{2}$\qquad Steven Li$^{1}$\\
$^{1}$Meta AI\qquad $^{2}$New York University
}

\newif\ifpubreview\pubreviewtrue
\newcommand{\supref}[1]{\cref{#1}}
\newcommand{\mainref}[1]{\cref{#1}}
\newcommand{\Mainref}[1]{\Cref{#1}}
\makeatletter\def\cvprsect#1{\cvprsection[#1]{\texorpdfstring{\hskip -1em.~}{}#1}}\def\cvprsubsect#1{\cvprsubsection[#1]{\texorpdfstring{\hskip -1em.~}{}#1}}\makeatother
\begin{document}
\maketitle
\addtocontents{toc}{\protect\setcounter{tocdepth}{-1}}
\begin{abstract}
Speculative decoding speeds up vision-language models (VLMs) without changing their outputs, but block drafters such as DFlash scale poorly with context: each keeps its own key-value (KV) cache of the prompt, which takes up GPU memory and adds prefill computation, and its acceptance falls as documents grow.
Hybrid VLMs already hold a memory of the context: the fixed-size states of their Gated DeltaNet (GDN) layers and the KV caches of a few full-attention layers.
We propose \method, a drafter that reads this memory in place instead of building its own.
Its four layers start from the target VLM's top four (three GDN layers and the last attention layer), continue the target's GDN states and attend to that attention layer's KV cache, so \method needs no KV cache or prefill of its own. An entry projection estimates the input to these layers, and a sequential GDN head conditions each draft on the earlier ones.
Trained on the same data as DFlash and DSpark (DFlash's backbone with a sequential head) and run in SGLang on Qwen3.5-4B, \method matches DFlash on short prompts. On 128K-token documents given as page images, it decodes 17\% faster than DFlash and 9\% faster than DSpark.
The gain holds for document questions about tables, charts and figures, and is small on videos without subtitles.
Without a draft KV cache, more concurrent requests fit in GPU memory. The gains carry over to Qwen3.5-2B and 9B.
\end{abstract}
    
\section{Introduction}
\label{sec:intro}

\begin{figure}[t]
  \centering
  \includegraphics[width=\linewidth]{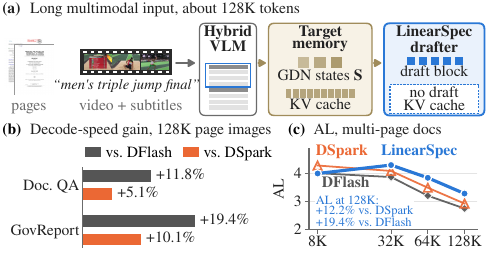}
  \vspace{-10pt}
  \caption{\textbf{\method drafts from the memory a hybrid VLM already keeps, and decodes long page-image documents faster.}
    (a)~The drafter inherits the target's top four layers (blue box) and reads its GDN states and the KV cache of its last attention layer.
    (b)~Relative decode speed of \method over each baseline on 128K-token page-image documents.
    (c)~Acceptance length (AL) on multi-page documents, whose prompts ask to quote the relevant text (\cref{sec:app:bench}): DSpark has the highest AL at 8K and \method from 32K on; labels give \method's relative AL at 128K.
    Qwen3.5-4B, drafters after the multimodal phase (\cref{sec:exp:setup}).}
  \label{fig:teaser}
  \vspace{-10pt}
\end{figure}

Vision-language models (VLMs) increasingly read long inputs: documents and subtitled videos fill tens of thousands of tokens, and each new token requires a memory-bound pass over this context.
Speculative decoding~\cite{leviathan2023fast,chen2023accelerating} reduces the number of these passes.
A small drafter proposes several tokens, and the target model verifies them in one forward pass and keeps the longest accepted prefix, so the target's output is unchanged.
Block drafters such as DFlash~\cite{chen2026dflash} and DSpark~\cite{anon2026dspark} propose a whole block in one pass and are among the fastest drafters on short prompts.

Each block drafter conditions on the prompt through its own key-value (KV) cache, prefilled over the whole context.
This cache grows with the context: in SGLang, DFlash's cache takes up 24\,KiB per token, 75\% of the target's own, and competes with the target's cache for serving memory (\cref{sec:app:serving}).
Acceptance also decays: DFlash's \emph{acceptance length} (AL), the number of tokens committed per draft-and-verify round, is 31\% lower at 128K tokens than at 8K on multi-page documents given as page images, against 18\% for \method (\cref{fig:teaser}c). Five of the six draft layers of the Qwen3.5 DFlash release attend only to the last 4,096 positions, and widening this window would make their attention computation grow with the context.
VLM drafters also lose speedup on long or high-resolution visual inputs~\cite{anon2026sparrow,anon2026multimodal}.

In a hybrid VLM, the target's own states and caches can replace this draft KV cache.
Qwen3.5~\cite{qwen2026qwen35} interleaves Gated DeltaNet (GDN) layers~\cite{yang2025gated}, which compress the past into a fixed-size recurrent state, with full-attention layers, which keep exact KV caches.
On short text, the target's next token emerges mostly in its top four layers (28--31 of 32): three GDN layers and the last attention layer (\cref{sec:observation}).
These layers read the context only through the GDN states of layers 28--30 and the KV cache of layer 31, so a drafter that inherits them only has to estimate the input of layer 28.

\begin{figure*}[t]
  \centering
  \resizebox{\textwidth}{!}{\input{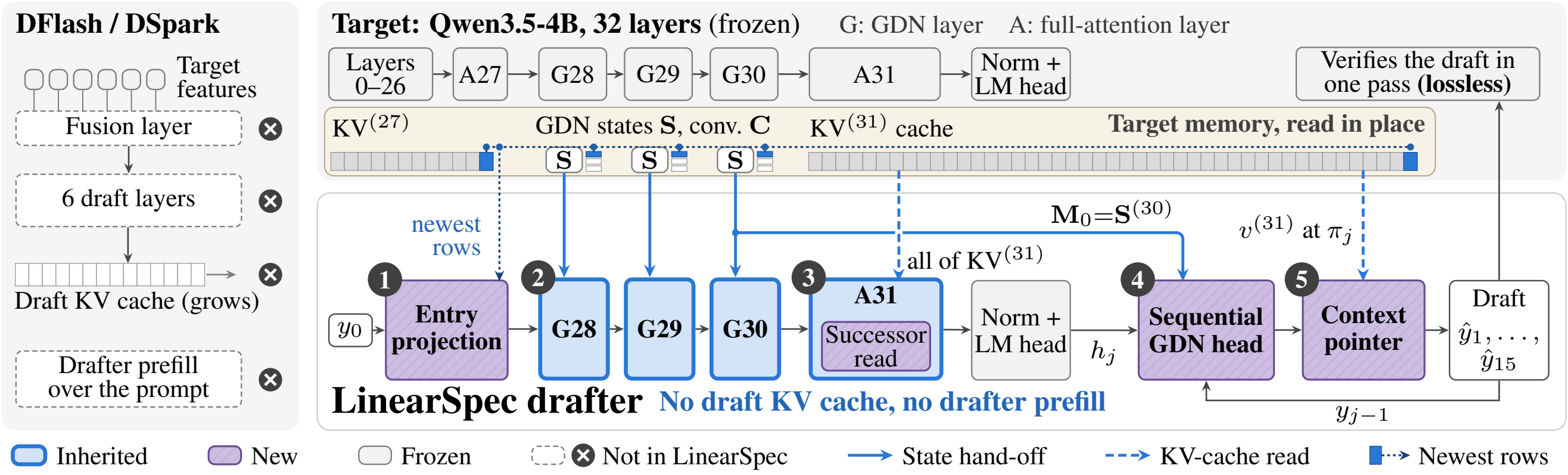}}
  \vspace{-10pt}
  \caption{\textbf{\method drafts from the target's memory and keeps no draft KV cache.}
  (1)~The entry projection maps the anchor $y_0$ and the newest cache rows, at position $a{-}1$, to the input of layer 28.
  (2)~Layers 28--30 continue the target's GDN states and convolution rows $\mathbf{C}$.
  (3)~Layer 31 reads the target's KV cache; its successor read fetches the values that follow the best-matching keys.
  (4)~The sequential GDN head starts its memory from the target's layer-30 state, $\mathbf{M}_0{=}\mathbf{S}^{(30)}$, and conditions draft $j$ on the previous token $y_{j-1}$ and the hidden state $h_j$ of slot $j$ (position $a{+}j$).
  (5)~The context pointer takes the token $s_j$ that followed the last two tokens earlier in the context and boosts its logit, using the target's layer-31 value $v^{(31)}$ at its position $\pi_j$.}
  \label{fig:arch}
  \vspace{-10pt}
\end{figure*}

We call these states and caches the target's \emph{memory} and propose \method, which reads them in place (Figs.~\ref{fig:teaser}a and~\ref{fig:arch}).
It inherits the target's top four layers, continues the GDN states and reads the layer-31 KV cache, with no draft KV cache or drafter prefill.
An \emph{entry projection} estimates the input of layer 28, a \emph{successor read} and a \emph{context pointer} fetch what followed earlier matches in context, and a sequential GDN head conditions each draft on earlier ones.

We train \method, DFlash and DSpark on the same data and measure all speeds in SGLang~\cite{zheng2024sglang}.
On Qwen3.5-4B, \method matches DFlash on short text and is faster as context grows (\cref{tab:main}). It is 17.1\% faster than DFlash and 8.6\% faster than DSpark on 128K-token page-image documents (pooled; per set in \cref{fig:teaser}b), although it is trained only on single images and text. On long text, excluding a synthetic task that asks for random strings stated far back, it is 9.0\% faster than DFlash overall and 15.7\% faster at 128K. The gain is small on videos without subtitles.
On short prompts, drafters that add a sequential head to DFlash's backbone (DSpark and DFlash+GDN head) remain faster, and \method is up to 10.1\% slower (\cref{tab:drafters}).

Our contributions are:
\begin{itemize}
  \item We propose \method, a drafter for hybrid VLMs that reads the target's memory in place (\cref{sec:method}).
  \item On Qwen3.5-2B, 4B and 9B, \method matches DFlash on short text and is faster on long inputs (\cref{sec:exp}).
  \item We show which parts of the memory the drafter uses and that its gain concentrates on tokens that depend on far context (\cref{sec:analysis}).
\end{itemize}

\section{Related Work}
\label{sec:related}

\paragraph{Trained drafters condition on the context in different ways.}
Medusa~\cite{cai2024medusa} adds parallel heads on the target's last hidden state, EAGLE~\cite{li2024eagle,li2025eagle3} drafts autoregressively over fused target features, and multi-token prediction (MTP) heads added to a frozen next-token predictor adapt poorly~\cite{mehra2025multitoken}.
DFlash~\cite{chen2026dflash} drafts a block by diffusion from its own KV cache, and DSpark~\cite{anon2026dspark} adds a sequential head.

\paragraph{Most VLM and long-context drafters shrink, not remove, the draft KV cache.}
Most VLM drafters are EAGLE-style and compress or skip visual tokens~\cite{kang2025vispec,anon2025msd,anon2025hivis}.
GLANCE~\cite{anon2026glance} and Uni-LaSpec~\cite{anon2026unilaspec} train VLM block drafters; Uni-LaSpec also targets Qwen3.5 but evaluates only images.
On 8K-resolution HR-Bench~\cite{wang2025hrbench} images, a DFlash-style drafter is no faster than autoregressive decoding (0.83--0.99$\times$) because of visual prefill and its draft KV cache~\cite{anon2026multimodal}.
Long-video methods mostly prune visual tokens~\cite{ji2025specvlm,anon2026parallelvlm}, orthogonal to \method; Sparrow~\cite{anon2026sparrow} keeps its AL, but its speedup falls from 3.30$\times$ at 0.5K to 1.82$\times$ at 25K visual tokens.
Long-text methods bound or compress the draft KV cache~\cite{sun2024triforce,chen2025magicdec,anon2026longspark,anon2026bounded} or redesign or extend standard drafters~\cite{lee2025owl,cha2025specextend}, and Windowed-MTP~\cite{anon2026windowed} adds a sliding window to native MTP on hybrid targets.

\paragraph{Prior drafters reuse either the target's KV cache or its states (\cref{tab:related}).}
On hybrids of attention and recurrent layers~\cite{gu2023mamba,dao2024transformers,yang2025gated} such as Qwen3.5~\cite{qwen2026qwen35}, prior work speeds up verification~\cite{anon2026treewy,anon2026bole,anon2026hybridspec} or drafts for other targets~\cite{choi2025mamba,anon2026superapriel}; an untrained self-drafter built from Qwen3.5-0.8B's GDN layers has under 4\% of its drafts accepted~\cite{anon2026component}.
GliDe~\cite{du2024glide} cross-attends to the target's KV cache, and LongSpec~\cite{yang2025longspec} adds a 512-token self-attention window for long contexts. An EAGLE-style drafter that reads the target's KV cache improves long-range retention but only marginally speeds up decoding~\cite{anon2026kvshot}. Gemma~4's MTP drafters~\cite{gemma2026gemma4} share the target's KV cache in all their layers, but Gemma~4 has no recurrent state.
H-Spec~\cite{anon2026hspec} and DLite~\cite{anon2026dlite} keep no draft KV cache but target dense text models: H-Spec reads the target's KV cache in place and projects its Mamba state from target hidden states, and DLite rebuilds its draft state from the latest target hidden states each round.
ReaDy~\cite{anon2026ready} feeds a hybrid target's committed GDN states into its last layer through rank-8 queries, without advancing them, and keeps a draft KV cache.
FLARE~\cite{anon2026flare} seeds block diffusion from the recurrent state but converts the target into a diffusion model.
Self-speculative methods draft with the target's lower layers or skip layers~\cite{zhang2024draft,elhoushi2024layerskip,liu2024kangaroo}. Hidden Transfer~\cite{anon2024hidden} and FIRP~\cite{anon2024firp} linearly map intermediate hidden states to future tokens and run them through the target's upper layers; \method instead fine-tunes copies of these layers on the target's memory.

\begin{table}[t]
  \centering
  \caption{\textbf{How drafters use the target's memory.} Read in place: attends to the target's cached keys and values. Cross-attn.: a new cross-attention layer over them. Read only: the state is an input but is not advanced. --: not described. Window: draft KV cache over a recent window only.}
  \vspace{-10pt}
  \label{tab:related}
  \footnotesize
  \setlength{\tabcolsep}{1.5pt}
  \begin{tabular*}{\linewidth}{@{\extracolsep{\fill}}lccc@{}}
    \toprule
    Drafter & Target's KV & Target's state & Draft KV \\
    \midrule
    DFlash, DSpark~\cite{chen2026dflash,anon2026dspark} & not read & not used & yes \\
    GliDe~\cite{du2024glide} & cross-attn. & not used & yes \\
    LongSpec~\cite{yang2025longspec} & cross-attn. & not used & window \\
    H-Spec~\cite{anon2026hspec} & read in place & not used & no \\
    Gemma~4 MTP~\cite{gemma2026gemma4} & read in place & not used & no \\
    ReaDy~\cite{anon2026ready} & \na & read only & yes \\
    \midrule
    \method & read in place & read, advanced & no \\
    \bottomrule
  \end{tabular*}
  \vspace{-10pt}
\end{table}

\section{Background}
\label{sec:background}

\paragraph{Gated DeltaNet replaces the growing KV cache with a fixed-size state.}
A GDN layer $\ell$~\cite{yang2025gated} projects its input $x^{(\ell)}_t$ at position $t$ into a query $q_t$, an L2-normalized key $k_t$, a value $v_t$ (the three after a short causal convolution), a write strength $\beta_t\in(0,1)$ and a decay $\alpha_t\in(0,1)$.
Each head's state $\mathbf{S}_t\in\mathbb{R}^{d_k\times d_v}$ (key and value head dimensions) follows the gated delta rule and is read by $q_t$:
\begin{equation}
  \mathbf{S}_t = \alpha_t\bigl(\mathbf{I}-\beta_t k_t k_t^{\top}\bigr)\mathbf{S}_{t-1} + \beta_t k_t v_t^{\top},
  \qquad
  o_t = \mathbf{S}_t^{\top} q_t .
  \label{eq:gdn}
\end{equation}
Each GDN layer also caches the last three rows of its convolution input, $\mathbf{C}_t$; neither $\mathbf{S}_t$ nor $\mathbf{C}_t$ grows with the context.

\paragraph{A hybrid VLM's memory is its GDN states and attention KV caches.}
Our target, Qwen3.5-4B~\cite{qwen2026qwen35}, has 32 layers (indexed from 0): every fourth ($\ell=3,7,\dots,31$) is full attention and the other 24 are GDN.
Each GDN layer keeps 32 value heads of $128\times128$ state, and each attention layer caches 4 KV heads of dimension 256 per token.
The \emph{anchor} $y_0$ is the last emitted token, at position $a$, which the target has not yet processed.
The target's \emph{memory} after processing positions ${<}a$ is $\{\mathbf{S}^{(\ell)}_{a-1},\mathbf{C}^{(\ell)}_{a-1}\}$ per GDN layer and $\{\mathbf{K}^{(\ell)}_{<a},\mathbf{V}^{(\ell)}_{<a}\}$ per attention layer.

\paragraph{A block drafter predicts a whole block in one pass.}
A block drafter fills $B=16$ \emph{block slots}, the anchor $y_0$ followed by $B-1$ mask tokens, and predicts the drafts $\hat y_1,\dots,\hat y_{B-1}$ in one pass.
The target verifies the block in one pass and keeps the longest draft prefix matching its greedy predictions, plus one bonus token.
The acceptance length $\tau$ (AL) counts the tokens committed per round, bonus included ($\tau\le B$).
DFlash~\cite{chen2026dflash} conditions on the context through its own \emph{draft KV cache} (\cref{fig:arch}, left): a \emph{drafter prefill} fuses the hidden states of several target layers at every prompt position, and each of its draft layers projects them into its own keys and values.

\section{Method}
\label{sec:method}

\method replaces a block drafter's draft layers and draft KV cache with the target's memory (\cref{fig:arch}).

\subsection{Reading the target's memory in place}
\label{sec:continue}\label{sec:observation}

A \emph{logit lens}~\cite{belrose2023eliciting}, the final norm and LM head applied to a layer's input, agrees with the target's next token on about 12\%, 32\% and 80\% of short-text positions at the inputs of layers 24, 28 and 31 (\cref{sec:app:lens}), so most of the agreement emerges within layers 28--31.

We therefore initialize the drafter's layers from the target's layers 28--31, fine-tune them and run them on the target's memory. These four layers, three GDN layers and attention layer 31, form one repeat of the target's layer pattern; inheriting two, five or six layers is no faster on long text (\cref{sec:app:depth}).

\paragraph{An entry projection estimates the input of layer 28.}
Slot $j$ takes position $a+j$; slot 0 holds the anchor, and slot $j\ge1$ predicts the draft $\hat y_j$, as in DFlash. The first inherited layer needs an input for every slot, but the target's layer-28 inputs $x^{(28)}_{a+j}$ are unavailable: the target has not processed the anchor, and later slots depend on tokens not yet generated. A rank-256 entry projection estimates them from what the target has already processed: \begin{gather}
  z_a = \bigl[\,e(y_0);\; k^{(27)}_{a-1};\, v^{(27)}_{a-1};\; k^{(31)}_{a-1};\, v^{(31)}_{a-1};\; c^{(28)}_{a-1};\, c^{(29)}_{a-1};\, c^{(30)}_{a-1}\,\bigr], \notag\\
  \hat x^{(28)}_{a+j} = b_j + D_j\, E\, \bar z_a, \quad j=0,\dots,B-1.
  \label{eq:lift}
\end{gather}
Here $e(y_0)$ is the anchor's token embedding, $k^{(\ell)}_{a-1}, v^{(\ell)}_{a-1}$ are the position-$(a-1)$ rows of the KV caches of attention layers 27 and 31 (keys before the rotary embedding), and $c^{(\ell)}_{a-1}$ is the newest row of each GDN layer's convolution history.
$\bar z_a$ is $z_a$ standardized with fixed statistics, the encoder $E\in\mathbb{R}^{256\times d}$ ($d$ the width of $z_a$) is shared across slots, and each slot has its own decoder $D_j\in\mathbb{R}^{H\times256}$ and bias $b_j$ ($H$ the hidden size).
We initialize the entry projection from a rank-256 factorization of a ridge regression of $x^{(28)}_{a+j}$ on $z_a$ and train it end to end with the drafter. On held-out blocks, this initialization explains 32\% of the variance of the anchor slot's input and 11\% of that of later slots.

\paragraph{The inherited layers start from the target's memory.}
Inherited GDN layers $\ell\in\{28,29,30\}$ start each block from the target's committed states, $\hat{\mathbf{S}}^{(\ell)}_{a-1} = \mathbf{S}^{(\ell)}_{a-1}$ and $\hat{\mathbf{C}}^{(\ell)}_{a-1} = \mathbf{C}^{(\ell)}_{a-1}$, and run \cref{eq:gdn} over the block.
Inherited layer 31 attends to the target's cache $\{\mathbf{K}^{(31)}_{<a},\mathbf{V}^{(31)}_{<a}\}$ and causally within the block.
Its key and value path (input norm, key and value projections, key norm) stays frozen, so the keys and values it computes for the block lie in the same space as the target's cache and continue its multimodal rotary positions.
The target's final norm and LM head turn the output of layer 31 into logits, and we write $h_j$ for the normalized hidden state of slot $j$.

\subsection{A sequential GDN head for later slots}
\label{sec:head}

The inherited layers process all slots in one pass and see only the estimated inputs of earlier slots, not the tokens drafted for them. Following DSpark~\cite{anon2026dspark}, we add a sequential head that conditions each slot on the earlier drafts. The head is a gated delta-rule memory $\mathbf{M}$ with the head layout of the target's GDN layers.
At slot $j\ge1$ it writes $u_j$, which joins the previous token $y_{j-1}$ (the anchor $y_0$, then the drafts $y_i=\hat y_i$, $i\ge1$) with $h_j$, and reads with a query from the same input:
\begin{gather}
  u_j = [\,W_e[y_{j-1}];\, h_j\,], \notag\\
  \mathbf{M}_j = \tilde\alpha_j\bigl(\mathbf{I}-\tilde\beta_j \tilde k_j \tilde k_j^{\top}\bigr)\mathbf{M}_{j-1} + \tilde\beta_j \tilde k_j \tilde v_j^{\top}, \notag\\
  r_j = W_o\,\mathrm{RMSNorm}\bigl(\mathbf{M}_j^{\top} \tilde q_j\bigr), \quad
  \lambda_j = W_{\mathrm{lm}}\,h_j + W_b\, r_j ,
  \label{eq:head}
\end{gather}
where $\tilde q_j,\tilde k_j,\tilde v_j,\tilde\beta_j,\tilde\alpha_j$ are the head's own projections of $u_j$, $W_e[\cdot]$ is a new 256-dimensional token embedding, $r_j\in\mathbb{R}^{256}$, $W_{\mathrm{lm}}$ is the target's LM head, $W_b\in\mathbb{R}^{V\times256}$ maps $r_j$ to a logit bias over the $V$-token vocabulary, and $\lambda_j$ are the logits of slot $j$.
$\mathbf{M}$ starts from the target's layer-30 state, $\mathbf{M}_0=\mathbf{S}^{(30)}_{a-1}$, which has the same layout. Its size is fixed, so each head step takes $O(1)$ time in context length.
$W_o$ starts at zero, so training starts from the drafter without the head.
Most of the head's 151M parameters are in $W_e$ and $W_b$.

\subsection{Exact context lookups}
\label{sec:pointer}

Outputs often repeat spans of the context, such as identifiers, names, numbers and table markup. Fixed-size states recall such spans poorly~\cite{arora2023zoology}, so \method adds two exact lookups.
\emph{Successor read:} inside inherited layer 31, 4 extra heads use the anchor slot's query to find the 8 context positions $p_1,\dots,p_8$ whose layer-31 keys match it best. Slot $j$ then reads the target's layer-31 values at the positions $p_n+j$ that follow each match (dropping those at or past $a$), weights them by the match scores and adds them to the attention output through a zero-initialized projection.
\emph{Context pointer:} at slot $j$, the drafter searches the context, extended by the drafts, for the latest occurrence of the bigram $(y_{j-2},y_{j-1})$, with $y_{-1}$ the token at $a-1$, and takes the token after it as the candidate $s_j$, at position $\pi_j$.
A gate $g_j\in(0,1)$, computed by an MLP from features of the match (such as its length and distance), $h_j$ and the candidate's logit, sets how much to trust $s_j$:
\begin{gather}
  r_j \leftarrow r_j + g_j\, W_p\bigl[\,W_e[s_j];\, \mathrm{RMSNorm}(v^{(31)}_{\pi_j})\,\bigr], \notag\\
  \lambda_{j,s_j} \leftarrow \lambda_{j,s_j} + g_j\,\mathrm{softplus}(\gamma),
  \label{eq:pointer}
\end{gather}
where $W_p$ is a learned projection, $\lambda_j$ in \cref{eq:head} uses the updated $r_j$, $\gamma$ is a learned scalar and $v^{(31)}_{\pi_j}$ is the target's layer-31 value at $\pi_j$ (zero if $\pi_j$ lies among the drafts).
With $W_p$ at zero and the gate nearly closed, training starts from the drafter without the pointer.
In multimodal prompts the pointer proposes only text tokens; image content reaches the drafter through layer 31 and the inherited GDN states.

\subsection{Training and serving}
\label{sec:train}

All drafters are trained with the same sampled anchors, schedule and position-weighted cross-entropy on the target's greedy tokens $y^{*}$; \method adds a small feature loss on its entry projection (\cref{sec:loss}).
Besides layer 31's key and value path, the token embedding, final norm and LM head stay frozen, and the inherited layers train at $0.1\times$ the learning rate of the new modules.

\paragraph{At inference, the drafter reads the target's memory but never writes it.}
Only the target prefills the prompt. Per round, layers 28--30 advance scratch copies of the target's states and convolution histories, layer 31 reads the target's KV cache in place, and the head drafts in 15 steps (\cref{eq:head,eq:pointer}).
The target keeps the states and KV rows of accepted tokens, so a prefix-cache hit restores everything the drafter reads.
The drafter's GPU footprint does not grow with the context, but the compute of layer 31, the successor read and the bigram scan does (round times: \cref{sec:exp:speed}).

\section{Experiments}
\label{sec:exp}

\begin{table*}[t]
\centering
\caption{\textbf{\method matches DFlash on short inputs and is faster on long inputs.} Spd.: speedup ($\times$) over autoregressive decoding, best in bold; AL in gray. $\Delta_{\text{DF}}$: relative decode speed over DFlash (\%). Drafters after the multimodal phase for single images and long multimodal, before it otherwise. Length rows include synthetic retrieval. Per length: \cref{tab:longtext} (4B) and \cref{tab:family} (no synth., all targets). On 2B, Video-MME and long-multimodal All have 55 and 215 prompts. 9B vs.\ DSpark: \supref{tab:ci,tab:family}.}
\vspace{-10pt}
\label{tab:main}
\footnotesize
\begin{tabular*}{\textwidth}{@{}l@{\hspace{6pt}}r@{\extracolsep{\fill}\hspace{6pt}}r@{\extracolsep{0pt}\hspace{3pt}}>{\color{algray}}r@{\hspace{8pt}}r@{\hspace{3pt}}>{\color{algray}}r@{\hspace{8pt}}r@{\hspace{3pt}}>{\color{algray}}r@{\hspace{7pt}}r@{\extracolsep{\fill}\hspace{6pt}}r@{\extracolsep{0pt}\hspace{3pt}}>{\color{algray}}r@{\hspace{8pt}}r@{\hspace{3pt}}>{\color{algray}}r@{\hspace{8pt}}r@{\hspace{3pt}}>{\color{algray}}r@{\hspace{7pt}}r@{\extracolsep{\fill}\hspace{6pt}}r@{\extracolsep{0pt}\hspace{3pt}}>{\color{algray}}r@{\hspace{8pt}}r@{\hspace{3pt}}>{\color{algray}}r@{\hspace{7pt}}r@{}}
\toprule
& & \multicolumn{7}{c}{Qwen3.5-4B} & \multicolumn{7}{c}{Qwen3.5-2B} & \multicolumn{5}{c}{Qwen3.5-9B} \\
\cmidrule(lr){3-9}\cmidrule(lr){10-16}\cmidrule(l){17-21}
& & \multicolumn{2}{c}{DFlash} & \multicolumn{2}{c}{DSpark} & \multicolumn{2}{c}{\makebox[0pt]{\method}} & & \multicolumn{2}{c}{DFlash} & \multicolumn{2}{c}{DSpark} & \multicolumn{2}{c}{\makebox[0pt]{\method}} & & \multicolumn{2}{c}{DFlash} & \multicolumn{2}{c}{\makebox[0pt]{\method}} & \\
\cmidrule(lr){3-4}\cmidrule(lr){5-6}\cmidrule(lr){7-8}\cmidrule(lr){10-11}\cmidrule(lr){12-13}\cmidrule(lr){14-15}\cmidrule(lr){17-18}\cmidrule(lr){19-20}
Set & $n$ & Spd. & AL & Spd. & AL & Spd. & AL & $\Delta_{\text{DF}}$ & Spd. & AL & Spd. & AL & Spd. & AL & $\Delta_{\text{DF}}$ & Spd. & AL & Spd. & AL & $\Delta_{\text{DF}}$ \\
\midrule
\multicolumn{21}{@{}l}{\emph{Short inputs}} \\
\quad Short text & 150 & 3.79 & 6.42 & \textbf{4.13} & 7.14 & 3.81 & 6.54 & $+0.6$ & 3.73 & 7.56 & \textbf{4.00} & 8.41 & 3.82 & 7.88 & $+2.4$ & 4.41 & 6.42 & \textbf{4.49} & 6.52 & $+1.8$ \\
\quad Single images & 324 & 2.00 & 3.05 & \textbf{2.12} & 3.29 & 1.99 & 3.08 & $-0.7$ & 1.86 & 3.03 & \textbf{1.95} & 3.31 & 1.83 & 3.06 & $-1.4$ & 2.25 & 3.12 & \textbf{2.31} & 3.20 & $+2.5$ \\
\addlinespace[2pt]
\multicolumn{21}{@{}l}{\emph{Long text}} \\
\quad 8K & 70 & 2.52 & 4.27 & 2.60 & 4.50 & \textbf{2.63} & 4.49 & $+4.2$ & 2.64 & 5.37 & \textbf{2.71} & 5.72 & 2.67 & 5.50 & $+1.3$ & 2.94 & 4.29 & \textbf{3.00} & 4.35 & $+2.3$ \\
\quad 32K & 70 & 2.33 & 3.89 & 2.45 & 4.18 & \textbf{2.67} & 4.49 & $+14.7$ & 2.42 & 4.87 & 2.48 & 5.17 & \textbf{2.94} & 5.98 & $+21.7$ & 2.83 & 4.13 & \textbf{3.29} & 4.77 & $+16.1$ \\
\quad 128K & 70 & 2.33 & 3.75 & 2.36 & 3.86 & \textbf{3.00} & 4.85 & $+28.7$ & 2.19 & 4.28 & 2.24 & 4.50 & \textbf{3.18} & 6.16 & $+45.6$ & 2.54 & 3.67 & \textbf{3.35} & 4.81 & $+32.1$ \\
\quad All (5 lengths) & 350 & 2.37 & 3.95 & 2.47 & 4.19 & \textbf{2.77} & 4.62 & $+16.9$ & 2.40 & 4.84 & 2.46 & 5.12 & \textbf{2.97} & 5.94 & $+23.6$ & 2.76 & 4.03 & \textbf{3.21} & 4.63 & $+16.2$ \\
\quad No synth.\ retrieval & 300 & 2.40 & 3.98 & 2.51 & 4.25 & \textbf{2.62} & 4.35 & $+9.0$ & 2.48 & 4.97 & 2.53 & 5.26 & \textbf{2.81} & 5.62 & $+13.4$ & 2.78 & 4.04 & \textbf{3.03} & 4.37 & $+9.1$ \\ %
\addlinespace[2pt]
\multicolumn{21}{@{}l}{\emph{Long multimodal (128K)}} \\
\quad Doc.\ QA & 100 & 2.64 & 3.84 & 2.81 & 4.15 & \textbf{2.95} & 4.32 & $+11.8$ & 2.07 & 3.46 & 2.13 & 3.69 & \textbf{2.33} & 3.94 & $+12.8$ & 2.41 & 3.39 & \textbf{2.94} & 4.11 & $+21.9$ \\
\quad GovReport & 60 & 1.98 & 2.93 & 2.14 & 3.23 & \textbf{2.36} & 3.51 & $+19.4$ & 1.37 & 2.31 & 1.45 & 2.52 & \textbf{1.63} & 2.72 & $+18.6$ & 2.05 & 2.85 & \textbf{2.38} & 3.30 & $+16.5$ \\
\quad Video-MME & 56 & 2.12 & 3.21 & 2.24 & 3.45 & \textbf{2.42} & 3.74 & $+14.4$ & 1.72 & 2.91 & 1.77 & 3.08 & \textbf{1.86} & 3.23 & $+8.2$ & 2.10 & 2.92 & \textbf{2.34} & 3.28 & $+11.6$ \\
\quad All & 216 & 2.13 & 3.19 & 2.27 & 3.46 & \textbf{2.46} & 3.73 & $+15.4$ & 1.71 & 2.89 & 1.78 & 3.08 & \textbf{1.90} & 3.26 & $+10.9$ & 2.10 & 2.93 & \textbf{2.40} & 3.36 & $+14.3$ \\
\bottomrule
\end{tabular*}
\vspace{-10pt}
\end{table*}

\subsection{Setup}
\label{sec:exp:setup}

\paragraph{Training.}
\method has 617M trainable parameters, and each frozen target generates its own training responses. %
Training uses 1.2M public prompts of math, code, chat, STEM and long documents (\cref{tab:assets}), deduplicated within the mix and against the evaluation sets (\cref{sec:app:dedup}). %
Our main drafters follow the same three phases: a short phase on 8K-token sequences, a long phase at up to 40K tokens, and a multimodal phase on single images mixed with replayed text (\cref{sec:details}). %
The training data contain no video or multi-page documents.
\label{sec:exp:data}

\paragraph{Baselines.}
\emph{DFlash}~\cite{chen2026dflash} (634M, \cref{sec:background}) is retrained on our data and recipe, and ``DFlash'' alone refers to it. After the multimodal phase, it is a VLM drafter like GLANCE~\cite{anon2026glance}. \emph{DFlash (released)} is the authors' Qwen3.5-4B checkpoint. \emph{DFlash (full attn.\@)} lets all six draft layers see the whole context. \emph{DSpark}~\cite{anon2026dspark} (762M) is our reimplementation, DFlash's backbone with DSpark's head (\cref{sec:app:baselines}). \emph{DFlash+GDN head} (786M) adds our GDN head, without the pointer, to DFlash. All trained baselines share \method's training data, order, schedule and fused kernels. Four differences remain: our DSpark omits DSpark's total-variation loss and confidence head; \method's head reads its logit bias from an fp8 table and our DSpark's from a bf16 table; on multimodal inputs DFlash-based drafters use 1D positions, as in DFlash, while \method's inherited layers use the target's multimodal rotary positions; and DFlash (full attn.\@) retrains only the long phase.

\paragraph{Serving.}
All speeds are measured in SGLang 0.5.21 on one A100 80GB GPU per server, with CUDA graphs on and prefix cache off, at batch size 1 with greedy decoding unless noted (\cref{sec:settings}). \method and the baseline run concurrently on one node with GPUs swapped between runs, and drafts are verified as one chain (tree verification in \cref{sec:tree}; fused draft kernels in \cref{sec:app:impl}).

\paragraph{Metrics.}
\emph{Decode speed} is the total number of output tokens after the first divided by the total decode time over all prompts of a set (prefill excluded), and \emph{speedup} is decode speed over autoregressive decoding of the target. \emph{Relative decode speed} is \method/baseline$\,-\,1$ in decode speed, averaged geometrically over runs (positive: \method faster), and \emph{relative AL} is the same ratio of ALs. 95\% confidence intervals from a paired bootstrap over prompts are in \cref{tab:ci}. Each drafter at 1.2M prompts is trained with one seed; ablations use a 75K-prompt subset.

\paragraph{Benchmarks.}
\emph{Long multimodal} has 216 prompts at 128K tokens: document QA from MMLongBench~\cite{wang2025mmlongbench} (100) and GovReport~\cite{huang2021efficient} reports (60), both as page images, and dialogue summaries of Video-MME~\cite{fu2024video} long videos with subtitles (56). A separate set of \emph{multi-page documents}, 32 at each of 8K, 32K, 64K and 128K, is used in the analyses, and further long-video sets are in \cref{sec:app:longmm}. \emph{Long text} has 350 prompts in 7 families~\cite{bai2024longbench,bogomolov2024long,ding2023enhancing,hsieh2024ruler}, 70 at each of 8K, 16K, 32K, 64K and 128K tokens; one family, \emph{synthetic retrieval}, asks for a random string stated once far back. Some analyses use a fixed 105-prompt subset, 5 per family at 8K, 32K and 128K. \emph{Agents} has 288 coding-agent, tool-calling and web-browsing prompts~\cite{badertdinov2025swerebench,prabhakar2025apigen,chen2025browsecompplus} at 8K to 128K tokens, 216 of them at 32K or more. \emph{Short text} has 150 math, code and chat turns~\cite{cobbe2021training,hendrycks2021measuring,chen2021evaluating,austin2021program,zheng2023judging} for speed and AL in \cref{tab:main}, and the \emph{short-prompt AL set} has 1,263 prompts for AL in the analyses. \emph{Single images} has four standard sets~\cite{yu2024mmvet,hudson2019gqa,gurari2018vizwiz,fu2023mme} with 324 prompts (\cref{sec:app:bench}).

\begin{table*}[t]
\centering
\caption{\textbf{Over the long-input sets, \method is the fastest drafter.} Relative decode speed (Spd.\@) and relative AL of \method over each drafter (\%), Qwen3.5-4B. Sets and drafter phases as in \cref{tab:main}. Params: trainable parameters. No synth.: without synthetic retrieval. \na: not measured here; DFlash (full attn.\@) after the multimodal phase: \cref{sec:app:fullattnmm}.}
\vspace{-10pt}
\label{tab:drafters}
\footnotesize
\begin{tabular*}{\textwidth}{@{}l@{\hspace{6pt}}r@{\extracolsep{\fill}\hspace{10pt}}w{r}{21pt}@{\extracolsep{0pt}\hspace{5pt}}>{\color{algray}}w{r}{21pt}@{\extracolsep{\fill}\hspace{10pt}}w{r}{21pt}@{\extracolsep{0pt}\hspace{5pt}}>{\color{algray}}w{r}{21pt}@{\extracolsep{\fill}\hspace{10pt}}w{r}{21pt}@{\extracolsep{0pt}\hspace{5pt}}>{\color{algray}}w{r}{21pt}@{\extracolsep{\fill}\hspace{10pt}}w{r}{21pt}@{\extracolsep{0pt}\hspace{5pt}}>{\color{algray}}w{r}{21pt}@{\extracolsep{\fill}\hspace{10pt}}w{r}{21pt}@{\extracolsep{0pt}\hspace{5pt}}>{\color{algray}}w{r}{21pt}@{}}
\toprule
& & \multicolumn{2}{c}{Short text} & \multicolumn{4}{c}{Long text} & \multicolumn{2}{c}{\makebox[0pt]{Long multimodal}} & \multicolumn{2}{c}{Agents} \\
\cmidrule(lr){3-4}\cmidrule(lr){5-8}\cmidrule(lr){9-10}\cmidrule(l){11-12}
& & \multicolumn{2}{c}{(150)} & \multicolumn{2}{c}{\makebox[0pt]{no synth.\ (300)}} & \multicolumn{2}{c}{all (350)} & \multicolumn{2}{c}{128K (216)} & \multicolumn{2}{c}{${\geq}$32K (216)} \\
\cmidrule(lr){5-6}\cmidrule(lr){7-8}
Drafter & Params & Spd. & AL & Spd. & AL & Spd. & AL & Spd. & AL & Spd. & AL \\
\midrule
\method & 617M & \multicolumn{10}{c}{\textcolor{algray}{reference}} \\
DFlash & 634M & $+0.6$ & $+1.9$ & $+9.0$ & $+9.3$ & $+16.9$ & $+16.9$ & $+15.4$ & $+16.8$ & $+20.0$ & $+20.3$ \\
DFlash (released) & 634M & $+1.2$ & $+2.6$ & $+13.5$ & $+14.6$ & $+22.5$ & $+23.4$ & $+26.5$ & $+28.3$ & $+39.1$ & $+39.5$ \\
DFlash (full attn.\@) & 634M & $+0.1$ & $+1.3$ & $+23.5$ & $+10.9$ & $+31.1$ & $+17.2$ & \multicolumn{2}{c}{\na} & $+55.7$ & $+35.9$ \\
DFlash+GDN head & 786M & $-10.1$ & $-11.8$ & $+3.8$ & $+0.9$ & $+11.8$ & $+8.4$ & $+6.6$ & $+5.4$ & $+19.5$ & $+16.3$ \\
DSpark & 762M & $-7.8$ & $-8.4$ & $+4.2$ & $+2.5$ & $+12.2$ & $+10.1$ & $+8.2$ & $+7.9$ & $+19.1$ & $+17.5$ \\
\bottomrule
\end{tabular*}
\vspace{-10pt}
\end{table*}

\subsection{Main results}
\label{sec:exp:main}

\paragraph{\method decodes long page-image documents faster.}
\label{sec:exp:longmm}
After the multimodal phase, \method is 17.1\% faster than DFlash and 8.6\% faster than DSpark on the 160 page-image documents of document QA and GovReport (\cref{tab:ci}). Document QA and the Video-MME summaries ask for verbatim quotes; without that request, the lead over DFlash rises to 20\% on document QA and falls to 2\% on Video-MME (\cref{sec:app:quote}). On long videos without subtitles the gain is 2--6\%, and the 2.4\% on Video-MME long is not significant (\cref{tab:longmm}; \cref{sec:visual}).

\paragraph{On long text and agents the gain grows with context.}
\label{sec:exp:longtext}\label{sec:exp:scaling}
On the 300 long-text prompts without synthetic retrieval, \method is 9.0\% faster than DFlash and 4.2\% faster than DSpark, and its lead grows to 15.7\% and 13.8\% at 128K (\cref{tab:family}). On them, its AL rises 9\% from 8K to 128K, while DFlash's falls by 4\% and DSpark's by 6\% (\cref{fig:posdecay}b). On synthetic retrieval, which stress-tests copying from far context, \method is 181\% faster than DFlash. On the 216 agent prompts at 32K or more, it is 20.0\% faster than DFlash, against 13.9\% over all 288.

\paragraph{The pattern holds on 2B and 9B.}
\label{sec:exp:2b}
On Qwen3.5-2B, \method inherits layers 20--23 (388M) and DFlash has six draft layers (386M), both trained with the 4B recipe.
On long text without synthetic retrieval, \method is 13.4\% faster than DFlash and 10.7\% faster than DSpark, and 26.3\% and 22.7\% faster at 128K (\cref{tab:family}), a steeper rise with context than on 4B; its multimodal gain is smaller than on 4B overall (\cref{tab:main}).
On Qwen3.5-9B, it is 9.1\% faster than DFlash on long text without synthetic retrieval and 19.6\% at 128K (\cref{tab:family}).

\paragraph{Outputs follow the target's greedy decoding, and the lead holds under sampling.}
\label{sec:exp:lossless}
Verification commits the target's greedy token, but batched bf16 verification can flip near-tied choices, as in autoregressive decoding, so we time each drafter on its own outputs (\cref{sec:app:lossless}). At temperature 1, with lossless rejection sampling, \method is 9.7\% faster than DFlash on the 350 long-text prompts and 9.2\% faster on the 216 long multimodal prompts, and the two tie on short text (\cref{sec:app:t1}).

\subsection{Comparison with other drafters}
\label{sec:exp:drafters}

\paragraph{On short text \method matches DFlash, and DSpark and DFlash+GDN head are faster.}
\label{sec:exp:short}
On short inputs, where DFlash's windows cover almost all of the context, \method is 7.8\% and 10.1\% slower than DSpark and DFlash+GDN head (\cref{tab:drafters}). At long context the order reverses: \method is 3.8\% faster than DFlash+GDN head on long text without synthetic retrieval and 6.6\% faster on long multimodal inputs (\cref{tab:drafters}).

\paragraph{Prompt lookup and stock-SGLang drafters leave the long-input lead.}
We add prompt lookup~\cite{saxena2023prompt} to DFlash and DSpark: when its continuation matches the first three or more draft tokens, it replaces the rest of the draft, a rule chosen after a simpler one lost AL (\cref{sec:app:copy}); it changes their own speed by $-5$ to $+4\%$. On all three targets \method stays faster than every augmented baseline on long text, by 10.6--21.9\% (6.1--16.2\% without synthetic retrieval), and on long multimodal prompts, by 10.1--17.7\%; on these long inputs it decodes 1.9--2.3$\times$ as fast as SGLang's n-gram drafter. On long text it is also faster than EAGLE-3~\cite{li2025eagle3} and Qwen3.5's built-in MTP head, which run stock SGLang code without our fused kernels (\cref{tab:stockref}).

\paragraph{Full attention in the drafter loses AL with context.}
DFlash (full attn.\@) accepts more tokens than \method at 8K, where \method is 4.7\% slower, but its AL falls 32\% by 128K, against 12\% for DFlash, on all 350 long-text prompts (\cref{sec:app:longtext}). Its rounds also lengthen with the context.

\subsection{Serving efficiency}
\label{sec:exp:memory}

\paragraph{Without a draft KV cache, more requests run at once.}
In SGLang, \method's KV-cache pool holds 72.0\% more tokens than DFlash's and 73.4\% more than DSpark's, because SGLang stores all six draft layers of DFlash and DSpark at full length (\cref{tab:efficiency}). At full load, \method therefore runs 29 text requests at once against 16--17 for the baselines, and the mean time to first token falls by more than half on text (\cref{tab:serving}). Serving throughput rises less, by 7.7--14.6\% on text and 0.6--6.6\% on multimodal prompts against a batched DFlash matching fused DFlash's batch-1 speed, because the GPU is already compute-bound at full load (\cref{sec:app:serving}). At batch size 1, the time to first token dominates the wall-clock time of a 128K-token multimodal request, and the total time is 2.0\% shorter than with DFlash (\cref{sec:app:e2e}).

\paragraph{Round times are close to DFlash's and DSpark's, so the speed gain over them follows the AL gain.}
\label{sec:exp:speed}
Verification takes about three quarters of every drafter's round, and on long text \method's rounds are as long as DFlash's and about 1\% shorter than DSpark's (\cref{tab:roundsplit}).

\section{Analysis}
\label{sec:analysis}

\subsection{Where the long-context gain lies}
\label{sec:lead}

Unless noted, we compare the AL of \method and DFlash before the multimodal phase.
To split AL by token type, each committed token is assigned $1/\tau$ of its round, and the AL of a token set is its size divided by the sum of its tokens' shares.

\begin{figure*}[t]
  \centering
  \includegraphics[width=\textwidth]{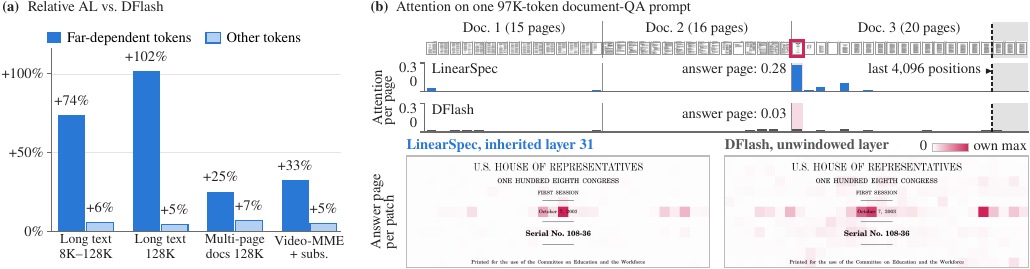}
  \vspace{-10pt}
  \caption{\textbf{The gain concentrates on far-dependent tokens, and inherited layer 31 attends to the far answer page.}
  (a)~Relative AL of \method over DFlash on far-dependent and other tokens, drafters before the multimodal phase; Video-MME + subs.: 128-frame quote-summary set.
  (b)~Attention on a 97K-token prompt of the 128K document-QA set, drafters after the multimodal phase. Top: attention per page, averaged over heads and the six far-dependent answer tokens; red frame: answer page. Bottom: attention per patch around the answer line, each map scaled to its own maximum (\method's maximum is about 40 times DFlash's).}
  \label{fig:attn}
  \vspace{-10pt}
\end{figure*}

\paragraph{The gain follows far-dependent tokens.}
An output token is \emph{far-dependent} if the target's probability for it at least halves when the context more than 4,096 positions back is removed. These positions lie outside the window of five of DFlash's six draft layers; we call the sixth its unwindowed layer.
On 140 long-text prompts (4 per family and length; \cref{sec:app:bench}), \method's AL gain over DFlash is $+73.6\%$ on far-dependent tokens and $+5.5\%$ on the rest; the same pattern holds on 128K-token text and documents and on 128-frame subtitled videos (\cref{fig:attn}a).
At 128K, far-dependent tokens account for about 90\% of the long-text AL gain, and about 20\% of them repeat a span of far context. The share of far-dependent tokens in the output grows with context, as does the gain.

\paragraph{The trained drafter uses both parts of the target's memory.}
Zeroing the inherited GDN states or replacing them with another prompt's lowers \method's AL on every set we test, with the pointer disabled (\cref{tab:interv}) or enabled. With it enabled, another prompt's states lower AL on short text by 28.3\%, and zeroing the states lowers the AL and decode speed of the drafter after the multimodal phase by 9.2\% and 9.0\% on the 216 long multimodal prompts (\cref{sec:app:interv}).
Limiting layer 31 and its successor read to the last 4,096 positions lowers AL more than zeroing the states, and turns \method's AL gain over DFlash on 128K-token multi-page documents (before the multimodal phase) from $+13.1\%$ into $-4.5\%$. Retraining at 75K prompts without the states or with layer 31 windowed slows the drafter by only 3--6\% on long text (\cref{sec:app:retrain}), so the test-time drops show reliance, not necessity. A 75K control that keeps only the in-place read of the target's layer-31 KV cache (states zeroed, layers 28--31 randomly initialized) is 8--10\% slower than \method in each of two seeds on the 90 prompts of the 105-prompt long-text subset outside synthetic retrieval. Retraining without the inherited weights and the states thus removes about half of \method's 20.8--21.1\% lead over the 75K DFlash. The other half comes from the head together with the in-place read, the successor read and the pointer, which no baseline in \cref{tab:main,tab:drafters} has. At 75K prompts, adding the successor read and the pointer to DFlash+GDN head closes about a fifth of its gap to \method (\cref{sec:app:equipped}).

\begin{table}[t]
  \centering
  \caption{\textbf{Removing either part of the target's memory at test time lowers \method's AL.}
  Change in AL (\%), pointer disabled. Another prompt's states: 102 of the 105 prompts. \na: not measured.}
  \vspace{-10pt}
  \label{tab:interv}
  \footnotesize
  \setlength{\tabcolsep}{4pt}
  \begin{tabular*}{\linewidth}{@{\extracolsep{\fill}}lcc@{}}
    \toprule
    & Long text & Multi-page docs \\
    Intervention & (105) & 128K (32) \\
    \midrule
    \emph{States:} zeroed & $-9.1$ & $-7.6$ \\
    \emph{States:} another prompt's & $-14.9$ & \na \\
    \emph{Layer-31 KV:} last 4,096 only & $-22.0$ & $-15.5$ \\
    \emph{Layer-31 KV:} images removed & \na & $-18.0$ \\
    \bottomrule
  \end{tabular*}
  \vspace{-10pt}
\end{table}

\subsection{Which visual inputs need far reading}
\label{sec:visual}
\paragraph{Layer 31 reads the page that holds the answer.}
Removing the page images' keys and values from the cache that layer 31 (or DFlash's draft layers) reads, while the GDN states still carry them, lowers \method's AL on multi-page documents by 18.0\% (\cref{tab:interv}) and DFlash's by 4.2\%, turning \method's gain into $-3.2\%$ (\cref{sec:app:interv}). On the 32 multi-page documents at 128K, layer 31 of \method after the multimodal phase puts 17\% of its attention for far-dependent tokens on the answer page, more than the target's own layer 31 (11\%) and DFlash's unwindowed layer (3\%); in \cref{fig:attn}b \method's share is 0.28 and DFlash's 0.03. \method also picks the same top page as the target's layer 31 for 79\% of these tokens (\cref{sec:app:tgtattn}). DFlash's layer puts more mass beyond 4,096 positions (66\% vs.\ 54\%) but spreads it over all pages.

\paragraph{The gain holds when the evidence is a table, chart or figure.}
In decode speed after the multimodal phase, \method is 14.7\% faster than DFlash and 8.7\% faster than DSpark on the 58 of the 100 document-QA questions whose labeled evidence~\cite{ma2024mmlongbench,deng2024longdocurl} is a table, chart or figure, and 28.6\% and 19.7\% faster on the 20 SlideVQA~\cite{tanaka2023slidevqa} slide-deck questions. On the 22 questions with only text or layout evidence it is 3.9\% slower than DFlash, owing to one prompt on which DFlash runs to the token cap; the difference between the groups is not significant (\cref{sec:app:docsplit}).

\paragraph{The drafters read little from far video frames.}
Removing the frames of Video-MME long videos (128 frames) reduces each drafter's AL by under 2\% (\cref{sec:app:interv}).

\subsection{Design ablations}
\label{sec:ablations}

\begin{table}[t]
  \centering
  \caption{\textbf{Replacing DFlash's draft layers and cache gives most of the long-text gain, and the GDN head adds the short-text gain.}
  75K rows: seed 0 (three-seed spread: \cref{sec:dataeff} (AL), \cref{sec:app:retrain} (speed)); the first step includes the successor read; Total: direct paired runs; Random-init.\ 28--31: vs.\ \method. AL: short-prompt AL set. Speed: short text and all 350 long-text prompts. $\Delta$: change in \% ($+$: better). DFlash+GDN head speed: derived from \cref{tab:drafters}.}
  \vspace{-10pt}
  \label{tab:roadmap}
  \footnotesize
  \setlength{\tabcolsep}{3.5pt}
  \begin{tabular*}{\linewidth}{@{\extracolsep{\fill}}lrrrrr@{}}
    \toprule
    & & \multicolumn{2}{c}{AL} & \multicolumn{2}{c}{$\Delta$Speed} \\
    \cmidrule(lr){3-4}\cmidrule(l){5-6}
    Design step & Params & abs. & $\Delta$ & Short & Long \\
    \midrule
    \multicolumn{6}{@{}l}{\emph{75K training prompts, each row vs.\ the row above}} \\
    DFlash & 634M & 3.84 & \multicolumn{3}{c}{\textcolor{algray}{reference}} \\
    \quad $\to$ inherited + entry proj. & 465M & 3.81 & $-0.7$ & $-3.1$ & $+23.9$ \\
    \quad + GDN head & 616M & 4.10 & $+7.5$ & $+5.3$ & $+1.4$ \\
    \quad + pointer (= \method) & 617M & 4.14 & $+1.0$ & $+0.0$ & $+2.5$ \\
    \midrule
    Total vs.\ DFlash & & & $+7.8$ & $+2.4$ & $+28.8$ \\
    Random-init.\ 28--31 & 617M & 4.08 & $-1.5$ & $-1.5$ & $-5.3$ \\
    \midrule
    \multicolumn{6}{@{}l}{\emph{1.2M training prompts, each drafter vs.\ DFlash}} \\
    DFlash & 634M & 4.82 & \multicolumn{3}{c}{\textcolor{algray}{reference}} \\
    Inherited + entry proj. & 465M & 4.43 & $-8.2$ & $-8.4$ & $+12.4$ \\
    DFlash+GDN head & 786M & 5.11 & $+6.0$ & $+11.9$ & $+4.6$ \\
    \method & 617M & 4.80 & $-0.6$ & $+0.6$ & $+16.9$ \\
    \bottomrule
  \end{tabular*}
  \vspace{-10pt}
\end{table}

\paragraph{Replacing DFlash's draft layers and cache gives most of the long-text gain.}
\Cref{tab:roadmap} builds \method from DFlash at 75K training prompts. Replacing DFlash's draft layers and cache with the entry projection, inherited layers and successor read keeps the short-prompt AL and gives most of the long-text gain. The head then adds the short-text gain; our GDN head is slightly faster than DSpark's on the same backbone on text and single images, with no significant difference on the long multimodal sets (\cref{sec:app:headabl}).\label{sec:roadmap}
Inheriting the target's weights is only part of this gain: with layers 28--31 randomly initialized (states kept), the drafter is slower on long text. At 1.2M prompts the inherited layers alone are faster than DFlash on long text but slower on short text, a gap that the head and pointer close. On the long multimodal sets the head and pointer raise decode speed by 7--10\% (\cref{sec:app:headabl}). After one epoch of the short phase, at 15\% of DFlash's total drafter training FLOPs, \method already exceeds DFlash's final long-text AL (\cref{sec:dataeff}).

\paragraph{The trained drafter uses the successor read.}
Turning off the successor read at test time lowers \method's AL by 6\% on the short-prompt AL set, 15\% on long text and 9\% on long multimodal prompts, and its decode speed by a similar amount (\cref{sec:app:pointer}). Retrained without it at 75K prompts, the drafter keeps its short-text speed, and on the 90 long-text prompts of \cref{sec:lead} it is 10.1\% slower than \method and 9.3\% faster than DFlash (\cref{sec:app:retrain}).

\paragraph{The pointer helps slightly on long inputs.}
The pointer adds about 0.4\% to round time. At 75K prompts it leaves short text unchanged and speeds up long text by 2.5\%, which is not significant (\cref{tab:roadmap}). After the multimodal phase it raises decode speed by 2.0\% over all our multimodal sets (\cref{sec:app:pointer}), and without it \method is still 13.5\% faster than DFlash on the 216 long multimodal prompts.

\section{Conclusion}
\label{sec:conclusion}

\method drafts from a hybrid VLM's own memory, so it needs no draft KV cache and its acceptance decays less with context than that of drafters with their own cache.
We will release the checkpoints and training and evaluation code.

\paragraph{Limitations.}
\method needs a hybrid target with a full-attention layer among its top layers; we test only Qwen3.5 (2B--9B) on A100 GPUs in SGLang and report decode speed at batch size 1. DSpark and DFlash+GDN head are faster on short text, and DSpark also on single images.

\section*{LLM Usage Statement}
We used Claude (Anthropic), a large language model, through the coding assistant Claude Code, throughout this work.
\emph{Writing:} drafting, editing and condensing the text of all sections, captions and the appendix, including grammar and wording.
\emph{Figures and tables:} writing the plotting scripts and the \LaTeX{} tables from our measured results.
\emph{Code and experiments:} writing and debugging parts of the training, serving and evaluation code and the analysis scripts, and preparing and monitoring experiment jobs.
 \emph{Related work:} searching for related literature and checking citations; the authors verified every reference.
The research ideas and questions are the authors' own, and apart from the studied target models, which regenerate the training responses, no other generative AI tools were used. All reported numbers come from our own runs. The authors reviewed all text, code and results and take full responsibility for the content.

{
    \small
    \bibliographystyle{ieeenat_fullname}
    \bibliography{main}

\begin{thebibliography}{93}
\providecommand{\natexlab}[1]{#1}
\providecommand{\url}[1]{\texttt{#1}}
\expandafter\ifx\csname urlstyle\endcsname\relax
  \providecommand{\doi}[1]{doi: #1}\else
  \providecommand{\doi}{doi: \begingroup \urlstyle{rm}\Url}\fi

\bibitem[Abramovich et~al.(2026)Abramovich, Ashkenazi, Putterman, Chislett,
  Mitra, Rouhani, Zilberstein, and Geifman]{abramovich2026speedbench}
Talor Abramovich, Maor Ashkenazi, Izzy Putterman, Benjamin Chislett, Tiyasa
  Mitra, Bita~Darvish Rouhani, Ran Zilberstein, and Yonatan Geifman.
\newblock {SPEED-Bench}: A unified and diverse benchmark for speculative
  decoding.
\newblock In \emph{International Conference on Machine Learning (ICML)}, 2026.

\bibitem[Arora et~al.(2024)Arora, Eyuboglu, Timalsina, Johnson, Poli, Zou,
  Rudra, and R{\'e}]{arora2023zoology}
Simran Arora, Sabri Eyuboglu, Aman Timalsina, Isys Johnson, Michael Poli, James
  Zou, Atri Rudra, and Christopher R{\'e}.
\newblock {Zoology}: Measuring and improving recall in efficient language
  models.
\newblock In \emph{International Conference on Learning Representations
  (ICLR)}, 2024.

\bibitem[Austin et~al.(2021)Austin, Odena, Nye, Bosma, Michalewski, Dohan,
  Jiang, Cai, Terry, Le, and Sutton]{austin2021program}
Jacob Austin, Augustus Odena, Maxwell Nye, Maarten Bosma, Henryk Michalewski,
  David Dohan, Ellen Jiang, Carrie Cai, Michael Terry, Quoc Le, and Charles
  Sutton.
\newblock Program synthesis with large language models.
\newblock \emph{arXiv preprint arXiv:2108.07732}, 2021.

\bibitem[Badertdinov et~al.(2025)Badertdinov, Golubev, Nekrashevich, Shevtsov,
  Karasik, Andriushchenko, Trofimova, Litvintseva, and
  Yangel]{badertdinov2025swerebench}
Ibragim Badertdinov, Alexander Golubev, Maksim Nekrashevich, Anton Shevtsov,
  Simon Karasik, Andrei Andriushchenko, Maria Trofimova, Daria Litvintseva, and
  Boris Yangel.
\newblock {SWE-rebench}: An automated pipeline for task collection and
  decontaminated evaluation of software engineering agents.
\newblock In \emph{Advances in Neural Information Processing Systems
  (NeurIPS)}, pages 26420--26466, 2025.

\bibitem[Bai et~al.(2024)Bai, Lv, Zhang, He, Qi, Hou, Tang, Dong, and
  Li]{bai2024longalign}
Yushi Bai, Xin Lv, Jiajie Zhang, Yuze He, Ji Qi, Lei Hou, Jie Tang, Yuxiao
  Dong, and Juanzi Li.
\newblock {LongAlign}: A recipe for long context alignment of large language
  models.
\newblock In \emph{Findings of the Association for Computational Linguistics:
  EMNLP (EMNLP Findings)}, pages 1376--1395, 2024.

\bibitem[Bai et~al.(2025)Bai, Tu, Zhang, Peng, Wang, Lv, Cao, Xu, Hou, Dong,
  Tang, and Li]{bai2024longbench}
Yushi Bai, Shangqing Tu, Jiajie Zhang, Hao Peng, Xiaozhi Wang, Xin Lv, Shulin
  Cao, Jiazheng Xu, Lei Hou, Yuxiao Dong, Jie Tang, and Juanzi Li.
\newblock {LongBench v2}: Towards deeper understanding and reasoning on
  realistic long-context multitasks.
\newblock In \emph{Annual Meeting of the Association for Computational
  Linguistics (ACL)}, pages 3639--3664, 2025.

\bibitem[Belrose et~al.(2023)Belrose, Ostrovsky, McKinney, Furman, Smith,
  Halawi, Biderman, and Steinhardt]{belrose2023eliciting}
Nora Belrose, Igor Ostrovsky, Lev McKinney, Zach Furman, Logan Smith, Danny
  Halawi, Stella Biderman, and Jacob Steinhardt.
\newblock Eliciting latent predictions from transformers with the tuned lens.
\newblock \emph{arXiv preprint arXiv:2303.08112}, 2023.

\bibitem[Bogomolov et~al.(2024)Bogomolov, Eliseeva, Galimzyanov, Glukhov,
  Shapkin, Tigina, Golubev, Kovrigin, van Deursen, Izadi, and
  Bryksin]{bogomolov2024long}
Egor Bogomolov, Aleksandra Eliseeva, Timur Galimzyanov, Evgeniy Glukhov, Anton
  Shapkin, Maria Tigina, Yaroslav Golubev, Alexander Kovrigin, Arie van
  Deursen, Maliheh Izadi, and Timofey Bryksin.
\newblock {Long Code Arena}: A set of benchmarks for long-context code models.
\newblock \emph{arXiv preprint arXiv:2406.11612}, 2024.

\bibitem[Borobia et~al.(2026)Borobia, Segu{\'i}-Mas, and
  Tormo-Carb{\'o}]{anon2026component}
Hector Borobia, Elies Segu{\'i}-Mas, and Guillermina Tormo-Carb{\'o}.
\newblock Component-aware self-speculative decoding in hybrid language models.
\newblock \emph{arXiv preprint arXiv:2605.01106}, 2026.

\bibitem[Cai et~al.(2024)Cai, Li, Geng, Peng, Lee, Chen, and
  Dao]{cai2024medusa}
Tianle Cai, Yuhong Li, Zhengyang Geng, Hongwu Peng, Jason~D. Lee, Deming Chen,
  and Tri Dao.
\newblock {Medusa}: Simple {LLM} inference acceleration framework with multiple
  decoding heads.
\newblock In \emph{International Conference on Machine Learning (ICML)}, 2024.

\bibitem[Cha et~al.(2026)Cha, Kim, and Cho]{cha2025specextend}
Jungyoub Cha, Hyunjong Kim, and Sungzoon Cho.
\newblock {SpecExtend}: A drop-in enhancement for speculative decoding of long
  sequences.
\newblock In \emph{Findings of the Association for Computational Linguistics:
  ACL (ACL Findings)}, pages 43366--43377, 2026.

\bibitem[Chai et~al.(2025)Chai, Song, Du, Meng, Madhavan, Bar-Tal, Hwang, Xie,
  and Manning]{chai2025auroracap}
Wenhao Chai, Enxin Song, Yilun Du, Chenlin Meng, Vashisht Madhavan, Omer
  Bar-Tal, Jenq-Neng Hwang, Saining Xie, and Christopher~D. Manning.
\newblock {AuroraCap}: Efficient, performant video detailed captioning and a
  new benchmark.
\newblock In \emph{International Conference on Learning Representations
  (ICLR)}, 2025.

\bibitem[Chen et~al.(2023)Chen, Borgeaud, Irving, Lespiau, Sifre, and
  Jumper]{chen2023accelerating}
Charlie Chen, Sebastian Borgeaud, Geoffrey Irving, Jean-Baptiste Lespiau,
  Laurent Sifre, and John Jumper.
\newblock Accelerating large language model decoding with speculative sampling.
\newblock \emph{arXiv preprint arXiv:2302.01318}, 2023.

\bibitem[Chen et~al.(2026{\natexlab{a}})Chen, Liang, and Liu]{chen2026dflash}
Jian Chen, Yesheng Liang, and Zhijian Liu.
\newblock {DFlash}: Block diffusion for flash speculative decoding.
\newblock In \emph{International Conference on Machine Learning (ICML)},
  2026{\natexlab{a}}.

\bibitem[Chen et~al.(2021)Chen, Tworek, Jun, Yuan, de~Oliveira~Pinto, Kaplan,
  Edwards, Burda, Joseph, Brockman, Ray, Puri, Krueger, Petrov, Khlaaf, Sastry,
  Mishkin, Chan, Gray, Ryder, Pavlov, Power, Kaiser, Bavarian, Winter, Tillet,
  Such, Cummings, Plappert, Chantzis, Barnes, Herbert-Voss, Guss, Nichol,
  Paino, Tezak, Tang, Babuschkin, Balaji, Jain, Saunders, Hesse, Carr, Leike,
  Achiam, Misra, Morikawa, Radford, Knight, Brundage, Murati, Mayer, Welinder,
  McGrew, Amodei, McCandlish, Sutskever, and Zaremba]{chen2021evaluating}
Mark Chen, Jerry Tworek, Heewoo Jun, Qiming Yuan, Henrique~Ponde de
  Oliveira~Pinto, Jared Kaplan, Harri Edwards, Yuri Burda, Nicholas Joseph,
  Greg Brockman, Alex Ray, Raul Puri, Gretchen Krueger, Michael Petrov, Heidy
  Khlaaf, Girish Sastry, Pamela Mishkin, Brooke Chan, Scott Gray, Nick Ryder,
  Mikhail Pavlov, Alethea Power, Lukasz Kaiser, Mohammad Bavarian, Clemens
  Winter, Philippe Tillet, Felipe~Petroski Such, Dave Cummings, Matthias
  Plappert, Fotios Chantzis, Elizabeth Barnes, Ariel Herbert-Voss,
  William~Hebgen Guss, Alex Nichol, Alex Paino, Nikolas Tezak, Jie Tang, Igor
  Babuschkin, Suchir Balaji, Shantanu Jain, William Saunders, Christopher
  Hesse, Andrew~N. Carr, Jan Leike, Josh Achiam, Vedant Misra, Evan Morikawa,
  Alec Radford, Matthew Knight, Miles Brundage, Mira Murati, Katie Mayer, Peter
  Welinder, Bob McGrew, Dario Amodei, Sam McCandlish, Ilya Sutskever, and
  Wojciech Zaremba.
\newblock Evaluating large language models trained on code.
\newblock \emph{arXiv preprint arXiv:2107.03374}, 2021.

\bibitem[Chen et~al.(2015)Chen, Fang, Lin, Vedantam, Gupta, Doll{\'a}r, and
  Zitnick]{chen2015microsoft}
Xinlei Chen, Hao Fang, Tsung-Yi Lin, Ramakrishna Vedantam, Saurabh Gupta, Piotr
  Doll{\'a}r, and C.~Lawrence Zitnick.
\newblock Microsoft {COCO} captions: Data collection and evaluation server.
\newblock \emph{arXiv preprint arXiv:1504.00325}, 2015.

\bibitem[Chen et~al.(2026{\natexlab{b}})Chen, Ma, Zhuang, Nie, Zou,
  Sharifymoghaddam, Liu, Green, Patel, Meng, Su, Li, Hong, Shi, Liu,
  Oyarhoseini, Thakur, Zhang, Gao, Chen, and Lin]{chen2025browsecompplus}
Zijian Chen, Xueguang Ma, Shengyao Zhuang, Ping Nie, Kai Zou, Sahel
  Sharifymoghaddam, Andrew Liu, Joshua Green, Kshama Patel, Ruoxi Meng, Mingyi
  Su, Yanxi Li, Haoran Hong, Xinyu Shi, Xuye Liu, Hosna Oyarhoseini, Nandan
  Thakur, Crystina Zhang, Luyu Gao, Wenhu Chen, and Jimmy Lin.
\newblock {BrowseComp-Plus}: A fair and disentangled evaluation benchmark for
  deep search agents.
\newblock In \emph{Annual Meeting of the Association for Computational
  Linguistics (ACL)}, pages 22349--22370, 2026{\natexlab{b}}.

\bibitem[Cheng et~al.(2026)Cheng, Yu, Shao, Li, Xiong, Qian, Zhu, Ma, Zhang,
  Ye, Chen, Deng, Yu, Dai, Zhang, Wei, Tan, Yang, Xu, Wu, Xu, Wang, Chen, Tian,
  Bi, Hao, Chen, Cao, Zhang, Xu, Zhang, Zhao, and Liang]{anon2026dspark}
Xin Cheng, Xingkai Yu, Chenze Shao, Jiashi Li, Yunfan Xiong, Yi Qian, Jiaqi
  Zhu, Shirong Ma, Xiaokang Zhang, Jiasheng Ye, Qinyu Chen, Chengqi Deng,
  Jiping Yu, Damai Dai, Zhengyan Zhang, Yixuan Wei, Yixuan Tan, Wenkai Yang,
  Runxin Xu, Yu Wu, Zhean Xu, Xuanyu Wang, Muyang Chen, Rui Tian, Xiao Bi,
  Zhewen Hao, Shaoyuan Chen, Huanqi Cao, Wentao Zhang, Anyi Xu, Huishuai Zhang,
  Dongyan Zhao, and Wenfeng Liang.
\newblock {DSpark}: Confidence-scheduled speculative decoding with
  semi-autoregressive generation.
\newblock \emph{arXiv preprint arXiv:2607.05147}, 2026.

\bibitem[Choi et~al.(2025)Choi, Oh, Dingliwal, Tack, Kim, Song, Kim, Han, Shin,
  Galstyan, Katiyar, and Bodapati]{choi2025mamba}
Daewon Choi, Seunghyuk Oh, Saket Dingliwal, Jihoon Tack, Kyuyoung Kim, Woomin
  Song, Seojin Kim, Insu Han, Jinwoo Shin, Aram Galstyan, Shubham Katiyar, and
  Sravan~Babu Bodapati.
\newblock {Mamba} drafters for speculative decoding.
\newblock In \emph{Findings of the Association for Computational Linguistics:
  EMNLP (EMNLP Findings)}, pages 21404--21418, 2025.

\bibitem[Cobbe et~al.(2021)Cobbe, Kosaraju, Bavarian, Chen, Jun, Kaiser,
  Plappert, Tworek, Hilton, Nakano, Hesse, and Schulman]{cobbe2021training}
Karl Cobbe, Vineet Kosaraju, Mohammad Bavarian, Mark Chen, Heewoo Jun, Lukasz
  Kaiser, Matthias Plappert, Jerry Tworek, Jacob Hilton, Reiichiro Nakano,
  Christopher Hesse, and John Schulman.
\newblock Training verifiers to solve math word problems.
\newblock \emph{arXiv preprint arXiv:2110.14168}, 2021.

\bibitem[Dao and Gu(2024)]{dao2024transformers}
Tri Dao and Albert Gu.
\newblock {Transformers are SSMs}: Generalized models and efficient algorithms
  through structured state space duality.
\newblock In \emph{International Conference on Machine Learning (ICML)}, 2024.

\bibitem[Deng et~al.(2025)Deng, Yuan, Bu, Wang, Li, Xu, Li, Gao, Song, Zheng,
  and Liu]{deng2024longdocurl}
Chao Deng, Jiale Yuan, Pi Bu, Peijie Wang, Zhong-Zhi Li, Jian Xu, Xiao-Hui Li,
  Yuan Gao, Jun Song, Bo Zheng, and Cheng-Lin Liu.
\newblock {LongDocURL}: a comprehensive multimodal long document benchmark
  integrating understanding, reasoning, and locating.
\newblock In \emph{Annual Meeting of the Association for Computational
  Linguistics (ACL)}, pages 1135--1159, 2025.

\bibitem[Ding et~al.(2023)Ding, Chen, Xu, Qin, Hu, Liu, Sun, and
  Zhou]{ding2023enhancing}
Ning Ding, Yulin Chen, Bokai Xu, Yujia Qin, Shengding Hu, Zhiyuan Liu, Maosong
  Sun, and Bowen Zhou.
\newblock Enhancing chat language models by scaling high-quality instructional
  conversations.
\newblock In \emph{Conference on Empirical Methods in Natural Language
  Processing (EMNLP)}, pages 3029--3051, 2023.

\bibitem[Du et~al.(2024)Du, Jiang, Xu, Wu, Yu, Li, Li, Xu, Nie, Tu, and
  You]{du2024glide}
Cunxiao Du, Jing Jiang, Yuanchen Xu, Jiawei Wu, Sicheng Yu, Yongqi Li, Shenggui
  Li, Kai Xu, Liqiang Nie, Zhaopeng Tu, and Yang You.
\newblock {GliDe} with a {CaPE}: A low-hassle method to accelerate speculative
  decoding.
\newblock In \emph{International Conference on Machine Learning (ICML)}, 2024.

\bibitem[Elhoushi et~al.(2024)Elhoushi, Shrivastava, Liskovich, Hosmer, Wasti,
  Lai, Mahmoud, Acun, Agarwal, Roman, Aly, Chen, and Wu]{elhoushi2024layerskip}
Mostafa Elhoushi, Akshat Shrivastava, Diana Liskovich, Basil Hosmer, Bram
  Wasti, Liangzhen Lai, Anas Mahmoud, Bilge Acun, Saurabh Agarwal, Ahmed Roman,
  Ahmed~A. Aly, Beidi Chen, and Carole-Jean Wu.
\newblock {LayerSkip}: Enabling early exit inference and self-speculative
  decoding.
\newblock In \emph{Annual Meeting of the Association for Computational
  Linguistics (ACL)}, 2024.

\bibitem[Fu et~al.(2025{\natexlab{a}})Fu, Chen, Shen, Qin, Zhang, Lin, Yang,
  Zheng, Li, Sun, Wu, Ji, Shan, and He]{fu2023mme}
Chaoyou Fu, Peixian Chen, Yunhang Shen, Yulei Qin, Mengdan Zhang, Xu Lin,
  Jinrui Yang, Xiawu Zheng, Ke Li, Xing Sun, Yunsheng Wu, Rongrong Ji, Caifeng
  Shan, and Ran He.
\newblock {MME}: A comprehensive evaluation benchmark for multimodal large
  language models.
\newblock In \emph{Advances in Neural Information Processing Systems
  (NeurIPS)}, pages 162549--162567, 2025{\natexlab{a}}.

\bibitem[Fu et~al.(2025{\natexlab{b}})Fu, Dai, Luo, Li, Ren, Zhang, Wang, Zhou,
  Shen, Zhang, Chen, Li, Lin, Zhao, Li, Xu, Zheng, Chen, Shan, He, and
  Sun]{fu2024video}
Chaoyou Fu, Yuhan Dai, Yongdong Luo, Lei Li, Shuhuai Ren, Renrui Zhang, Zihan
  Wang, Chenyu Zhou, Yunhang Shen, Mengdan Zhang, Peixian Chen, Yanwei Li,
  Shaohui Lin, Sirui Zhao, Ke Li, Tong Xu, Xiawu Zheng, Enhong Chen, Caifeng
  Shan, Ran He, and Xing Sun.
\newblock {Video-MME}: The first-ever comprehensive evaluation benchmark of
  multi-modal {LLMs} in video analysis.
\newblock In \emph{IEEE/CVF Conference on Computer Vision and Pattern
  Recognition (CVPR)}, pages 24108--24118, 2025{\natexlab{b}}.

\bibitem[{Gemma Team}(2026)]{gemma2026gemma4}
{Gemma Team}.
\newblock Gemma 4 technical report.
\newblock \emph{arXiv preprint arXiv:2607.02770}, 2026.

\bibitem[Ghantasala(2026)]{anon2026treewy}
Sneha~Murthy Ghantasala.
\newblock {TreeWY}: Speculative verification for {Gated DeltaNet} hybrids.
\newblock \emph{arXiv preprint arXiv:2608.20961}, 2026.

\bibitem[Gu and Dao(2024)]{gu2023mamba}
Albert Gu and Tri Dao.
\newblock {Mamba}: Linear-time sequence modeling with selective state spaces.
\newblock In \emph{Conference on Language Modeling (COLM)}, 2024.

\bibitem[Gurari et~al.(2018)Gurari, Li, Stangl, Guo, Lin, Grauman, Luo, and
  Bigham]{gurari2018vizwiz}
Danna Gurari, Qing Li, Abigale~J. Stangl, Anhong Guo, Chi Lin, Kristen Grauman,
  Jiebo Luo, and Jeffrey~P. Bigham.
\newblock {VizWiz} grand challenge: Answering visual questions from blind
  people.
\newblock In \emph{IEEE/CVF Conference on Computer Vision and Pattern
  Recognition (CVPR)}, 2018.

\bibitem[He et~al.(2026)He, Liu, Chen, Shen, He, Liu, Li, Dong, and
  Li]{anon2026longspark}
Hao-Yuan He, Peng-Fei Liu, Chen Chen, Si Shen, Quan He, Runzhou Liu, Xinqi Li,
  Zhenhua Dong, and Ming Li.
\newblock {LongSpark}: Efficient speculative decoding with a fixed-cost
  parallel drafter.
\newblock \emph{arXiv preprint arXiv:2609.37029}, 2026.

\bibitem[Hendrycks et~al.(2021)Hendrycks, Burns, Kadavath, Arora, Basart, Tang,
  Song, and Steinhardt]{hendrycks2021measuring}
Dan Hendrycks, Collin Burns, Saurav Kadavath, Akul Arora, Steven Basart, Eric
  Tang, Dawn Song, and Jacob Steinhardt.
\newblock Measuring mathematical problem solving with the {MATH} dataset.
\newblock In \emph{Advances in Neural Information Processing Systems
  (NeurIPS)}, 2021.

\bibitem[Hsieh et~al.(2024)Hsieh, Sun, Kriman, Acharya, Rekesh, Jia, Zhang, and
  Ginsburg]{hsieh2024ruler}
Cheng-Ping Hsieh, Simeng Sun, Samuel Kriman, Shantanu Acharya, Dima Rekesh, Fei
  Jia, Yang Zhang, and Boris Ginsburg.
\newblock {RULER}: What's the real context size of your long-context language
  models?
\newblock In \emph{Conference on Language Modeling (COLM)}, 2024.

\bibitem[Huang et~al.(2021)Huang, Cao, Parulian, Ji, and
  Wang]{huang2021efficient}
Luyang Huang, Shuyang Cao, Nikolaus Parulian, Heng Ji, and Lu Wang.
\newblock Efficient attentions for long document summarization.
\newblock In \emph{Conference of the North American Chapter of the Association
  for Computational Linguistics (NAACL)}, 2021.

\bibitem[Hudson and Manning(2019)]{hudson2019gqa}
Drew~A. Hudson and Christopher~D. Manning.
\newblock {GQA}: A new dataset for real-world visual reasoning and
  compositional question answering.
\newblock In \emph{IEEE/CVF Conference on Computer Vision and Pattern
  Recognition (CVPR)}, 2019.

\bibitem[Jafari et~al.(2026)Jafari, Bhatia, Qin, Chowdhury, Lee, Appia, Ghodsi,
  and Rezagholizadeh]{anon2026bounded}
Aref Jafari, Vansh Bhatia, Matt Qin, Subhajit~Dutta Chowdhury, Ben Lee, Vikram
  Appia, Ali Ghodsi, and Mehdi Rezagholizadeh.
\newblock Long-context drafting does not require long-context drafters.
\newblock \emph{arXiv preprint arXiv:2610.20865}, 2026.

\bibitem[Ji et~al.(2025)Ji, Zhang, Xia, Chen, Shou, Chen, and
  Li]{ji2025specvlm}
Yicheng Ji, Jun Zhang, Heming Xia, Jinpeng Chen, Lidan Shou, Gang Chen, and
  Huan Li.
\newblock {SpecVLM}: Enhancing speculative decoding of video {LLMs} via
  verifier-guided token pruning.
\newblock In \emph{Conference on Empirical Methods in Natural Language
  Processing (EMNLP)}, pages 7216--7230, 2025.

\bibitem[Jiang et~al.(2026)Jiang, Chitty-Venkata, Flynn, Meyerson, Qi, Wu,
  Kurtic, Yu, and Marques]{anon2026hspec}
Weifan Jiang, Krishna~Teja Chitty-Venkata, Megan Flynn, Reed Meyerson, Zhenting
  Qi, Tianyu Wu, Eldar Kurtic, Minlan Yu, and Alexandre Marques.
\newblock {H-Spec}: Parallel speculative decoding without a drafter-side {KV}
  cache.
\newblock \emph{arXiv preprint arXiv:2609.24197}, 2026.

\bibitem[Kang et~al.(2025)Kang, Shu, Li, Zhai, and Chen]{kang2025vispec}
Jialiang Kang, Han Shu, Wenshuo Li, Yingjie Zhai, and Xinghao Chen.
\newblock {ViSpec}: Accelerating vision-language models with vision-aware
  speculative decoding.
\newblock In \emph{Advances in Neural Information Processing Systems
  (NeurIPS)}, pages 128044--128065, 2025.

\bibitem[Kong et~al.(2026)Kong, Shen, Ji, Li, and Wang]{anon2026parallelvlm}
Quan Kong, Yuhao Shen, Yicheng Ji, Huan Li, and Cong Wang.
\newblock {ParallelVLM}: Lossless {Video-LLM} acceleration with visual
  alignment aware parallel speculative decoding.
\newblock In \emph{IEEE/CVF Conference on Computer Vision and Pattern
  Recognition (CVPR)}, 2026.

\bibitem[Kwon et~al.(2023)Kwon, Li, Zhuang, Sheng, Zheng, Yu, Gonzalez, Zhang,
  and Stoica]{kwon2023vllm}
Woosuk Kwon, Zhuohan Li, Siyuan Zhuang, Ying Sheng, Lianmin Zheng, Cody~Hao Yu,
  Joseph~E. Gonzalez, Hao Zhang, and Ion Stoica.
\newblock Efficient memory management for large language model serving with
  {PagedAttention}.
\newblock In \emph{ACM Symposium on Operating Systems Principles (SOSP)}, 2023.

\bibitem[Lee et~al.(2025)Lee, Hwang, Qiao, Oliaro, Wang, and
  Rajbhandari]{lee2025owl}
Jaeseong Lee, {Seung-won} Hwang, Aurick Qiao, Gabriele Oliaro, Ye Wang, and
  Samyam Rajbhandari.
\newblock {OWL}: Overcoming window length-dependence in speculative decoding
  for long-context inputs.
\newblock \emph{arXiv preprint arXiv:2510.07535}, 2025.

\bibitem[Lee et~al.(2026)Lee, Hong, Lee, Park, Seo, Eo, and
  Lim]{anon2026glance}
Jungseob Lee, Seongtae Hong, Dongyub~Jude Lee, Chanjun Park, Jaehyung Seo,
  Sugyeong Eo, and Heuiseok Lim.
\newblock Vision is not overhead: One-pass block drafting for lossless
  speculative decoding in vision-language models.
\newblock \emph{arXiv preprint arXiv:2609.00355}, 2026.

\bibitem[Leviathan et~al.(2023)Leviathan, Kalman, and
  Matias]{leviathan2023fast}
Yaniv Leviathan, Matan Kalman, and Yossi Matias.
\newblock Fast inference from transformers via speculative decoding.
\newblock In \emph{International Conference on Machine Learning (ICML)}, 2023.

\bibitem[Li et~al.(2024{\natexlab{a}})Li, Zhang, Guo, Zhang, Li, Zhang, Zhang,
  Zhang, Li, Liu, and Li]{li2024llava}
Bo Li, Yuanhan Zhang, Dong Guo, Renrui Zhang, Feng Li, Hao Zhang, Kaichen
  Zhang, Peiyuan Zhang, Yanwei Li, Ziwei Liu, and Chunyuan Li.
\newblock {LLaVA-OneVision}: Easy visual task transfer.
\newblock \emph{arXiv preprint arXiv:2408.03326}, 2024{\natexlab{a}}.

\bibitem[Li et~al.(2024{\natexlab{b}})Li, Wei, Zhang, and Zhang]{li2024eagle}
Yuhui Li, Fangyun Wei, Chao Zhang, and Hongyang Zhang.
\newblock {EAGLE}: Speculative sampling requires rethinking feature
  uncertainty.
\newblock In \emph{International Conference on Machine Learning (ICML)},
  2024{\natexlab{b}}.

\bibitem[Li et~al.(2025)Li, Wei, Zhang, and Zhang]{li2025eagle3}
Yuhui Li, Fangyun Wei, Chao Zhang, and Hongyang Zhang.
\newblock {EAGLE-3}: Scaling up inference acceleration of large language models
  via training-time test.
\newblock In \emph{Advances in Neural Information Processing Systems
  (NeurIPS)}, pages 151568--151587, 2025.

\bibitem[Li et~al.(2026)Li, Gao, Zhao, Tan, Hui, Liu, Shi, Lu, Zhao, Guo, Su,
  Zhang, Dai, Wang, and Lian]{anon2026multimodal}
Yantao Li, Huanlin Gao, Fang Zhao, Chao Tan, Qiang Hui, Shuting Liu, Fuyuan
  Shi, Ting Lu, Shaoan Zhao, Xueqiang Guo, Xinpei Su, Jianbing Zhang, Xinyu
  Dai, Kai Wang, and Shiguo Lian.
\newblock Is multimodal speculative decoding ready for diffusion-based parallel
  drafting? {A} survey and empirical diagnosis.
\newblock \emph{arXiv preprint arXiv:2608.20743}, 2026.

\bibitem[Lightman et~al.(2024)Lightman, Kosaraju, Burda, Edwards, Baker, Lee,
  Leike, Schulman, Sutskever, and Cobbe]{lightman2024lets}
Hunter Lightman, Vineet Kosaraju, Yura Burda, Harri Edwards, Bowen Baker, Teddy
  Lee, Jan Leike, John Schulman, Ilya Sutskever, and Karl Cobbe.
\newblock Let's verify step by step.
\newblock In \emph{International Conference on Learning Representations
  (ICLR)}, 2024.

\bibitem[Lin et~al.(2025)Lin, Lin, Zeng, and Ji]{anon2025msd}
Luxi Lin, Zhihang Lin, Zhanpeng Zeng, and Rongrong Ji.
\newblock Speculative decoding reimagined for multimodal large language models.
\newblock \emph{arXiv preprint arXiv:2505.14260}, 2025.

\bibitem[Liu et~al.(2024)Liu, Tang, Liu, Ni, Tang, Han, and
  Wang]{liu2024kangaroo}
Fangcheng Liu, Yehui Tang, Zhenhua Liu, Yunsheng Ni, Duyu Tang, Kai Han, and
  Yunhe Wang.
\newblock Kangaroo: Lossless self-speculative decoding for accelerating {LLMs}
  via double early exiting.
\newblock In \emph{Advances in Neural Information Processing Systems
  (NeurIPS)}, pages 11946--11965, 2024.

\bibitem[Liu et~al.(2023)Liu, Li, Wu, and Lee]{liu2023visual}
Haotian Liu, Chunyuan Li, Qingyang Wu, and Yong~Jae Lee.
\newblock Visual instruction tuning.
\newblock In \emph{Advances in Neural Information Processing Systems
  (NeurIPS)}, 2023.

\bibitem[Liu et~al.(2026)Liu, Shen, Hu, Zhang, Zhang, Dai, Zhang, Ge, Chen, Li,
  and Wan]{anon2026kvshot}
Tianyu Liu, Yuhao Shen, Xinyi Hu, Baolin Zhang, Hengxin Zhang, Jun Dai, Jun
  Zhang, Shuang Ge, Lei Chen, Yue Li, and MingCheng Wan.
\newblock When hidden states drift: Can {KV} caches rescue long-range
  speculative decoding?
\newblock \emph{arXiv preprint arXiv:2604.26412}, 2026.

\bibitem[Loshchilov and Hutter(2019)]{loshchilov2019adamw}
Ilya Loshchilov and Frank Hutter.
\newblock Decoupled weight decay regularization.
\newblock In \emph{International Conference on Learning Representations
  (ICLR)}, 2019.

\bibitem[Lu et~al.(2022)Lu, Mishra, Xia, Qiu, Chang, Zhu, Tafjord, Clark, and
  Kalyan]{lu2022learn}
Pan Lu, Swaroop Mishra, Tony Xia, Liang Qiu, Kai-Wei Chang, Song-Chun Zhu,
  Oyvind Tafjord, Peter Clark, and Ashwin Kalyan.
\newblock Learn to explain: Multimodal reasoning via thought chains for science
  question answering.
\newblock In \emph{Advances in Neural Information Processing Systems
  (NeurIPS)}, 2022.

\bibitem[Lu et~al.(2024)Lu, Bansal, Xia, Liu, Li, Hajishirzi, Cheng, Chang,
  Galley, and Gao]{lu2024mathvista}
Pan Lu, Hritik Bansal, Tony Xia, Jiacheng Liu, Chunyuan Li, Hannaneh
  Hajishirzi, Hao Cheng, Kai-Wei Chang, Michel Galley, and Jianfeng Gao.
\newblock {MathVista}: Evaluating mathematical reasoning of foundation models
  in visual contexts.
\newblock In \emph{International Conference on Learning Representations
  (ICLR)}, 2024.

\bibitem[Ma et~al.(2024)Ma, Zang, Chen, Chen, Jiao, Li, Lu, Liu, Ma, Dong,
  Zhang, Pan, Jiang, Wang, Cao, and Sun]{ma2024mmlongbench}
Yubo Ma, Yuhang Zang, Liangyu Chen, Meiqi Chen, Yizhu Jiao, Xinze Li, Xinyuan
  Lu, Ziyu Liu, Yan Ma, Xiaoyi Dong, Pan Zhang, Liangming Pan, Yu-Gang Jiang,
  Jiaqi Wang, Yixin Cao, and Aixin Sun.
\newblock {MMLongBench-Doc}: Benchmarking long-context document understanding
  with visualizations.
\newblock In \emph{Advances in Neural Information Processing Systems
  (NeurIPS)}, 2024.

\bibitem[Masry et~al.(2022)Masry, Long, Tan, Joty, and Hoque]{masry2022chartqa}
Ahmed Masry, Do~Xuan Long, Jia~Qing Tan, Shafiq Joty, and Enamul Hoque.
\newblock {ChartQA}: A benchmark for question answering about charts with
  visual and logical reasoning.
\newblock In \emph{Findings of the Association for Computational Linguistics:
  ACL (ACL Findings)}, pages 2263--2279, 2022.

\bibitem[Mathew et~al.(2021)Mathew, Karatzas, and Jawahar]{mathew2021docvqa}
Minesh Mathew, Dimosthenis Karatzas, and C.~V. Jawahar.
\newblock {DocVQA}: A dataset for {VQA} on document images.
\newblock In \emph{IEEE/CVF Winter Conference on Applications of Computer
  Vision (WACV)}, pages 2199--2208, 2021.

\bibitem[Mehra et~al.(2025)Mehra, Garcia, and Mauch]{mehra2025multitoken}
Somesh Mehra, Javier~Alonso Garcia, and Lukas Mauch.
\newblock On multi-token prediction for efficient {LLM} inference.
\newblock \emph{arXiv preprint arXiv:2502.09419}, 2025.

\bibitem[Nie et~al.(2026)Nie, Gao, Liang, Yu, Wang, Sun, and
  Liu]{anon2026unilaspec}
Hong Nie, Zhangchi Gao, Yuqian Liang, Jun Yu, Bo Wang, Jianqing Sun, and
  Shengping Liu.
\newblock Seeing what matters, verifying what pays: Load-adaptive speculative
  decoding for vision-language models.
\newblock \emph{arXiv preprint arXiv:2611.01617}, 2026.

\bibitem[Prabhakar et~al.(2025)Prabhakar, Liu, Zhu, Zhang, Awalgaonkar, Wang,
  Liu, Chen, Hoang, Niebles, Heinecke, Yao, Wang, Savarese, and
  Xiong]{prabhakar2025apigen}
Akshara Prabhakar, Zuxin Liu, Ming Zhu, Jianguo Zhang, Tulika Awalgaonkar,
  Shiyu Wang, Zhiwei Liu, Haolin Chen, Thai Hoang, Juan~Carlos Niebles, Shelby
  Heinecke, Weiran Yao, Huan Wang, Silvio Savarese, and Caiming Xiong.
\newblock {APIGen-MT}: Agentic pipeline for multi-turn data generation via
  simulated agent-human interplay.
\newblock In \emph{Advances in Neural Information Processing Systems
  (NeurIPS)}, pages 72647--72669, 2025.

\bibitem[{Qwen Team}(2026)]{qwen2026qwen35}
{Qwen Team}.
\newblock {Qwen3.5}.
\newblock \url{https://huggingface.co/Qwen/Qwen3.5-4B}, 2026.

\bibitem[Sadhukhan et~al.(2025)Sadhukhan, Chen, Chen, Tiwari, Lai, Shi, Yen,
  May, Chen, and Chen]{chen2025magicdec}
Ranajoy Sadhukhan, Jian Chen, Zhuoming Chen, Vashisth Tiwari, Ruihang Lai,
  Jinyuan Shi, Ian En-Hsu Yen, Avner May, Tianqi Chen, and Beidi Chen.
\newblock {MagicDec}: Breaking the latency-throughput tradeoff for long context
  generation with speculative decoding.
\newblock In \emph{International Conference on Learning Representations
  (ICLR)}, 2025.

\bibitem[Saxena(2023)]{saxena2023prompt}
Apoorv Saxena.
\newblock Prompt lookup decoding.
\newblock \url{https://github.com/apoorvumang/prompt-lookup-decoding}, 2023.

\bibitem[Singh et~al.(2019)Singh, Natarajan, Shah, Jiang, Chen, Batra, Parikh,
  and Rohrbach]{singh2019towards}
Amanpreet Singh, Vivek Natarajan, Meet Shah, Yu Jiang, Xinlei Chen, Dhruv
  Batra, Devi Parikh, and Marcus Rohrbach.
\newblock Towards {VQA} models that can read.
\newblock In \emph{IEEE/CVF Conference on Computer Vision and Pattern
  Recognition (CVPR)}, 2019.

\bibitem[{SLAM Labs} et~al.(2026){SLAM Labs}, Ostapenko, Li, Scholak,
  Mousavi-Hosseini, Tiwari, Kocetkov, Poirier, Ogueji, Krishna, Pardinas,
  Madhusudhan, Radhakrishna, Sunkara, and Becaert]{anon2026superapriel}
{SLAM Labs}, Oleksiy Ostapenko, Raymond Li, Torsten Scholak, Alireza
  Mousavi-Hosseini, Aman Tiwari, Denis Kocetkov, Joel~Lamy Poirier, Kelechi
  Ogueji, Nanda~H. Krishna, Rafael Pardinas, Sathwik~Tejaswi Madhusudhan,
  Shruthan Radhakrishna, Srinivas Sunkara, and Valerie Becaert.
\newblock {Super Apriel}: One checkpoint, many speeds.
\newblock \emph{arXiv preprint arXiv:2604.19877}, 2026.

\bibitem[Sun et~al.(2026)Sun, Su, Zhuang, Li, Wong, and Kuo]{anon2026ready}
Bohan Sun, Zunhai Su, Xialie Zhuang, Jianjin Li, Ngai Wong, and Chuan-Wei Kuo.
\newblock {ReaDy}: Recurrent states as dynamic context for speculative drafting
  in hybrid linear attention large language models.
\newblock \emph{arXiv preprint arXiv:2610.20503}, 2026.

\bibitem[Sun et~al.(2024)Sun, Chen, Yang, Tian, and Chen]{sun2024triforce}
Hanshi Sun, Zhuoming Chen, Xinyu Yang, Yuandong Tian, and Beidi Chen.
\newblock {TriForce}: Lossless acceleration of long sequence generation with
  hierarchical speculative decoding.
\newblock In \emph{Conference on Language Modeling (COLM)}, 2024.

\bibitem[Tanaka et~al.(2023)Tanaka, Nishida, Nishida, Hasegawa, Saito, and
  Saito]{tanaka2023slidevqa}
Ryota Tanaka, Kyosuke Nishida, Kosuke Nishida, Taku Hasegawa, Itsumi Saito, and
  Kuniko Saito.
\newblock {SlideVQA}: A dataset for document visual question answering on
  multiple images.
\newblock In \emph{AAAI Conference on Artificial Intelligence (AAAI)}, 2023.

\bibitem[Tito et~al.(2023)Tito, Karatzas, and Valveny]{tito2022hierarchical}
Rub{\`e}n Tito, Dimosthenis Karatzas, and Ernest Valveny.
\newblock Hierarchical multimodal transformers for {Multipage} {DocVQA}.
\newblock \emph{Pattern Recognition}, 144:\penalty0 109834, 2023.

\bibitem[Valliappan(2026)]{anon2026windowed}
Alagappan Valliappan.
\newblock {Windowed-MTP}: Removing the full-context {Draft-KV} tax at
  million-token context.
\newblock \emph{arXiv preprint arXiv:2607.21535}, 2026.

\bibitem[Wang et~al.(2026)Wang, Zhang, Liu, and Li]{anon2026hybridspec}
Haiyu Wang, Sai~Qian Zhang, Zechun Liu, and Steven Li.
\newblock {HybridSpec}: Throughput-aware speculative decoding for hybrid
  {GDN-MoE} models.
\newblock \emph{arXiv preprint arXiv:2611.04055}, 2026.

\bibitem[Wang et~al.(2027)Wang, Su, Wu, You, Liu, Qiu, Zhang, Zheng, Liu,
  Zhang, Tian, and Huan]{anon2026bole}
Li Wang, Yi Su, Xiabao Wu, Chiran You, Yongchao Liu, Zhan Qiu, Juelu Zhang,
  Jiajun Zheng, Fangxin Liu, Jie Zhang, Chen Tian, and Chengying Huan.
\newblock {Twig}: Parallel and memory-efficient tree speculative decoding for
  hybrid-attention {LLMs}.
\newblock In \emph{IEEE International Symposium on High-Performance Computer
  Architecture (HPCA)}, 2027.

\bibitem[Wang et~al.(2025{\natexlab{a}})Wang, Ding, Zeng, Zhou, Shen, Luo, Yu,
  and Tao]{wang2025hrbench}
Wenbin Wang, Liang Ding, Minyan Zeng, Xiabin Zhou, Li Shen, Yong Luo, Wei Yu,
  and Dacheng Tao.
\newblock Divide, conquer and combine: A training-free framework for
  high-resolution image perception in multimodal large language models.
\newblock In \emph{AAAI Conference on Artificial Intelligence (AAAI)},
  2025{\natexlab{a}}.

\bibitem[Wang et~al.(2025{\natexlab{b}})Wang, He, Hong, Cheng, Zhang, Qi, Ding,
  Gu, Huang, Xu, Dong, and Tang]{wang2024lvbench}
Weihan Wang, Zehai He, Wenyi Hong, Yean Cheng, Xiaohan Zhang, Ji Qi, Ming Ding,
  Xiaotao Gu, Shiyu Huang, Bin Xu, Yuxiao Dong, and Jie Tang.
\newblock {LVBench}: An extreme long video understanding benchmark.
\newblock In \emph{IEEE/CVF International Conference on Computer Vision
  (ICCV)}, pages 22958--22967, 2025{\natexlab{b}}.

\bibitem[Wang et~al.(2025{\natexlab{c}})Wang, Yu, Ren, Zhang, Zhao, Saxena,
  Cheng, Wong, See, Minervini, Song, and Steedman]{wang2025mmlongbench}
Zhaowei Wang, Wenhao Yu, Xiyu Ren, Jipeng Zhang, Yu Zhao, Rohit Saxena, Liang
  Cheng, Ginny Wong, Simon See, Pasquale Minervini, Yangqiu Song, and Mark
  Steedman.
\newblock {MMLongBench}: Benchmarking long-context vision-language models
  effectively and thoroughly.
\newblock In \emph{Advances in Neural Information Processing Systems
  (NeurIPS)}, 2025{\natexlab{c}}.

\bibitem[Wu et~al.(2024{\natexlab{a}})Wu, Liu, Gong, Wang, Li, Wang, Cai, and
  Zhao]{anon2024firp}
Pengfei Wu, Jiahao Liu, Zhuocheng Gong, Qifan Wang, Jinpeng Li, Jingang Wang,
  Xunliang Cai, and Dongyan Zhao.
\newblock {FIRP}: Faster {LLM} inference via future intermediate representation
  prediction.
\newblock In \emph{CCF International Conference on Natural Language Processing
  and Chinese Computing (NLPCC)}, pages 158--169, 2024{\natexlab{a}}.

\bibitem[Wu et~al.(2024{\natexlab{b}})Wu, Liu, Gong, Wang, Li, Wang, Cai, and
  Zhao]{anon2024hidden}
Pengfei Wu, Jiahao Liu, Zhuocheng Gong, Qifan Wang, Jinpeng Li, Jingang Wang,
  Xunliang Cai, and Dongyan Zhao.
\newblock Parallel decoding via hidden transfer for lossless large language
  model acceleration.
\newblock \emph{arXiv preprint arXiv:2404.12022}, 2024{\natexlab{b}}.

\bibitem[Wu et~al.(2026)Wu, Yao, Qi, Zheng, Wang, Ma, Liao, Lakkaraju, Li, and
  Du]{anon2026dpace}
Tianyu Wu, Yu Yao, Zhenting Qi, Han Zheng, Zhuohan Wang, Haoran Ma, Lawrence
  Liao, Himabindu Lakkaraju, Ju Li, and Yilun Du.
\newblock {D-PACE}: Dynamic position-aware cross-entropy for parallel
  speculative drafting.
\newblock \emph{arXiv preprint arXiv:2605.18810}, 2026.

\bibitem[Xie et~al.(2026)Xie, Wang, Qiu, and Cheng]{anon2025hivis}
Zhinan Xie, Peisong Wang, Shuang Qiu, and Jian Cheng.
\newblock {HiViS}: Hiding visual tokens from the drafter for speculative
  decoding in vision-language models.
\newblock In \emph{Findings of the IEEE/CVF Conference on Computer Vision and
  Pattern Recognition (CVPR Findings)}, pages 8953--8962, 2026.

\bibitem[Xu et~al.(2026)Xu, Wang, Zhao, Xiao, Yuan, Pan, Zhou, Ye, Wang, and
  Dai]{anon2026dlite}
Jiaming Xu, Hanzhen Wang, Tianlang Zhao, Jiewen Xiao, Chengze Yuan, Jiayi Pan,
  Yongkang Zhou, Jiancai Ye, Yu Wang, and Guohao Dai.
\newblock {DLite}: History-free speculative decoding for agentic {AI}.
\newblock \emph{arXiv preprint arXiv:2610.23787}, 2026.

\bibitem[Yang et~al.(2026)Yang, Du, Zhang, Wang, Pang, Du, and
  An]{yang2025longspec}
Penghui Yang, Cunxiao Du, Fengzhuo Zhang, Haonan Wang, Tianyu Pang, Chao Du,
  and Bo An.
\newblock {LongSpec}: Long-context lossless speculative decoding with efficient
  drafting and verification.
\newblock In \emph{Annual Meeting of the Association for Computational
  Linguistics (ACL)}, pages 1826--1844, 2026.

\bibitem[Yang et~al.(2025)Yang, Kautz, and Hatamizadeh]{yang2025gated}
Songlin Yang, Jan Kautz, and Ali Hatamizadeh.
\newblock {Gated Delta Networks}: Improving {Mamba2} with delta rule.
\newblock In \emph{International Conference on Learning Representations
  (ICLR)}, 2025.

\bibitem[Ye et~al.(2025)Ye, Chen, Lai, Lin, Zhang, Wang, Chen, Kasikci, Grover,
  Krishnamurthy, and Ceze]{ye2025flashinfer}
Zihao Ye, Lequn Chen, Ruihang Lai, Wuwei Lin, Yineng Zhang, Stephanie Wang,
  Tianqi Chen, Baris Kasikci, Vinod Grover, Arvind Krishnamurthy, and Luis
  Ceze.
\newblock {FlashInfer}: Efficient and customizable attention engine for {LLM}
  inference serving.
\newblock In \emph{Conference on Machine Learning and Systems (MLSys)}, 2025.

\bibitem[Yu et~al.(2024)Yu, Yang, Li, Wang, Lin, Liu, Wang, and
  Wang]{yu2024mmvet}
Weihao Yu, Zhengyuan Yang, Linjie Li, Jianfeng Wang, Kevin Lin, Zicheng Liu,
  Xinchao Wang, and Lijuan Wang.
\newblock {MM-Vet}: Evaluating large multimodal models for integrated
  capabilities.
\newblock In \emph{International Conference on Machine Learning (ICML)}, 2024.

\bibitem[Zhang et~al.(2024)Zhang, Wang, Li, Shou, Chen, Chen, and
  Mehrotra]{zhang2024draft}
Jun Zhang, Jue Wang, Huan Li, Lidan Shou, Ke Chen, Gang Chen, and Sharad
  Mehrotra.
\newblock Draft \& verify: Lossless large language model acceleration via
  self-speculative decoding.
\newblock In \emph{Annual Meeting of the Association for Computational
  Linguistics (ACL)}, 2024.

\bibitem[Zhang et~al.(2026)Zhang, Zhang, Hong, Qiao, and Li]{anon2026sparrow}
Libo Zhang, Zhaoning Zhang, Wangyang Hong, Peng Qiao, and Dongsheng Li.
\newblock {Sparrow}: Text-anchored window attention with visual-semantic
  glimpsing for speculative decoding in video {LLMs}.
\newblock In \emph{Annual Meeting of the Association for Computational
  Linguistics (ACL)}, pages 9928--9942, 2026.

\bibitem[Zheng et~al.(2023)Zheng, Chiang, Sheng, Zhuang, Wu, Zhuang, Lin, Li,
  Li, Xing, Zhang, Gonzalez, and Stoica]{zheng2023judging}
Lianmin Zheng, Wei-Lin Chiang, Ying Sheng, Siyuan Zhuang, Zhanghao Wu, Yonghao
  Zhuang, Zi Lin, Zhuohan Li, Dacheng Li, Eric~P. Xing, Hao Zhang, Joseph~E.
  Gonzalez, and Ion Stoica.
\newblock Judging {LLM-as-a-Judge} with {MT-Bench} and {Chatbot Arena}.
\newblock In \emph{Advances in Neural Information Processing Systems
  (NeurIPS)}, 2023.

\bibitem[Zheng et~al.(2024)Zheng, Yin, Xie, Sun, Huang, Yu, Cao, Kozyrakis,
  Stoica, Gonzalez, Barrett, and Sheng]{zheng2024sglang}
Lianmin Zheng, Liangsheng Yin, Zhiqiang Xie, Chuyue Sun, Jeff Huang, Cody~Hao
  Yu, Shiyi Cao, Christos Kozyrakis, Ion Stoica, Joseph~E. Gonzalez, Clark
  Barrett, and Ying Sheng.
\newblock {SGLang}: Efficient execution of structured language model programs.
\newblock In \emph{Advances in Neural Information Processing Systems
  (NeurIPS)}, pages 62557--62583, 2024.

\bibitem[Zhou et~al.(2025)Zhou, Shu, Zhao, Wu, Liang, Xiao, Qin, Yang, Xiong,
  Zhang, Huang, and Liu]{zhou2025mlvu}
Junjie Zhou, Yan Shu, Bo Zhao, Boya Wu, Zhengyang Liang, Shitao Xiao, Minghao
  Qin, Xi Yang, Yongping Xiong, Bo Zhang, Tiejun Huang, and Zheng Liu.
\newblock {MLVU}: Benchmarking multi-task long video understanding.
\newblock In \emph{IEEE/CVF Conference on Computer Vision and Pattern
  Recognition (CVPR)}, 2025.

\bibitem[Zhu et~al.(2026)Zhu, Shi, Ge, Tan, Xu, Zhu, Kuen, Goswami, Jain, Chen,
  Tao, and Gu]{anon2026flare}
Yuchen Zhu, Jing Shi, Chongjian Ge, Hao Tan, Yiran Xu, Wanrong Zhu, Jason Kuen,
  Koustava Goswami, Rajiv Jain, Yongxin Chen, Molei Tao, and Jiuxiang Gu.
\newblock {FLARE}: Diffusion for hybrid language model.
\newblock \emph{arXiv preprint arXiv:2606.01774}, 2026.

\end{thebibliography}
}

\clearpage
\appendix
\onecolumn
\let\onecolumn\relax
\addtocontents{toc}{\protect\setcounter{tocdepth}{2}}
\makeatletter\renewcommand*\l@subsection{\@dottedtocline{2}{1.5em}{2.8em}}\makeatother
{\small\renewcommand{\contentsname}{Appendix Contents}\tableofcontents}
\vspace{1em}
\onecolumn
\section{Models and data}
\label{sec:assets}

We list every model and dataset behind a reported number and describe how we build the training data. Only the prompts and images come from the training datasets, and the target regenerates every response.

\subsection{Models and datasets}
\label{sec:app:assets}
\Cref{tab:assets} lists each model and dataset with its role.

\begin{table}[!ht]
\centering
\caption{\textbf{Models and datasets behind the reported numbers.}}
\label{tab:assets}
\footnotesize
\setlength{\tabcolsep}{4pt}
\begin{tabular}{@{}>{\raggedright\arraybackslash}p{0.17\linewidth}>{\raggedright\arraybackslash}p{0.50\linewidth}>{\raggedright\arraybackslash}p{0.29\linewidth}@{}}
\toprule
Role & Model or dataset & Use \\
\midrule
\multicolumn{3}{@{}l}{\emph{Models}} \\
Targets & Qwen3.5-4B~\cite{qwen2026qwen35} (\texttt{Qwen/Qwen3.5-4B}), 32 layers; Qwen3.5-2B (\texttt{Qwen/Qwen3.5-2B}), 24 layers; Qwen3.5-9B (\texttt{Qwen/Qwen3.5-9B}), 32 layers; Gated DeltaNet (GDN) layers with full attention every fourth layer & frozen; generate training responses \\
Ours & \method, 617M (4B), 388M (2B), 1,055M (9B) & all experiments \\
Trained baselines & DFlash~\cite{chen2026dflash} (634M; 386M for 2B, 1,292M for 9B); DFlash (full attn.\@), whose six draft layers all attend to the whole context (634M); DFlash+GDN head, which adds our GDN head to DFlash without the context pointer (786M); DSpark~\cite{anon2026dspark}, our reimplementation with DFlash's backbone and DSpark's head (762M; 513M for 2B, 1,419M for 9B); see \mainref{sec:exp:setup}; at 75K prompts also DFlash+GDN head with the pointer and successor read (\cref{sec:app:equipped}) and an EAGLE-3-style VLM drafter (\cref{sec:app:eaglevl}) & trained on our data and recipe \\
Public drafters & DFlash (released): \texttt{z-lab/Qwen3.5-4B-DFlash}, revision \texttt{9a1996c}, 634M; EAGLE-3~\cite{li2025eagle3}: community checkpoint \texttt{yuyijiong/Qwen3.5-4B-Eagle3}, 233M; the target's built-in multi-token-prediction (MTP) head & inference only \\
\midrule
\multicolumn{3}{@{}l}{\emph{Training data (prompts only)}} \\
Text, short & open-perfectblend (evol-CodeAlpaca, UltraInteract, UltraChat-200k~\cite{ding2023enhancing}, Orca-Math, MetaMathQA, UltraFeedback, Chatbot Arena 55k~\cite{zheng2023judging}, AutoIF); Nemotron-Post-Training-v2 (code, math, STEM, chat); CodeAlpaca-20k; OpenCodeInstruct; Magicoder-OSS-Instruct-75K; WildChat-1M (English, non-toxic); UltraChat & 1.2M-prompt mix; 75K slice for \mainref{tab:roadmap} \\
Text, long & LongAlign-10k~\cite{bai2024longalign}, LongAlpaca-12k, LongWriter-6k & short and long phases, by sample length (\cref{sec:app:packing}) \\
Image & LLaVA-OneVision-Data~\cite{li2024llava}, 27 single-image subsets, 77,745 prompts & multimodal phase \\
\midrule
\multicolumn{3}{@{}l}{\emph{Evaluation}} \\
Long multimodal & MMLongBench~\cite{wang2025mmlongbench} (MMLongBench-Doc~\cite{ma2024mmlongbench}, LongDocURL~\cite{deng2024longdocurl} and SlideVQA~\cite{tanaka2023slidevqa} pages; GovReport~\cite{huang2021efficient} as page images), DocVQA~\cite{mathew2021docvqa} pages (multi-page documents), MP-DocVQA~\cite{tito2022hierarchical}; Video-MME~\cite{fu2024video} long (with and without subtitles), LVBench~\cite{wang2024lvbench}, VDC~\cite{chai2025auroracap}, MLVU~\cite{zhou2025mlvu} & \mainref{sec:exp:longmm} \\
Long text & LongBench v2~\cite{bai2024longbench} (QA rewritten to step-by-step reasoning with quotes, thinking on and off; a separate set with the official chain-of-thought (CoT) prompt; summarization of its documents, built by us), Long Code Arena project-level completion~\cite{bogomolov2024long}, UltraChat-200k test (multi-turn), RULER-style~\cite{hsieh2024ruler} random-string retrieval and variable tracking (built by us) & \mainref{sec:exp:longtext,sec:exp:drafters}, 8K--128K \\
Agents & OpenHands trajectories on SWE-rebench~\cite{badertdinov2025swerebench} tasks (\nolinkurl{nebius/SWE-rebench-openhands-trajectories}), APIGen-MT-5k~\cite{prabhakar2025apigen}, Qwen3.5-9B ReAct rollouts on BrowseComp-Plus~\cite{chen2025browsecompplus} queries (\nolinkurl{lixiaochuan2020/acm-browsecompplus-train-rollouts-qwen3.5-9b}; no license stated, used only to build evaluation prompts) & \mainref{sec:exp:longtext,sec:exp:drafters}, 8K--128K \\
Short text & GSM8K~\cite{cobbe2021training}, MATH-500~\cite{hendrycks2021measuring,lightman2024lets}, HumanEval~\cite{chen2021evaluating}, MBPP~\cite{austin2021program}, MT-Bench~\cite{zheng2023judging}, SPEED-Bench~\cite{abramovich2026speedbench} & \mainref{tab:main}, \mainref{sec:exp:short} \\
Single images & MM-Vet~\cite{yu2024mmvet}, GQA~\cite{hudson2019gqa}, VizWiz~\cite{gurari2018vizwiz}, MME~\cite{fu2023mme} & \mainref{tab:main} \\
 & HR-Bench~\cite{wang2025hrbench} & \cref{sec:app:headabl,sec:app:retrain,sec:app:pointer,sec:dataeff}, \cref{tab:taskscore} \\
Deduplication & COCO Caption~\cite{chen2015microsoft}, LLaVA-Bench~\cite{liu2023visual}, TextVQA~\cite{singh2019towards}, ChartQA~\cite{masry2022chartqa}, ScienceQA~\cite{lu2022learn}, MathVista~\cite{lu2024mathvista} & \cref{sec:app:dedup}; ScienceQA-IMG, TextVQA, ChartQA also \cref{tab:taskscore} \\
\bottomrule
\end{tabular}
\end{table}

\subsection{Training prompts}
\label{sec:traindata}
\Cref{tab:mix} lists the public text sources. The primary text-prompt mix has 1,220,707 prompts and conversations. It combines a base set of 817,074 prompts with code, math and chat prompts added later.
Sources used as single-turn prompts contribute only the first user turn of each conversation. Prompts have at most 4,096 tokens, except the long-context prompts of 8K--38K tokens. We filter only WildChat, keeping its English, non-toxic subset. \Cref{sec:app:dedup} describes how prompts are deduplicated against each other and against the evaluation sets.

\begin{table}[!ht]
\centering
\caption{\textbf{Text prompt sources.} Counts are prompts (conversations for added chat). $\times$\,3: three responses per Nemotron-v2 code problem, each counted.}
\label{tab:mix}
\footnotesize
\begin{tabular}{@{}l>{\raggedright\arraybackslash}p{0.66\linewidth}r@{}}
\toprule
Part & Sources (prompts) & Prompts \\
\midrule
Base, code & Nemotron-v2 code (27,616 problems $\times$ 3), OpenCodeInstruct (70,000), evol-CodeAlpaca (70,000), UltraInteract (40,000), Magicoder-OSS (30,000), CodeAlpaca-20k (19,808) & 312,656 \\
Base, math & Nemotron-v2 math (102,527), Orca-Math (45,000), MetaMathQA (30,000) & 177,527 \\
Base, chat and STEM & UltraChat-200k (120,000), Nemotron-v2 chat (60,000), UltraFeedback (40,000), Nemotron-v2 STEM (40,000), Chatbot Arena (30,000), AutoIF (20,000) & 310,000 \\
Base, long context & LongAlign-10k (6,618), LongWriter-6k (5,326), LongAlpaca-12k (4,947) & 16,891 \\
\midrule
Added code & OpenCodeInstruct (224,860), Magicoder-OSS (38,334), evol-CodeAlpaca (9,128), Nemotron-v2 code (6,049 $\times$ 3) & 290,469 \\
Added math & Orca-Math (30,000), MetaMathQA (20,000) & 50,000 \\
Added chat & Nemotron-v2 chat (34,475), WildChat-1M (21,689), UltraChat (3,502), UltraChat-200k (3,498) & 63,164 \\
\midrule
Total & & 1,220,707 \\
\bottomrule
\end{tabular}
\end{table}

\subsection{Responses}
\label{sec:app:responses}
The target generates the responses with vLLM~\cite{kwon2023vllm}, using the Qwen chat template without a system prompt. Multi-turn conversations are regenerated turn by turn. Each turn becomes one training sample, with the earlier regenerated turns as context.
Non-thinking responses use the model-card sampling (temperature 0.7, top-$p$ 0.8, top-$k$ 20, presence penalty 1.5) with up to 8,192 new tokens. The 53,353 base-set prompts (\cref{sec:traindata}) whose response hit this cap are regenerated with up to 16,384 tokens. All responses that remain truncated are dropped, which also removes responses that loop without ending. There is no other repetition filter, and responses that repeat but end within the cap stay in.
For a fixed 25\% of the base-set prompts (\cref{sec:traindata}), chosen by prompt hash, a thinking response replaces the non-thinking one (temperature 1.0, top-$p$ 0.95, top-$k$ 20, presence penalty 1.5, up to 16,384 tokens). There are 168,993 such samples. If a thinking response is truncated, the prompt keeps its non-thinking response. Prompt and response together are capped at 40,000 tokens, and long-context prompts get up to 32,768 new tokens.
The training labels are the target's greedy tokens after each response prefix. Sampling decides only which contexts the drafter sees. A vLLM server on each training host computes the target's hidden states and labels on the fly.

\subsection{Training sets and packing}
\label{sec:app:packing}
The text samples are split by length into a short set and a long set, which feed the short and long training phases (\cref{sec:app:recipe}).
The short set contains the 1,160,869 samples of at most 8,192 tokens (1.80B tokens). The long set contains the 64,377 longer samples plus 116,441 replayed short samples (180,818 samples, 996M tokens). The long samples come from the long-context prompts and from long thinking, math and code responses. LongWriter-6k responses average about 2K tokens, so they mostly stay in the short set.
The last 2\% of each set is held out for validation.
Short samples are packed into 8,192-token sequences (about 222K per epoch) and long samples into 40,960-token sequences. Packed samples keep their document boundaries. Each drafter attends only within the document of the anchor (the block start, \cref{sec:app:anchors}). GDN states and convolution histories reset at every document start, and the target's hidden states are computed separately for each sample. The packing sampler has a fixed seed, so every drafter sees the same sequences in the same order.

\subsection{Multimodal data}
\label{sec:app:mmdata}
The multimodal phase uses 77,745 single-image prompts: the first user turn of single-image conversations from 27 LLaVA-OneVision subsets. They cover description (26,000), OCR (16,745), charts, documents and tables (17,000), and math and science (18,000).
One-word answers carry little training signal for a drafter, so we replace short-answer instructions such as ``answer with a single word'' with a request to explain the answer. Each image is resized to at most $1{,}024\times32\times32$ pixels, or 1,024 visual tokens.
The target answers in non-thinking mode with the sampling settings of \cref{sec:app:responses} and up to 4,096 new tokens. The 929 responses (1.2\%) that hit this cap are kept. Each epoch mixes all image samples (65.9M tokens) with a fixed random draw of 64,384 short-set text samples (99M tokens). This puts image and text tokens at a 40:60 ratio. We capture the hidden states of the image samples offline and those of the text samples on the fly.
No video or multi-page document appears in training. The long multimodal results measure transfer from single images and long text.

\subsection{Deduplication and contamination checks}
\label{sec:app:dedup}
Text prompts are deduplicated by exact match of their whitespace-normalized text. A prompt is dropped if any of its user turns is already in the mix or in an evaluation set. We also drop prompts that share a word 13-gram with a prompt of the short-text benchmarks (MT-Bench, GSM8K, MATH-500, HumanEval, MBPP, SPEED-Bench) or of our held-out evaluation splits. Two parts of the mix use a narrower filter. Prompts reused from an earlier version of the mix are deduplicated by id only. The 18,147 code samples and the function-level code prompts are checked against the benchmarks only.

An image is dropped if its exact pixel hash or its 256-bit perceptual difference hash (dHash; within 10 bits) matches an image of the full ChartQA test, ScienceQA-IMG test, MathVista testmini, LLaVA-Bench, TextVQA val or COCO Caption val splits. This drops 4,404 images. We also drop 375 prompts whose question equals an evaluation question, and keep one prompt per image. The image filter above does not cover the four single-image sets of \mainref{tab:main}. We therefore compare the multimodal-phase training images with every image of these sets and of HR-Bench, and with every page and sampled frame of the long-document and long-video sets except MLVU. Four MM-Vet images and one slide in one document-QA prompt match training images. The reported results include them; excluding them changes no reported lead by more than 0.5 points.

\section{Training details}
\label{sec:details}

This section describes how we train \method and the trained baselines, including our DSpark reimplementation, and what changes for Qwen3.5-2B and 9B.
We will release the checkpoints, training and evaluation code and scripts.

\subsection{Training loss}
\label{sec:loss}
Every drafter we train minimizes a position-weighted cross-entropy on the target's greedy tokens. \method adds a feature term that pulls the entry projection's output for the anchor slot (slot 0) toward the target's input to layer 28:
\begin{equation}
  \mathcal{L} = \sum_{j=1}^{B-1} w_j\,\mathrm{CE}\bigl(\lambda_j, y^{*}_{a+j}\bigr) + 0.1\,\Bigl(1-\cos\bigl(\hat x^{(28)}_{a}, x^{(28)}_{a}\bigr)\Bigr).
  \label{eq:loss}
\end{equation}
Here $a$ is the anchor position, $B=16$ the block size (\mainref{sec:background}), $\lambda_j$ are the logits of slot $j$ (\mainref{eq:head}), $y^{*}_{a+j}$ is the target's greedy token, $x^{(28)}_a$ is the target's input to layer 28 at the anchor and $\hat x^{(28)}_a$ is the entry projection's estimate of it (\mainref{eq:lift}). The weights $w_j$ follow D-PACE~\cite{anon2026dpace} with its parameter set to 0.5. D-PACE is a smooth surrogate of the expected acceptance length (AL), the number of tokens committed per round (\mainref{sec:background}). \method's 2B and 9B runs, and DSpark at every size, compute this loss with a fused cross-entropy kernel instead of a chunked one.

\subsection{Training phases}
\label{sec:app:recipe}
Training on the target's responses has three phases (\cref{tab:recipe}): a short and a long phase on text, then a multimodal phase.
All phases use AdamW~\cite{loshchilov2019adamw} (\cref{tab:trainsettings}). Each step trains one packed sequence per trainer GPU, without gradient accumulation. The other GPUs of each 8-GPU host run the vLLM server.
Each phase starts from the final checkpoint of the previous phase, with a fresh optimizer and its own warmup and cosine schedule.
The target, the token embedding, the final norm and the LM head stay frozen. \method's inherited layers start from the target's weights and train at 0.1 times the peak learning rate, except the key and value path of layer 31, which stays frozen. All other drafter parameters train at the full rate.
For the 75K-prompt ablations (\mainref{tab:roadmap}), we take a fixed 9.2\% hash slice of the 817,074-prompt base set (\cref{sec:traindata}), about 75K prompts. The slice has no thinking responses and none of the later additions. These runs drop responses that hit the 8,192-token cap. We train the 75K \method and DFlash with three training seeds and the intermediate ablation drafters of \mainref{tab:roadmap} with one. Where a 75K drafter goes through a multimodal phase (\cref{sec:app:retrain,sec:app:eaglevl}), that phase is the multimodal phase of \cref{tab:recipe} shortened to one epoch.

\begin{table}[!ht]
\centering
\caption{\textbf{Training phases.} Qwen3.5-4B unless noted. Samples and tokens include the 2\% validation hold-out. LR: peak learning rate. GPUs: total, with trainer GPUs in parentheses (the rest run vLLM). Multimodal steps vary slightly across drafters. Short and long slice: the 75K-prompt data, split by the same length rule. On 2B and 9B, each target regenerates the responses, so sample and token counts differ from the 4B.}
\label{tab:recipe}
\footnotesize
\begin{tabular}{@{}llrrrrrrr@{}}
\toprule
Phase & Data & Samples & Seq.\ length & Tokens / epoch & Epochs & Steps & LR & GPUs \\
\midrule
Short & short set & 1,160,869 & 8,192 & 1.80B & 6 & 110,999 & $8.5\times10^{-4}$ & 16 (12) \\
Long & long set & 180,818 & 40,960 & 996M & 1 & 3,057 & $2.8\times10^{-4}$ & 16 (8) \\
Multimodal & images + text & 77,745 + 64,384 & 8,192 & 65.9M + 99M & 3 & 5,080--5,083 & $2.8\times10^{-4}$ & 16 (12) \\
\midrule
2B short & short set & 1,075,524 & 8,192 & 1.55B & 6 & 95,564 & $8.5\times10^{-4}$ & 32 (24) \\
2B long & long set & 214,147 & 40,960 & 1.48B & 1 & 4,664 & $2.8\times10^{-4}$ & 16 (8) \\
2B multimodal & images + text & 77,745 + 70,549 & 8,192 & 67.4M + 102M & 3 & 5,190--5,191 & $2.8\times10^{-4}$ & 16 (12) \\
9B short & short set & 1,145,505 & 8,192 & 1.71B & 6 & 105,359 & $8.5\times10^{-4}$ & 16 (12) \\
9B long & long set & 197,211 & 40,960 & 1.18B & 1 & 3,670 & $2.8\times10^{-4}$ & 16 (8) \\
9B multimodal & images + text & 77,745 + 66,735 & 8,192 & 65.7M + 99M & 3 & 5,068--5,069 & $2.8\times10^{-4}$ & 16 (12) \\
\midrule
75K short & short slice & 68,513 & 8,192 & 98.5M & 6 & 14,866 & $6\times10^{-4}$ & 8 (5) \\
75K long & long slice & 8,329 & 40,960 & 29.5M & 2 & 292 & $2\times10^{-4}$ & 8 (5) \\
\bottomrule
\end{tabular}
\end{table}

\subsection{Anchors}
\label{sec:app:anchors}
We sample block starts (anchors) from each packed sequence, and each anchor supervises one block of the loss in \cref{eq:loss}. A sequence has up to 2,400 anchors in the 8,192-token phases. In the 40,960-token long phase it has 3,584 in the full 1.2M-prompt runs and 2,400 in the 75K runs.

\subsection{Training settings}
\label{sec:app:trainsettings}
\Cref{tab:trainsettings} lists the training settings.

\begin{table}[!ht]
\centering
\caption{\textbf{Training settings.} Qwen3.5-4B unless noted. 2B and 9B data sizes, steps and GPU layouts: \cref{tab:recipe}.}
\label{tab:trainsettings}
\footnotesize
\setlength{\tabcolsep}{3pt}
\begin{tabular}{@{}>{\raggedright\arraybackslash}p{0.20\linewidth}>{\raggedright\arraybackslash}p{0.76\linewidth}@{}}
\toprule
Hardware & A100 80GB, 8 per host; per-phase layout in \cref{tab:recipe} \\
Precision & bf16 autocast; fp32 master weights in the short and multimodal phases, bf16 in the long phases \\
Optimizer & AdamW ($\beta_1{=}0.9$, $\beta_2{=}0.999$, $\epsilon{=}10^{-8}$), weight decay 0, gradient clipping at norm 1.0, cosine schedule with 4\% warmup \\
Batch & one packed sequence per trainer GPU per step: 8,192 tokens (short, multimodal), 40,960 (long) \\
Compute, 4B & about 1,600 GPU-hours for \method, 1,700 for DFlash and 1,300 for DSpark, all phases; phases without logged job time count wall time $\times$ 16 GPUs, including the vLLM servers, so these are upper bounds. Drafter training FLOPs: $3.2\times10^{20}$, $3.5\times10^{20}$ and $3.7\times10^{20}$. Regenerating the text responses took 584 GPU-hours, including failed attempts and an earlier regeneration that is only partly reused. Training the five 75K rows of \mainref{tab:roadmap} took 564 GPU-hours, and seeds 1 and 2 of \method and DFlash 445 \\
Compute, 2B\,/\,9B & 825\,/\,1,758 GPU-hours for \method, 1,018\,/\,1,862 for DFlash and 1,054\,/\,1,876 for DSpark, all phases, from logged job time; regenerating the text responses took 200.5\,/\,341.8 GPU-hours and the SGLang evaluations about 113\,/\,188 GPU-hours \\
Software & vLLM 0.30.0 (online hidden states and response regeneration), Transformers 5.16.1 (training environment), PyTorch 2.13.0 \\
\bottomrule
\end{tabular}
\end{table}

\subsection{DSpark and the other trained baselines}
\label{sec:app:baselines}
The four DFlash-based baselines are DFlash, DFlash (full attn.\@), DFlash+GDN head and DSpark. They use the same data, order, schedule and anchors as \method. Our 4B DFlash fuses the hidden states of target layers 2, 6, \dots, 30. DFlash (full attn.\@) reuses DFlash's short phase and retrains only the long phase. In the multimodal phase and at inference (\cref{tab:settings}), \method uses the target's multimodal rotary positions on image tokens and the four DFlash-based baselines use 1D positions, as in DFlash. Before the multimodal phase, when no drafter has seen an image, \method's AL on the 216 long multimodal prompts is already 14\% above DFlash's (\cref{fig:dataeffmm}).
Our DSpark pairs DFlash's backbone (634M) with DSpark's head~\cite{anon2026dspark}, a rank-256 Markov head (127M parameters) that maps the previous token through $W_1\in\mathbb{R}^{V\times256}$ and $W_2\in\mathbb{R}^{256\times V}$ ($V$ the vocabulary size) to a logit bias.
The original DSpark adds a total-variation distribution-matching loss and a confidence loss. We omit both, along with the confidence head, and train only with our position-weighted cross-entropy (\cref{sec:loss}). The confidence head only sets the verification budget at serving time and does not change the drafted tokens, so it does not affect AL under greedy verification. %
At inference, our DSpark uses the fused DSpark path (\cref{sec:app:impl}), batched across requests in the concurrency sweep (\cref{sec:app:serving}). Like \method's head, it applies its learned bias to the 65,536 most frequent tokens (\cref{tab:settings}).

\subsection{Qwen3.5-2B}
\label{sec:app:q2b}
The 2B target has 24 layers (full attention at layers 3, 7, \dots, 23), hidden size 2,048 and 2 KV heads per attention layer. \method inherits layers 20--23, and its entry projection reads the KV rows of attention layers 19 and 23. DFlash fuses the hidden states of layers 2, 5, 8, 11, 13, 16, 19 and 22.
The 2B target regenerates the same prompts with the same settings. Its chat template defaults to non-thinking, so every request sets the thinking mode explicitly.
\method, DFlash and DSpark follow the 4B recipe and anchors (\cref{sec:app:anchors}). The 2B short phase splits each sequence's anchors across two GPUs, so its 24 trainer GPUs keep the 4B global batch of 12 sequences.
On the 2B target, \method is faster than DSpark on the long sets of \mainref{tab:main} except long text at 8K, although the Video-MME interval includes 0 (\cref{tab:ci}). After the multimodal phase, it is also significantly faster than DSpark at the longest length of three of the six further sets of \cref{tab:longmm} (\cref{sec:app:bench}): by 19.0\% on multi-page documents (128K), 34.5\% on document QA (64K) and 18.3\% on the Video-MME quote-summary set. On VDC and LVBench it is 0.7\% and 2.8\% slower. No task-score difference on the 2B target is significant: every 95\% confidence interval (CI) on the text and multimodal sets includes 0, both for each drafter versus autoregressive decoding and for \method versus DSpark.

\subsection{Qwen3.5-9B}
\label{sec:app:q9b}
The 9B target has the same layout as the 4B (32 layers, full attention at layers 3, 7, \dots, 31), with hidden size 4,096, 4 KV heads per attention layer and an untied embedding and LM head. \method inherits layers 28--31, and its entry projection reads the KV rows of attention layers 27 and 31 (1,055M trainable parameters). DFlash fuses the hidden states of layers 2, 6, \dots, 30 and keeps six draft layers at the target's width (1,292M parameters), as in the released 9B DFlash. Both layer choices follow the 4B setup.
Both drafters train on the 1.2M prompts, with responses regenerated by the 9B target. They use the 4B schedule, anchors and multimodal phase. On the 9B target we also trained DSpark with the same recipe (1,419M parameters). On 9B, \mainref{tab:main} compares \method with DFlash only; 9B DSpark results are in \cref{tab:ci,tab:family}.

\subsection{One drafting round}
\label{sec:app:round}
Like DFlash, \method drafts in parallel: its layers process all 16 slots of a block in one forward pass, with slot $j$ at position $a+j$, and the block is not refined iteratively. Besides the exact lookups of \mainref{sec:pointer}, \method differs from DFlash in four ways:
\begin{itemize}
\item \emph{Slot inputs.} DFlash embeds the anchor and 15 mask tokens. \method estimates each slot's layer-28 input from the target's memory (\mainref{eq:lift}).
\item \emph{Context.} DFlash's layers attend to their own draft KV cache, which a drafter prefill builds from fused target hidden states. \method's GDN layers start from the target's GDN states, and its layer 31 reads the target's layer-31 KV cache.
\item \emph{Attention within the block.} In DFlash, full-attention layers are bidirectional within the block and sliding-window layers are causal. DFlash (released) and our DFlash have five sliding-window layers and one full layer. DFlash (full attn.\@) makes all six layers full, so all six are bidirectional within the block. In \method, every layer is causal within the block: the GDN layers process the slots in order, and layer 31 uses a causal mask.
\item \emph{Dependence on earlier drafts.} DFlash predicts all drafts from this one pass. \method, like DSpark, adds a sequential head that conditions each slot on the drafts before it.
\end{itemize}
A round of \method has four steps:
\begin{enumerate}
\item The entry projection maps the anchor's embedding and the newest rows of the target's caches to an input for each of the 16 slots; slot 0 holds the anchor (\mainref{eq:lift}).
\item In one pass over all slots, layers 28--30 run on copies of the target's GDN states and convolution histories, and layer 31 attends to the target's KV cache and to the slots up to its own. Its successor read adds the values that follow the 8 best-matching positions (\mainref{sec:pointer}).
\item The head drafts $\hat y_1,\dots,\hat y_{15}$ in order, each from $h_j$ and the previous token, with the context pointer (\mainref{eq:head,eq:pointer}). All 15 steps run in one kernel (\cref{sec:app:impl}).
\item The target verifies the block in one pass and commits the accepted drafts plus a bonus token, which becomes the next anchor. Only the states, convolution histories and KV rows of the accepted tokens are retained.
\end{enumerate}
The drafter then discards its copies of the GDN states and convolution histories, so it never writes the target's memory. Training runs the same computation at each sampled anchor (\cref{sec:app:anchors}) and supervises slots $1,\dots,15$ with \cref{eq:loss}, except that the head is fed the target's tokens instead of its own drafts.

\section{Evaluation protocol}
\label{sec:app:eval}

This section gives the serving settings, metrics, implementation and benchmarks behind every speed measurement. Comparisons in \mainref{tab:main} use four timing runs, with GPUs swapped between runs.

\subsection{Serving settings}
\label{sec:settings}
\Cref{tab:settings} lists the serving settings.
Multimodal runs use a static memory fraction of 0.60, as SGLang keeps vision-encoder and prefill activations outside the static pool. At 0.75, even autoregressive decoding runs out of memory on a 1,152-frame Video-MME prompt. On 40 sampled 128K document-QA and GovReport prompts, raising the fraction to 0.75 leaves \method's lead over DFlash nearly unchanged (\cref{sec:app:serving}). In the 4B batch-1 text comparisons with DSpark (short text, long text and agents), both drafters use 0.5 instead of 0.75 or 0.85, which at batch size 1 changes only the KV-pool size.

\begin{table}[!ht]
\centering
\caption{\textbf{Serving settings.} The same for Qwen3.5-2B, 4B and 9B except where noted.}
\label{tab:settings}
\footnotesize
\setlength{\tabcolsep}{3pt}
\begin{tabular}{@{}>{\raggedright\arraybackslash}p{0.20\linewidth}>{\raggedright\arraybackslash}p{0.76\linewidth}@{}}
\toprule
Engine & SGLang 0.5.21, FlashInfer~\cite{ye2025flashinfer} 0.6.18, PyTorch 2.13.0, CUDA 13.0, Transformers 5.12.1 (serving environment); CUDA graphs on, prefix cache off, chunked prefill 8,192 \\
Hardware & one A100 80GB per server (no tensor parallelism); the two drafters of a comparison run on the two GPUs of one host \\
Precision & bf16 weights and KV cache; \method's GDN states in fp32; the logit-bias table of \method's head (65,536 tokens) stored in fp8 (e4m3, per-row scale) and multiplied in fp16 with fp32 accumulation; DSpark's head in bf16 \\
Attention & FlashInfer (EAGLE-3 draft: Triton) \\
Positions & each drafter's native positions: the target's multimodal rotary positions in \method's inherited layers, 1D positions in the DFlash-based drafters, as in DFlash's design \\
Logit bias & \method and DSpark use their learned bias on the 65,536 most frequent tokens \\
Context length & 40,960 (short text), 135,168 (long text, agents), 141,312 (multimodal) \\
Memory & static memory fraction (weights and KV cache): 0.75 for short text, 0.85 for long text and agents (0.5 for both drafters in the 4B batch-1 DSpark text comparisons), 0.60 for multimodal; within a comparison, every method, including autoregressive decoding, uses the same value \\
Generation & greedy; short text with thinking, up to 4,096 tokens; long text 1,024 tokens (3,072 for LongBench v2 QA with thinking, 512 for variable tracking); agents 1,024 without thinking; document prompts 1,024, GovReport and Video-MME long + subtitles 2,048, without thinking; truncated outputs kept \\
Visual inputs & single images resized to at most 1,024 tokens; document pages at up to 2,464 tokens; Video-MME long at 1,152 frames of $608\times352$ (120,384 tokens); 128-frame sets at $896\times480$; HR-Bench at a 16,384-token cap \\
Timing & decode time from the first to the last streamed token, so prefill and vision encoding are excluded \\
\bottomrule
\end{tabular}
\end{table}

\subsection{Metrics}
\label{sec:app:metrics}
\Mainref{sec:exp:setup} defines decode speed, speedup and relative decode speed, and \mainref{sec:background} defines AL. Decode speed excludes the first output token, which prefill produces (\cref{tab:settings}, Timing).
We compute AL as a set's output tokens divided by its verification rounds. These output tokens include each prompt's first token, so this AL is slightly above the mean number of tokens committed per round. Under greedy verification, that mean is one (the bonus token) plus the sum over draft positions $k$ of the share of rounds in which drafts $1,\dots,k$ are all accepted (\cref{sec:app:posdecay}). Relative values are computed from unrounded measurements, so they can differ by a few tenths of a point from ratios of the printed values.

\Cref{tab:ci} gives 95\% confidence intervals for the comparisons of \mainref{tab:main}. Each interval comes from a paired bootstrap over prompts with 2,000 draws (seed 0). A draw resamples the same prompts for both drafters and for all four GPU-swapped runs. We call a difference significant when its 95\% interval excludes 0.
The intervals cover prompt sampling and run-to-run timing. They do not cover training randomness, because each drafter at 1.2M prompts is trained with one seed. We measure training-seed variation at 75K prompts, where \method and DFlash have three seeds each (\cref{sec:app:recipe}). At that scale, the AL lead on the short-prompt AL set (\cref{sec:app:bench}) has a standard deviation of 1.4 points (\cref{sec:dataeff}). The speed lead on 90 long-text prompts varies by 4.1 points across the three seeds (\cref{sec:app:retrain}).

\begin{table*}[!ht]
\centering
\caption{\textbf{Every pooled long-input lead is significant.} Relative decode speed (\%) of \method over each baseline [95\% CI]. Doc.\ QA to the last row: drafters after the multimodal phase; single images: four standard sets. Documents: document QA and GovReport pooled. Long multimodal, all: Documents plus Video-MME long with subtitles (1,152 frames). On 2B, the Video-MME and ``Long multimodal, all'' rows have 55 and 215 prompts. 16K and 64K results: \cref{tab:longtext} (Qwen3.5-4B) and \cref{tab:family} (without synthetic retrieval). Per-set long-input intervals that include 0: every 8K cell except Qwen3.5-4B vs.\ DFlash; on Qwen3.5-4B, document QA vs.\ DSpark; on Qwen3.5-2B, both Video-MME cells; on Qwen3.5-9B, Video-MME vs.\ DSpark. The Qwen3.5-9B no-synthetic-retrieval interval against DSpark only just excludes 0. The Qwen3.5-9B DSpark column is not part of \mainref{tab:main}.}
\label{tab:ci}
\footnotesize
\setlength{\tabcolsep}{2.4pt}
\begin{tabular}{@{}lrrrrrr@{}}
\toprule
& \multicolumn{2}{c}{Qwen3.5-4B} & \multicolumn{2}{c}{Qwen3.5-2B} & \multicolumn{2}{c}{Qwen3.5-9B} \\
\cmidrule(lr){2-3}\cmidrule(lr){4-5}\cmidrule(l){6-7}
Set ($n$) & vs.\ DFlash & vs.\ DSpark & vs.\ DFlash & vs.\ DSpark & vs.\ DFlash & vs.\ DSpark \\
\midrule
Short text (150) & $+0.6$ [$-1.7$, 2.9] & $-7.8$ [$-10.1$, $-5.5$] & $+2.4$ [$-2.4$, 7.7] & $-4.4$ [$-8.2$, $-0.1$] & $+1.8$ [0.0, 3.5] & $-5.2$ [$-7.2$, $-2.8$] \\
Long text, 8K (70) & $+4.2$ [0.1, 8.6] & $+1.1$ [$-5.6$, 9.5] & $+1.3$ [$-5.3$, 8.5] & $-1.5$ [$-7.8$, 5.1] & $+2.3$ [$-2.1$, 6.9] & $-3.3$ [$-7.3$, 1.3] \\
\quad 32K (70) & $+14.7$ [9.2, 21.0] & $+8.9$ [2.9, 15.6] & $+21.7$ [14.2, 29.8] & $+18.7$ [8.7, 30.9] & $+16.1$ [10.5, 23.5] & $+9.2$ [3.3, 16.8] \\
\quad 128K (70) & $+28.7$ [18.8, 41.4] & $+27.1$ [15.2, 42.3] & $+45.6$ [31.3, 63.9] & $+42.1$ [28.9, 58.9] & $+32.1$ [22.9, 45.1] & $+24.4$ [15.9, 36.3] \\
\quad all (350) & $+16.9$ [13.5, 20.7] & $+12.2$ [8.3, 16.6] & $+23.6$ [18.4, 29.3] & $+20.7$ [15.7, 26.4] & $+16.2$ [12.8, 20.0] & $+9.3$ [6.1, 13.0] \\
\quad no synth.\ retrieval (300) & $+9.0$ [6.6, 11.7] & $+4.2$ [1.3, 7.9] & $+13.4$ [9.7, 17.6] & $+10.7$ [7.2, 14.6] & $+9.1$ [6.5, 12.0] & $+2.4$ [0.1, 4.9] \\
Doc.\ QA, 128K (100) & $+11.8$ [0.7, 20.3] & $+5.1$ [$-4.9$, 12.8] & $+12.8$ [7.4, 17.7] & $+9.3$ [5.4, 13.6] & $+21.9$ [18.5, 26.0] & $+13.9$ [9.6, 18.4] \\
GovReport, 128K (60) & $+19.4$ [17.4, 21.3] & $+10.1$ [8.3, 11.9] & $+18.6$ [16.3, 20.9] & $+12.3$ [10.0, 14.6] & $+16.5$ [14.6, 18.5] & $+10.1$ [8.1, 12.2] \\
Video-MME, 128K (56) & $+14.4$ [9.1, 20.5] & $+8.0$ [2.0, 14.7] & $+8.2$ [$-2.9$, 21.1] & $+4.9$ [$-3.1$, 15.2] & $+11.6$ [8.2, 15.3] & $+2.4$ [$-0.9$, 5.7] \\
Documents (160) & $+17.1$ [12.7, 20.3] & $+8.6$ [4.6, 11.5] & $+15.6$ [11.8, 18.6] & $+10.3$ [7.5, 12.9] & $+17.7$ [15.9, 19.5] & $+10.7$ [9.0, 12.6] \\
Long multimodal, all (216) & $+15.4$ [11.7, 19.4] & $+8.2$ [4.1, 12.3] & $+10.9$ [4.0, 19.0] & $+6.8$ [1.9, 13.5] & $+14.3$ [12.1, 16.6] & $+6.1$ [4.0, 8.4] \\
Single images (324) & $-0.7$ [$-1.8$, 0.4] & $-6.0$ [$-6.9$, $-4.9$] & $-1.4$ [$-3.7$, 0.5] & $-6.3$ [$-7.3$, $-5.3$] & $+2.5$ [1.1, 3.8] & $-3.3$ [$-4.2$, $-2.3$] \\
\bottomrule
\end{tabular}
\end{table*}

\subsection{Implementation}
\label{sec:app:impl}
All drafters in \mainref{tab:main} (\method, DFlash and DSpark, each also in its multimodal version) run a fused draft path in SGLang. DFlash (released), DFlash (full attn.\@) and DFlash+GDN head run the same fused DFlash path. DFlash+GDN head adds \method's head kernel, without the pointer but with the same 65,536-token fp8 table. Stock SGLang DSpark, EAGLE-3 and the MTP head run unmodified SGLang code and serve only as references.
The fused DFlash path keeps the stock checkpoint format and DFlash worker but replaces the draft forward pass with our Triton kernels. These kernels fuse each norm with the preceding residual add and with the reduction of split-K matrix-multiply partials. The path also skips the stock draft runner's per-round batch and attention-metadata setup. Capturing the draft step in a CUDA graph and folding its greedy head into the graph are stock SGLang features.
The fused DSpark path runs DSpark's head on the fused DFlash backbone in the same graph and picks each draft from 512 candidate tokens instead of the full vocabulary.
\method's head is one persistent kernel that runs the 15 sequential head steps (one per draft slot) in a single launch, with the fp8 logit-bias table of the 65,536 most frequent tokens split across the shared memory of all streaming multiprocessors (SMs). The 15 steps take 0.35\,ms, compared with 0.80\,ms for a persistent Triton loop and 3.90\,ms for a PyTorch loop.

At batch size 1, the fused paths speed up the baselines and narrow \method's lead. Fused DFlash decodes 14.1\% faster than stock SGLang DFlash on short text at equal AL, and between 2\% slower and 4\% faster on long text. Fused DSpark decodes 23\% faster than stock SGLang DSpark on short text and 18\% faster on long text, with an AL within 2\% of stock DSpark's. On short text, \method is 1.2\% faster than fused DFlash (\cref{tab:short} and \mainref{tab:drafters}); combined with the 14.1\% above, this puts it about 15\% ahead of stock SGLang DFlash.

Besides the four differences listed in \mainref{sec:exp:setup}, two serving approximations change AL but not the committed tokens. Drawing DSpark's drafts from 512 candidates changes its AL by 2\% or less relative to stock DSpark's full-vocabulary chain. \method's 65,536-token table lowers its AL by 1.4\% (2.2\% on 8K--19K-token prompts) relative to the full-vocabulary head it was trained with. On 49 long-text prompts, we also replay the served outputs offline and recompute each round's drafts. \method's served AL is 0.07--0.19 tokens per round below this replay at 8K, 32K and 128K, while DFlash's and DSpark's are within 0.03 of their replays at 32K and 128K. At 8K and 32K, the gap matches the AL reduction from \method's 65,536-token table; at 128K it is larger. At 32K and 128K, \method's AL lead is about 1.5--4\% larger in this replay than in the served comparisons. %

Every drafter passes the teacher-forced greedy check (\cref{sec:app:lossless}). The batched versions produce drafts bitwise identical to batch size 1 (\method checked up to batch size 7 at 32K tokens). Under load, SGLang's stock batched DFlash worker is faster than the per-request fused step, so the concurrency sweep (\cref{sec:app:serving}) uses a batched fused DFlash, which is 0--3\% faster than stock.

\subsection{Benchmarks}
\label{sec:app:bench}
\Cref{tab:assets} lists the sources and their roles.

\paragraph{Long multimodal.}
The three 128K sets of \mainref{tab:main} have 216 prompts in all: 100 document-QA prompts from MMLongBench~\cite{wang2025mmlongbench}, 60 summarizations of GovReport~\cite{huang2021efficient} reports rendered as page images, and 56 dialogue summaries of Video-MME~\cite{fu2024video} long videos with subtitles at 1,152 frames (Video-MME long + subtitles). On Qwen3.5-2B, one Video-MME prompt whose output is a single token is excluded, leaving 55 Video-MME and 215 long multimodal prompts.
We build the \emph{multi-page documents} from single DocVQA~\cite{mathew2021docvqa} validation pages of at most 1,024 tokens. Each prompt draws pages at random from many DocVQA documents until it reaches its length (about 6, 31, 63 and 129 pages at 8K, 32K, 64K and 128K). It labels every page and asks about one page placed at random. The instruction asks for the page that holds the answer, a quote of the relevant text, the answer and an explanation. The other page-image sets are MMLongBench document QA at shorter lengths (built on MMLongBench-Doc~\cite{ma2024mmlongbench}, LongDocURL~\cite{deng2024longdocurl} and SlideVQA~\cite{tanaka2023slidevqa} pages), MMLongBench's summarization of GovReport reports rendered as pages, and MP-DocVQA~\cite{tito2022hierarchical}, which has 60 prompts of 8--20 pages.
The long-video sets are Video-MME long with and without subtitles, LVBench~\cite{wang2024lvbench}, VDC~\cite{chai2025auroracap} and the 39 longest videos of MLVU~\cite{zhou2025mlvu}. \Cref{tab:longmm} uses 32 multi-page document prompts at each of 8K, 32K, 64K and 128K tokens, and 36 MMLongBench document-QA questions at each of four lengths from 8K to 64K.

\paragraph{Prompt formats of the long multimodal sets.}
Each document-QA prompt uses MMLongBench's 128K page list: the document that holds the answer, plus distractor documents for 64 of the 100 prompts; on average, a prompt has 72 pages from 2.9 documents. The 128K is MMLongBench's nominal setting, and pages are not enlarged to the per-page cap, so the prompts have 61K--103K tokens (median 98K). The instruction comes first and asks for the answer, the pages that hold it, a verbatim quote and a short explanation. Each page image is labeled, and the question comes last.
Each GovReport prompt gives the first 51 pages of one report (all 50 for the 20 shorter reports), each rendered at up to 2,464 visual tokens (about $1376\times1792$ pixels), and asks for a summary of about 550 words covering why the study was done, what it found and what it recommends. These prompts have 121K--124K tokens.
Each Video-MME prompt gives 1,152 frames at $608\times352$ and the subtitle lines at the sampled frame times, as plain text without timestamps. The 56 prompts cover 28 videos, each once with the subtitles after the video and once with them before it. The instruction, always last, asks for a detailed chronological summary that quotes key dialogue verbatim.
Mean output lengths are 150 tokens for document QA, 564 for GovReport and 1,255 for Video-MME. On Video-MME, 29\% of outputs hit the 2,048-token limit.
The document-QA, multi-page-document, subtitled Video-MME and LongBench v2 QA prompts ask for quotes; GovReport does not. Results with the quote request removed are in \cref{sec:app:quote,sec:app:dqsizes}. \Cref{sec:app:family} compares long-text families with and without it, and \cref{sec:app:pointer} disables the context pointer (\mainref{sec:pointer}), which proposes copies of earlier text tokens. In document QA, the requested quotes lie in page images.

\paragraph{Long text.}
The long-text suite has 350 prompts from seven families, 70 at each of five lengths from 8K to 128K tokens. The families are LongBench v2~\cite{bai2024longbench} QA with and without thinking, summarization of LongBench v2 documents, repository code completion~\cite{bogomolov2024long}, multi-turn chat, and two synthetic RULER-style~\cite{hsieh2024ruler} families that we build: variable tracking and \emph{synthetic retrieval}, which asks for random strings from far back in the context. We rewrite the LongBench v2 QA prompts from multiple choice to step-by-step reasoning that quotes the relevant passages (\cref{sec:app:family}).
Row All of the long-text block of \mainref{tab:main} pools all 350 prompts, and the row below it reports the 300 without synthetic retrieval. Some intermediate results use the \emph{105-prompt subset}, made of the first 5 prompts of each family at 8K, 32K and 128K in the suite's file order (set by seeded shuffles). We fixed the subset before any measurement, and each of its documents appears at all three lengths. The far-dependence analysis of \mainref{sec:lead} uses 140 prompts, the 4 documents with the smallest ids in each family at all five lengths. A token counts as far-dependent if its target probability at least halves when the context more than 4,096 positions back is removed. The 175-prompt set of \cref{sec:dataeff} extends the 105-prompt subset to all five lengths.
We also run a separate set of 140 LongBench v2 questions with LongBench v2's official CoT prompt (\cref{tab:longtext}).

\paragraph{Agents.}
The agent suite has 288 prompts at 8K to 128K tokens from coding-agent trajectories on SWE-rebench~\cite{badertdinov2025swerebench} tasks, tool calling~\cite{prabhakar2025apigen} and web browsing on BrowseComp-Plus~\cite{chen2025browsecompplus} queries.

\paragraph{Short text.}
Speed and AL in \mainref{tab:main} are measured on the \emph{150 short-text turns}, drawn from GSM8K~\cite{cobbe2021training}, MATH-500~\cite{hendrycks2021measuring,lightman2024lets}, HumanEval~\cite{chen2021evaluating}, MBPP~\cite{austin2021program} and MT-Bench~\cite{zheng2023judging}.
AL in the analyses is measured on the \emph{short-prompt AL set}, 1,263 prompts from these sets and SPEED-Bench. Of 1,316 prompts, we drop the 53 on which any drafter in our short-text and design-ablation runs repeats text until the 4,096-token limit. These runs include the drafter whose GDN head starts with zero memory (\cref{sec:app:headabl}). The same prompts are dropped for every drafter.

\paragraph{Single images.}
The single-image results use four standard sets with 324 prompts in all (MM-Vet~\cite{yu2024mmvet}, GQA~\cite{hudson2019gqa}, VizWiz~\cite{gurari2018vizwiz} and MME~\cite{fu2023mme}), plus 50 HR-Bench~\cite{wang2025hrbench} images in \cref{sec:app:headabl,sec:app:retrain,sec:app:pointer,sec:dataeff} and \cref{tab:taskscore}. \Cref{sec:app:dedup} reports the hash checks against the four sets of \mainref{tab:main} and against the long-document and long-video sets.

\section{Additional results}
\label{sec:app:results}

Results use Qwen3.5-4B unless noted.

\subsection{Long multimodal inputs on Qwen3.5-4B}
\label{sec:app:longmm}
\Cref{tab:longmm} breaks down the long multimodal results by set, before and after the multimodal phase. The quote-summary set uses Video-MME long videos with subtitles and asks for a summary that quotes the subtitles.

\begin{table}[!ht]
\centering
\caption{\textbf{The lead is larger on documents and on subtitled video with a quote request than on video without subtitles.} Relative decode speed (\%) of \method over DFlash, with both drafters before and after the multimodal phase. Documents are page images. fr.: frames. Before, long multimodal, all: from the checkpoint evaluations of \cref{fig:dataeffmm}. \na: not reported per set.}
\label{tab:longmm}
\footnotesize
\begin{tabular}{@{}lrrr@{}}
\toprule
& & \multicolumn{2}{c}{Multimodal phase} \\
\cmidrule(l){3-4}
Set & $n$ & Before & After \\
\midrule
\multicolumn{4}{@{}l}{\emph{Headline sets}} \\
Document QA, 128K & 100 & \na & $+11.8$ \\ %
GovReport, 128K & 60 & \na & $+19.4$ \\ %
Video-MME long + subtitles (1,152 fr.) & 56 & \na & $+14.4$ \\ %
Long multimodal, all & 216 & $+12.2$ & $+15.4$ \\ %
\midrule
\multicolumn{4}{@{}l}{\emph{Further sets}} \\
Multi-page documents (8K--128K) & 128 & $+8.9$ & $+12.8$ \\ %
Document QA (8K--64K) & 144 & $+6.4$ & $+8.9$ \\ %
Video-MME + subtitles, quote summary (128 fr.) & 57 & $+15.4$ & $+19.4$ \\ %
VDC (128 fr.) & 120 & $+4.0$ & $+5.9$ \\ %
Video-MME long (128 fr.) & 60 & $+0.8$ & $+2.4$ \\ %
LVBench (1,152 fr.) & 32 & $+4.2$ & $+5.7$ \\ %
\bottomrule
\end{tabular}
\end{table}

\subsection{Long text and agents on Qwen3.5-4B}
\label{sec:app:longtext}
\begin{figure}[!ht]
\centering
\includegraphics[width=0.52\linewidth]{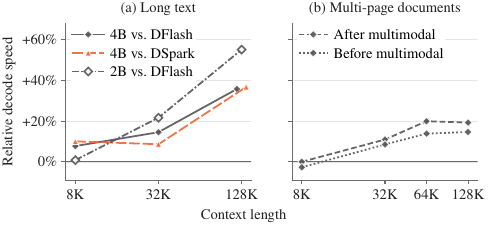}
\caption{\textbf{\method's gain over each baseline is larger at 128K than at 8K.} Relative decode speed (\%) of \method, Qwen3.5-4B unless noted. (a)~Long text, 105-prompt subset, vs.\ DFlash and DSpark (4B) and DFlash (2B). (b)~Multi-page documents, vs.\ DFlash before and after the multimodal phase.}
\label{fig:curves}
\end{figure}

\Cref{tab:longtext} breaks down the long-text and agent results of Qwen3.5-4B by length and adds the other baselines. The lead over DFlash (full attn.\@) grows from $-4.7\%$ at 8K to $+84.3\%$ at 128K. Over the same range, the AL of DFlash (full attn.\@) falls from 4.73 to 3.21 (32\%), and that of DFlash from 4.27 to 3.75 (12\%). The rounds of DFlash (full attn.\@) also lengthen with the context. On an A100 40GB, we time our DFlash with its windows removed on 21 long-text prompts (one per family and length): its draft step grows from 2.54\,ms at 8K to 6.91\,ms at 128K and its round from 15.3 to 22.4\,ms (\method: 2.57 to 3.24\,ms and 14.9 to 18.4\,ms). %
 \Cref{fig:curves} plots the gain against context length on the 105-prompt subset and on multi-page documents.

\begin{table}[!ht]
\centering
\caption{\textbf{On long text and agents, the lead over every baseline grows with length.} Relative decode speed (\%) of \method over each baseline. Params: trainable parameters. No synth.\ retrieval: without the synthetic-retrieval family. \na: not measured.}
\label{tab:longtext}
\footnotesize
\begin{tabular}{@{}lrrrr@{}}
\toprule
Set & DFlash & \shortstack{DFlash\\(full attn.\@)} & DSpark & \shortstack{DFlash\\(released)} \\
Params (\method: 617M) & 634M & 634M & 762M & 634M \\
\midrule
\multicolumn{5}{@{}l}{\emph{Long text, 7 families}} \\
8K   & $+4.2$ & $-4.7$ & $+1.1$ & $+11.1$ \\ %
16K  & $+10.1$ & $+5.5$ & $+4.9$ & $+14.8$ \\ %
32K  & $+14.7$ & $+20.3$ & $+8.9$ & $+15.3$ \\ %
64K  & $+25.0$ & $+42.8$ & $+16.8$ & $+31.5$ \\ %
128K & $+28.7$ & $+84.3$ & $+27.1$ & $+36.6$ \\ %
All lengths & $+16.9$ & $+31.1$ & $+12.2$ & $+22.5$ \\ %
All lengths, no synth.\ retrieval & $+9.0$ & $+23.5$ & $+4.2$ & $+13.5$ \\ %
\midrule
\multicolumn{5}{@{}l}{\emph{LongBench v2, official CoT prompt (separate set, 140 questions)}} \\
All & $+8.3$ & $+38.5$ & \na & \na \\ %
\midrule
\multicolumn{5}{@{}l}{\emph{Agents (288 prompts, 8K--128K)}} \\
All & $+13.9$ & $+37.9$ & $+13.1$ & $+29.5$ \\ %
$\geq$32K & $+20.0$ & $+55.7$ & $+19.1$ & $+39.1$ \\ %
\bottomrule
\end{tabular}
\end{table}

\subsection{Results without the quote request}
\label{sec:app:quote}
\Cref{tab:quote} repeats the two quote-requesting headline sets with only the quote request removed. The two sets move in opposite directions. On document QA, the lead over DFlash rises from 11.8\% to 20.2\%. Without the request, \method's answers shrink from 150 to 117 output tokens on average, and none hits the output limit. On Video-MME long with subtitles, the lead falls from 14.4\% to 2.2\%, and the AL lead to 4.3\%. Most of the gain on this set is tied to the request to quote subtitle lines.
On long-video tasks that never ask for quotes (\cref{tab:quote}, bottom), \method also leads on LVBench multiple choice with explanation and on VDC's own captioning instruction; \method's 2.4\% lead on Video-MME long multiple choice is not significant.
We also run the benchmarks' own long-video multiple-choice questions with thinking on and no quote request. We sample at temperature 1, as recommended for thinking mode. We exclude a prompt if any run of either drafter repeats a 20-token sequence at least five times in its last 1,024 tokens. On the remaining prompts, \method is 0.4--5.0\% faster than DFlash. Only the 5.0\% gain, on Video-MME long without subtitles, is significant. Over all prompts, the two drafters' accuracies are within 2 points (\cref{tab:lvthink}).

\begin{table}[!ht]
\centering
\caption{\textbf{Removing the quote request raises the document-QA lead and lowers the Video-MME lead.} Relative decode speed and AL (\%) of \method over DFlash, drafters after the multimodal phase. subs.: subtitles; fr.: frames. Output tokens: mean, \method\,/\,DFlash (one value: \method).}
\label{tab:quote}
\footnotesize
\begin{tabular}{@{}llrrr@{}}
\toprule
Set ($n$) & Prompt & Speed (\%) & AL (\%) & Output tokens \\
\midrule
Document QA (100) & with quote request & $+11.8$ & $+12.3$ & 150\,/\,161 \\
 & without & $+20.2$ & $+20.3$ & 117\,/\,114 \\
\addlinespace[2pt]
Video-MME long + subs.\ (56) & with quote request & $+14.4$ & $+16.3$ & 1,255\,/\,1,209 \\
 & without & $+2.2$ & $+4.3$ & 989\,/\,1,052 \\
\addlinespace[2pt]
GovReport (60) & no quote request & $+19.4$ & $+19.8$ & 564 \\
\midrule
\multicolumn{5}{@{}l}{\emph{Long-video understanding, no quote request}} \\
LVBench, 1,152 fr.\ (32) & choice + explanation & $+5.7$ & $+6.3$ & 178 \\
VDC, 128 fr.\ (120) & detailed caption & $+5.9$ & $+6.2$ & 340 \\
Video-MME long, 128 fr.\ (60) & choice + explanation & $+2.4$ & $+2.7$ & 145 \\
\bottomrule
\end{tabular}
\end{table}

\begin{table}[!ht]
\centering
\caption{\textbf{With thinking, \method is 0--5\% faster than DFlash on long-video multiple choice; only the 5.0\% gain is significant.} Temperature 1, 4 sampling seeds, drafters after the multimodal phase. subs.: subtitles; fr.: frames. Prompts: without repetition\,/\,total. Speed and AL (\%) of \method over DFlash on prompts without repetition; accuracy (\method\,/\,DFlash) on all prompts.}
\label{tab:lvthink}
\footnotesize
\begin{tabular}{@{}lrrrr@{}}
\toprule
Set & Prompts & Speed (\%) & AL (\%) & Accuracy (\%) \\
\midrule
Video-MME long + subs., 1,152 fr. & 21\,/\,28 & $+0.4$ & $+2.5$ & 67.9\,/\,68.8 \\
Video-MME long, 1,152 fr. & 22\,/\,28 & $+5.0$ & $+5.4$ & 56.2\,/\,56.2 \\
MLVU~\cite{zhou2025mlvu}, 39 longest videos & 26\,/\,39 & $+0.5$ & $+0.9$ & 52.6\,/\,50.6 \\
\bottomrule
\end{tabular}
\end{table}

\subsection{Long-text results by family}
\label{sec:app:family}
\Cref{tab:family} splits the long-text lead by family for every target and baseline. On synthetic retrieval, whose answer is a random string stated once far back in the context (\cref{sec:app:bench}), \method is 160--186\% faster. Without this family, the lead at 8K lies between $-5.0\%$ and $+1.9\%$, and it is largest at 128K, at 12--26\%.
Two rows of \cref{tab:family} split the 300 prompts without synthetic retrieval: Quote, the two LongBench v2 QA families, whose prompts request quotes (100 prompts), and Other, the remaining 200. On both rows the lead is positive for every target and baseline, except Qwen3.5-9B against DSpark on Quote ($-0.5\%$ [$-4.4$, 3.5], not significant). Of the positive leads, only Qwen3.5-4B against DSpark on Quote is not significant.

\begin{table}[!ht]
\centering
\caption{\textbf{By family, the lead is largest on synthetic retrieval.} Relative decode speed (\%) of \method over each baseline. No synth.: without synthetic retrieval. Quote: the two LongBench v2 QA families, with prompts rewritten to request quotes (not the official-CoT set of \cref{tab:longtext}). Other: the remaining 200 prompts without synthetic retrieval.}
\label{tab:family}
\footnotesize
\setlength{\tabcolsep}{3pt}
\begin{tabular}{@{}lrrrrrr@{}}
\toprule
& \multicolumn{2}{c}{Qwen3.5-4B} & \multicolumn{2}{c}{Qwen3.5-2B} & \multicolumn{2}{c}{Qwen3.5-9B} \\
\cmidrule(lr){2-3}\cmidrule(lr){4-5}\cmidrule(l){6-7}
Prompts ($n$) & DFlash & DSpark & DFlash & DSpark & DFlash & DSpark \\
\midrule
All (350) & $+16.9$ & $+12.2$ & $+23.6$ & $+20.7$ & $+16.2$ & $+9.3$ \\
128K, all (70) & $+28.7$ & $+27.1$ & $+45.6$ & $+42.1$ & $+32.1$ & $+24.4$ \\
No synth.\ (300) & $+9.0$ & $+4.2$ & $+13.4$ & $+10.7$ & $+9.1$ & $+2.4$ \\
\quad 8K (60) & $+1.9$ & $-1.4$ & $-1.1$ & $-3.9$ & $+0.9$ & $-5.0$ \\
\quad 16K (60) & $+5.7$ & $+0.3$ & $+10.8$ & $+8.3$ & $+5.1$ & $+0.5$ \\
\quad 32K (60) & $+7.0$ & $+1.6$ & $+13.5$ & $+10.8$ & $+9.0$ & $+2.7$ \\
\quad 64K (60) & $+13.5$ & $+5.5$ & $+15.7$ & $+13.9$ & $+10.1$ & $+0.8$ \\
\quad 128K (60) & $+15.7$ & $+13.8$ & $+26.3$ & $+22.7$ & $+19.6$ & $+12.0$ \\
Quote (100) & $+10.2$ & $+4.6$ & $+9.3$ & $+6.1$ & $+7.6$ & $-0.5$ \\
Other, no synth.\ (200) & $+7.5$ & $+3.7$ & $+17.9$ & $+15.9$ & $+10.9$ & $+5.7$ \\
\midrule
\multicolumn{7}{@{}l}{\emph{By family (50 prompts each)}} \\
LongBench v2 QA, thinking off & $+6.6$ & $+1.8$ & $+8.0$ & $+4.5$ & $+3.9$ & $-0.2$ \\
LongBench v2 QA, thinking on & $+12.0$ & $+6.0$ & $+9.5$ & $+7.5$ & $+9.4$ & $-0.7$ \\
Summarization & $+11.4$ & $+7.1$ & $+14.5$ & $+12.0$ & $+13.6$ & $+8.9$ \\
Code completion & $+7.3$ & $+8.5$ & $+38.2$ & $+44.3$ & $+11.5$ & $+10.2$ \\
Multi-turn chat & $+4.6$ & $-0.5$ & $+12.5$ & $+7.2$ & $+7.9$ & $+0.9$ \\
Variable tracking & $+8.2$ & $+10.1$ & $+9.7$ & $+9.0$ & $+12.0$ & $+8.4$ \\
Synthetic retrieval & $+180.8$ & $+177.0$ & $+185.9$ & $+179.0$ & $+169.4$ & $+160.2$ \\
\bottomrule
\end{tabular}
\end{table}

\subsection{Short text}
\label{sec:app:short}
\Cref{tab:short} gives speedups over autoregressive decoding on the 150 short-text turns and AL on the short-prompt AL set (1,263 prompts), two sets that differ in prompts and output lengths. \method's AL is 0.6\% below DFlash's on the short-prompt AL set and 1.9\% above it on the 150 short-text turns of \mainref{tab:main}; neither served difference is significant. We obtain each baseline's speedup by dividing \method's speedup by one plus \method's relative decode speed over that baseline.

\begin{table}[!ht]
\centering
\caption{\textbf{On short text, \method matches DFlash, while DSpark and DFlash+GDN head are faster.} Speedup over autoregressive decoding and relative decode speed of \method over each baseline (negative: baseline faster) on the 150 short-text turns; AL on the short-prompt AL set. Params: trainable parameters.}
\label{tab:short}
\footnotesize
\setlength{\tabcolsep}{4pt}
\begin{tabular}{@{}lrrrr@{}}
\toprule
Drafter & Params & Speedup & Rel.\ speed (\%) & AL \\
\midrule
\method              & 617M & 3.81$\times$ & ref. & 4.80 \\ %
DFlash               & 634M & 3.79$\times$ & $+0.6$ & 4.82 \\ %
DFlash (released)    & 634M & 3.76$\times$ & $+1.2$ & 4.54 \\ %
DFlash+GDN head      & 786M & 4.24$\times$ & $-10.1$ & 5.11 \\ %
DSpark               & 762M & 4.13$\times$ & $-7.8$ & 5.11 \\ %
\bottomrule
\end{tabular}
\end{table}

\subsection{Document QA by evidence source}
\label{sec:app:docsplit}
The 100 document-QA prompts at 128K come from MMLongBench's document-QA set: 60 MMLongBench-Doc, 20 LongDocURL and 20 SlideVQA questions. We join each MMLongBench-Doc and LongDocURL question with its public evidence-source label. A question goes into the table, chart or figure group if its label includes any of these, and into the text-or-layout group otherwise. SlideVQA has no label and forms its own group (\cref{tab:docsplit}). A single prompt widens the intervals of the text-or-layout group: on it, DFlash and DSpark run to the 1,024-token cap, while \method answers in 61 tokens. Without this prompt (a post hoc choice), the group's gain on Qwen3.5-4B is 17.7\% [7.7, 28.8] over DFlash and 8.0\% [$-0.3$, 17.6] over DSpark. On no target does this group differ significantly from the table, chart and figure group.

\begin{table}[!ht]
\centering
\caption{\textbf{The document-QA gain is largest on slide decks.} Relative decode speed (\%) of \method over each baseline [95\% CI], drafters after the multimodal phase.}
\label{tab:docsplit}
\footnotesize
\setlength{\tabcolsep}{4pt}
\begin{tabular}{@{}lrrrr@{}}
\toprule
& & \multicolumn{2}{c}{Qwen3.5-4B} & Qwen3.5-9B \\
\cmidrule(lr){3-4}\cmidrule(l){5-5}
Evidence & $n$ & vs.\ DFlash & vs.\ DSpark & vs.\ DFlash \\
\midrule
Text or layout only & 22 & $-3.9$ [$-32.2$, 25.8] & $-10.8$ [$-35.6$, 14.8] & $+24.9$ [16.3, 34.5] \\
Table, chart or figure & 58 & $+14.7$ [11.3, 18.7] & $+8.7$ [5.2, 12.8] & $+19.1$ [15.1, 23.4] \\
Slide decks (SlideVQA) & 20 & $+28.6$ [19.3, 40.6] & $+19.7$ [10.4, 31.9] & $+35.7$ [24.7, 47.4] \\
All & 100 & $+11.8$ [0.7, 20.3] & $+5.1$ [$-4.9$, 12.8] & $+21.9$ [18.5, 26.0] \\
\bottomrule
\end{tabular}
\end{table}

\subsection{Prompt-lookup and stock-SGLang baselines}
\label{sec:app:copy}
\Mainref{sec:exp:drafters} adds prompt lookup~\cite{saxena2023prompt} to DFlash and DSpark. A first policy replaced the draft with the continuation of the longest earlier n-gram match whenever one existed. On development prompts it lowered DFlash's pooled AL at every setting, from 4.84 without lookup to 3.89--4.74. The first policy was not run on the test sets; the agreement-gated splice below was designed after these development runs.

Each round, the matcher finds the longest earlier occurrence of the 3- to 8-token suffix that ends at the current token. Let $k$ be the number of leading draft positions where the drafter's draft equals the continuation of that occurrence. If $k\geq3$ and the continuation is longer than $k$, the continuation replaces the draft from position $k{+}1$ on; otherwise the draft is unchanged. The chain is verified as before. The minimum match length and the gate were tuned on 4B development prompts and reused for 2B and 9B. The splice fires in 7--11\% of rounds on text and 1.3--2.4\% on multimodal prompts. Compared with the drafters' runs in \mainref{tab:main}, the splice changes their speed by $-5.0\%$ to $-4.2\%$ on short text, $+1.4\%$ to $+3.6\%$ on long text and $-3.2\%$ to $-1.2\%$ on long multimodal prompts. Every spliced drafter passes the teacher-forced greedy check (\cref{sec:app:lossless}). On 4B short text, 0.38\% of the spliced drafters' output tokens differ from the target's teacher-forced greedy choice, compared with 0.39\% without the splice.

With the splice, DFlash and DSpark remain slower than \method on long inputs (\cref{tab:copy}). Without synthetic retrieval, \method is 9.5--16.2\% faster than DFlash and 6.1--10.8\% faster than DSpark, both with the splice.

We run SGLang's n-gram drafter, a tree-based form of prompt lookup, with its default settings. It is lossless, with a pooled AL of 1.4--3.1, but on 2B and 9B it is not bit-reproducible: its AL varies by up to 4.3\% across the four timing runs, whereas \method's AL is identical in every run.

\Cref{tab:stockref} compares \method on 4B with the drafters that run stock SGLang code: the community EAGLE-3 checkpoint with 3-token chains, the target's built-in MTP head with 5-token chains (tree settings in \cref{sec:app:mtp}), and the n-gram drafter. On the 105-prompt subset, EAGLE-3's round time grows from 11.8\,ms at 8K to 31.9\,ms at 128K. In the same runs, \method's rounds last 12.4--15.7\,ms.

\begin{table}[!ht]
\centering
\caption{\textbf{With prompt lookup added, DFlash and DSpark remain slower than \method on long inputs.} Relative decode speed (\%) of \method over each baseline [95\% CI]; 9B DSpark: not run for this comparison. Splice: the agreement-gated prompt lookup added to the drafter. N-gram: SGLang's n-gram drafter. On 2B, long multimodal has 215 prompts.}
\label{tab:copy}
\footnotesize
\setlength{\tabcolsep}{4pt}
\begin{tabular}{@{}llrrr@{}}
\toprule
Target & Baseline & Short text (150) & Long text (350) & Long multimodal (216) \\
\midrule
4B & DFlash + splice & $+5.1$ [2.9, 7.3] & $+14.7$ [11.8, 18.1] & $+17.7$ [13.8, 21.8] \\
 & DSpark + splice & $-3.6$ [$-6.0$, $-1.2$] & $+10.6$ [7.7, 13.9] & $+10.1$ [6.0, 14.4] \\
 & N-gram & $+175.3$ [164.4, 187.4] & $+98.0$ [90.8, 105.7] & $+129.0$ [119.6, 139.5] \\
\addlinespace[2pt]
2B & DFlash + splice & $+7.4$ [2.7, 12.7] & $+21.9$ [17.8, 26.5] & $+14.1$ [6.3, 22.6] \\
 & DSpark + splice & $+0.7$ [$-3.1$, 4.6] & $+16.5$ [12.5, 20.9] & $+10.3$ [5.0, 17.3] \\
 & N-gram & $+154.3$ [141.5, 167.7] & $+114.4$ [103.5, 126.7] & $+87.4$ [72.8, 104.0] \\
\addlinespace[2pt]
9B & DFlash + splice & $+6.6$ [4.7, 8.7] & $+13.1$ [10.4, 16.1] & $+15.7$ [13.7, 17.9] \\
 & N-gram & $+166.2$ [156.4, 176.6] & $+89.8$ [82.9, 96.9] & $+110.7$ [103.3, 118.6] \\
\bottomrule
\end{tabular}
\end{table}

\begin{table}[!ht]
\centering
\caption{\textbf{\method is faster than the drafters that run stock SGLang code.} Relative decode speed (Spd.\@) and relative AL (gray) of \method over each, in \%. N-gram speeds repeat the 4B rows of \cref{tab:copy}. \na: not measured.}
\label{tab:stockref}
\footnotesize
\setlength{\tabcolsep}{3pt}
\begin{tabular}{@{}l*{4}{r>{\color{algray}}r}@{}}
\toprule
Drafter & \multicolumn{2}{c}{\shortstack{Short text\\(150)}} & \multicolumn{2}{c}{\shortstack{Long text\\(350)}} & \multicolumn{2}{c}{\shortstack{Long text,\\128K (70)}} & \multicolumn{2}{c}{\shortstack{Long multi-\\modal (216)}} \\
\cmidrule(lr){2-3}\cmidrule(lr){4-5}\cmidrule(lr){6-7}\cmidrule(l){8-9}
& Spd. & AL & Spd. & AL & Spd. & AL & Spd. & AL \\
\midrule
EAGLE-3 & $+107.5$ & $+129.6$ & $+161.6$ & $+88.2$ & $+295.1$ & $+94.9$ & \multicolumn{2}{c}{\na} \\
MTP & $+90.6$ & $+49.8$ & $+55.5$ & $+20.8$ & $+63.1$ & $+24.6$ & \multicolumn{2}{c}{\na} \\
N-gram & $+175.3$ & $+185.3$ & $+98.0$ & $+108.3$ & $+79.8$ & $+87.9$ & $+129.0$ & $+141.3$ \\
\bottomrule
\end{tabular}
\end{table}

\subsection{Tree verification}
\label{sec:tree}
\Cref{tab:tree} verifies 16-node trees (the anchor plus 15 draft nodes added best-first by path probability) instead of chains on the 150 short-text turns. \method's tree path does not support the pointer, which its chains use. Combined with the chain results of \cref{tab:short}, these ratios imply that trees speed up every drafter, by about 5\% for \method and 7--8\% for DFlash and DSpark. Trees raise AL more than speed, as each round is about 5--7\% longer with trees. With trees, the round times of the compared drafters match within 0.6\%. \method's tie with DFlash under chains becomes a 2.6\% deficit under trees, and DSpark, already faster on short text under chains (\cref{tab:short}), remains the fastest of the three.

On 128K document QA, \method with trees is 13.0\% faster than with chains and has 21.2\% higher AL. With trees on both sides, \method is 9.7\% faster than DFlash. Its AL is 8.5\% higher, and round times match within 1\%. The DFlash tree ran out of memory on one prompt at SGLang's static memory fraction of 0.60, so we exclude that prompt and compare on the remaining 99. The 32 prompts after it in run order were run at a memory fraction of 0.50 for both drafters. All tree runs pass the teacher-forced greedy check (\cref{sec:app:lossless}). All other long-context and multimodal results use chains.

\begin{table}[!ht]
\centering
\caption{\textbf{With trees on both sides, \method trails DFlash on short text and leads on 128K document QA.} Relative decode speed and AL (\%), A/B$\,-\,1$.}
\label{tab:tree}
\footnotesize
\begin{tabular}{@{}lrr@{}}
\toprule
Comparison (A vs.\ B) & Speed (\%) & AL (\%) \\
\midrule
\multicolumn{3}{@{}l}{\emph{Short text (150 turns)}} \\
DFlash tree vs.\ DFlash chain & $+8.0$ & $+15.2$ \\
\method tree vs.\ DFlash tree & $-2.6$ & $-2.7$ \\
\method tree vs.\ DSpark tree & $-10.1$ & $-10.6$ \\
\midrule
\multicolumn{3}{@{}l}{\emph{Document QA, 128K (100 prompts), after the multimodal phase}} \\
\method tree vs.\ \method chain & $+13.0$ & $+21.2$ \\
\method tree vs.\ DFlash tree, 99 prompts & $+9.7$ & $+8.5$ \\
\bottomrule
\end{tabular}
\end{table}

\subsection{Lossless decoding}
\label{sec:app:lossless}
With greedy verification, every drafter commits the target's greedy choice at each position, up to bf16 near-ties in batched verification. On short text, the target re-scores each drafter's output with teacher forcing, which we call the teacher-forced greedy check. For \method, DFlash and autoregressive decoding alike, 0.39\% of output tokens differ from the target's greedy choice, and nearly all of these are near-ties. A single flip changes all later tokens, so outputs can differ across drafters and from autoregressive decoding. \method and DFlash produce identical outputs on 9\% of the short-text prompts, 34--37\% of the long-text prompts and 41\% of the long multimodal prompts. We measure speed and AL on each drafter's own outputs. When all drafters are scored on the same autoregressive outputs, the AL ratios match the served ones in sign and roughly in size (\cref{sec:app:tfal}). On Qwen3.5-4B, mean task scores with \method differ from autoregressive decoding by $+0.3$ points on 310 text prompts from seven sets ($+0.7$ on all 450 scored text prompts) and by $-0.3$ points on 814 multimodal prompts. For every drafter, the pooled 95\% intervals include 0 (\cref{tab:taskscore}).

\subsection{Temperature-1 sampling}
\label{sec:app:t1}
\Cref{tab:t1} repeats the main comparisons at temperature 1 and top-$p$ 1, where SGLang verifies by lossless rejection sampling. A draft token is accepted only if it matches the sampled token. For a greedy draft, this is standard speculative sampling with a one-hot draft distribution $q$: the acceptance probability $\min(1,p(x)/q(x))$, with $p$ the target's distribution, reduces to $p(x)$. As a result, AL falls for every drafter, while round times change by about 2\%. Each drafter runs with 4 sampling seeds. On long inputs, \method still leads, by 9.7\% on the 350 long-text prompts and 9.2\% on the 216 long multimodal prompts. Both figures are geometric means of per-run ratios and differ slightly from the ratios of pooled tok/s in \cref{tab:t1}. On short text, the two drafters tie. \Cref{sec:app:smp} uses the target's recommended top-$p$ and top-$k$ settings.

On the long multimodal prompts, task quality is similar for both drafters (document QA accuracy 61.0 vs.\ 60.5, GovReport ROUGE-L 20.0 vs.\ 20.7), and both score below greedy decoding (65.0 and 23.6). We ran autoregressive sampling at temperature 1 on only 30 of the 216 long multimodal prompts (93.7 tok/s). On the 10 GovReport prompts among them, its ROUGE-L is 19.7, against 19.4 and 19.7 for the two drafters and 26.2 for greedy decoding on the same prompts, so on these prompts autoregressive sampling shows the same drop. The long multimodal speedups in \cref{tab:t1} are measured on those 30 prompts only and are not comparable with the AL and tok/s columns or with the 9.2\% gain, which use all 216 prompts.

\begin{table}[!ht]
\centering
\caption{\textbf{\method still leads on long inputs under sampling.} Temperature 1; decode tok/s pooled over 4 sampling seeds. Speedup: over autoregressive sampling at temperature 1. Long multimodal speedups use 30 of the 216 prompts (\cref{sec:app:t1}). Best in bold.}
\label{tab:t1}
\footnotesize
\begin{tabular}{@{}llrrr@{}}
\toprule
Set & Drafter & AL & Decode tok/s & Speedup \\
\midrule
Long multimodal (216) & \method & \textbf{2.73} & \textbf{168} & \textbf{1.83$\times$} \\
 & DFlash & 2.45 & 153 & 1.60$\times$ \\
\midrule
Long text (350) & \method & \textbf{3.15} & \textbf{228} & \textbf{1.87$\times$} \\
 & DFlash & 2.86 & 208 & 1.71$\times$ \\
\midrule
Short text (150) & \method & \textbf{4.21} & 337 & 2.46$\times$ \\
 & DFlash & 4.17 & 337 & 2.46$\times$ \\
\bottomrule
\end{tabular}
\end{table}

\begin{figure}[!ht]
\centering
\includegraphics[width=\linewidth]{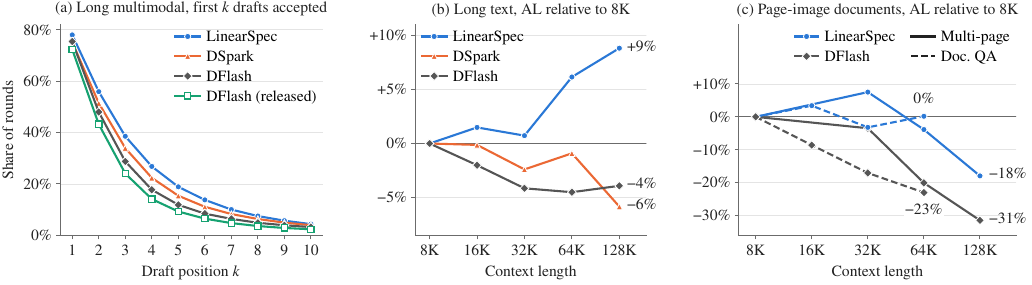}
\caption{\textbf{\method's lead opens at the early draft positions, and its AL holds up better as context grows.} (a)~Cumulative acceptance at each draft position, 216 long multimodal prompts; \method, DFlash and DSpark after the multimodal phase, and DFlash (released). (b)~AL relative to each drafter's AL at 8K, long text without synthetic retrieval. (c)~The same for page-image documents, drafters after the multimodal phase.}
\label{fig:posdecay}
\end{figure}

\begin{figure*}[t]
\centering
\includegraphics[width=\textwidth]{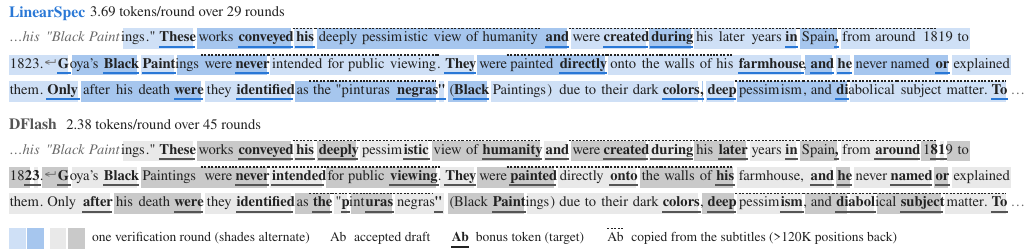}
\caption{\textbf{On text copied from far back in the prompt, \method commits more tokens per round than DFlash.} The same 107-token output span for both drafters on one Video-MME long video. Gaps inside words mark token boundaries; a token's leading space is drawn inside its box.}
\label{fig:qualaccept}
\end{figure*}

\subsection{End-to-end time on the long multimodal sets}
\label{sec:app:e2e}
Decode speed excludes prefill. On the 216 long multimodal prompts, the mean time to first token is 22\,s for \method, DFlash and DSpark (\method and DFlash within 0.6\%). This time covers the server's image processing, the vision encoder and the target's prefill. Decoding accounts for 9.7\% of wall-clock time with \method, 10.9\% with DFlash and 10.3\% with DSpark, and for 20.5\% with autoregressive decoding. In these runs, DFlash takes 14.8\% more time decoding than \method. This differs from the 15.4\% decode-speed gain of \mainref{tab:main} because the two drafters' output lengths differ slightly. DFlash's drafter prefill adds 0.1--0.2\,s per request. Over the 216 requests, total wall-clock time is 2.0\% shorter with \method than with DFlash. By set, DFlash takes 0.8\% longer on document QA, 2.3\% on GovReport and 3.0\% on Video-MME long with subtitles. In a separate paired run, autoregressive decoding takes 10.6\% more total wall-clock time than \method. The end-to-end gain scales with the decode share, which grows with output length. \Cref{sec:app:outlen} varies the output length directly.

\subsection{Multi-turn conversations with prefix caching}
\label{sec:multiturn}
We run four five-turn conversations with SGLang's prefix cache on, over whole MMLongBench-Doc documents given as page images (about 124K tokens each). From the second turn on, at least 99.7\% of each prompt hits the cache, so the target skips the KV and GDN-state prefill of the document and processes only the new question.
On turns 2--5, \method decodes 12.4\% faster than DFlash with both drafters before the multimodal phase, and 15.3\% faster with both after it. Over all turns, the gains are 11.7\% and 15.9\%.
End-to-end time per conversation differs by less than 3\% between the drafters, and time to first token makes up 93\% of each cached turn. SGLang's API is stateless: with each turn, the client resends the whole conversation, including the preprocessed page images (about 1.5\,GB of pixel values per document), and the server loads and hashes them again before matching them in the cache. This extra work is the same for both drafters. A cached turn still needs about 6.8\,s to the first token, compared with 24.3\,s for the uncached first turn. About 90\% of these 6.8\,s pass before the forward pass starts, and the forward pass itself prefills the roughly 160 new tokens in about 0.6\,s.

\subsection{Acceptance by draft position and context length}
\label{sec:app:posdecay}
\Cref{fig:posdecay}(a) plots the cumulative acceptance at each draft position on the 216 long multimodal prompts, that is, the share of rounds in which drafts $1,\dots,k$ are all accepted. \method is highest at every position: it accepts all of its first four drafts in 27\% of rounds. DSpark does so in 22\%, DFlash in 18\% and DFlash (released) in 14\%. Most of the gap opens at positions 2--5.
\Cref{fig:posdecay}(b) follows AL from 8K to 128K tokens on the long-text prompts without synthetic retrieval (60 per length). \method's AL rises by 9\%, while DFlash's and DSpark's fall by 4\% and 6\%. With synthetic retrieval included, DFlash's and DSpark's AL fall by 12\% and 14\%, and \method's rises by 8\%.
\Cref{fig:posdecay}(c) repeats this for multimodal documents given as page images (32 multi-page documents and 36 document-QA prompts per length), against DFlash after the multimodal phase. On document QA, \method's AL at 64K matches its AL at 8K, while DFlash's falls by 23\%. On multi-page documents, both ALs are lower at 128K than at 8K, \method's by 18\% and DFlash's by 31\%. \Mainref{fig:teaser}(c) shows absolute AL on multi-page documents and adds DSpark after the multimodal phase. The DSpark AL there comes from a separate run in which \method's outputs are identical to those plotted here. In that run, DSpark's AL falls by 32\% at 128K on multi-page documents; on document QA, which \mainref{fig:teaser}(c) does not show, it falls by 18\% at 64K. At 8K on multi-page documents, DSpark has the highest AL of the three, at 4.29 compared with 4.01 for \method and 4.02 for DFlash. \method overtakes it from 32K on.

\subsection{Qualitative example: accepted drafts per round}
\label{sec:app:qual}
\Cref{fig:qualaccept} shows the verification rounds of \method and DFlash on the same 107 output tokens of one long multimodal prompt: a Video-MME long video at 1,152 frames whose subtitles are placed before the video, so every subtitle line is more than 120K positions behind the answer. Both drafters produce the same output through token 426, which covers this span. The answer paraphrases the narration and often repeats it word for word, and 52 of the 107 tokens in the span lie in such repeated phrases. \method covers this span in 29 rounds and DFlash in 45, an average of 3.69 and 2.38 committed tokens per round. The rounds that commit the most tokens fall on the repeated phrases: ``deeply pessimistic view of humanity'' and ``intended for public viewing'' each fit in a single \method round, whereas DFlash needs three rounds for the first and two for the second. Over the whole answer, the ALs are 3.63 and 2.43, close to those on the span.

\subsection{DFlash (full attn.) after the multimodal phase}
\label{sec:app:fullattnmm}
\Mainref{tab:drafters} has no long multimodal result for DFlash (full attn.\@); we measure it here. After the same multimodal phase, which trains every drafter on sequences of at most 8K tokens (\cref{tab:recipe}), \method is 132\% faster than DFlash (full attn.\@) on the 216 long multimodal prompts (AL $+92\%$). By set, it is 136\% faster on document QA, 148\% on GovReport and 123\% on Video-MME long with subtitles. Combined with \method's 15.4\% lead over windowed DFlash (\mainref{tab:main}), this puts DFlash (full attn.\@) 50\% slower than windowed DFlash after the same phase. The DFlash (full attn.\@) checkpoint passes the teacher-forced greedy check (\cref{sec:app:lossless}), and its AL on the short-prompt AL set is within 2.1\% of that of its text-phase checkpoint. Before the multimodal phase, its long-text AL already falls by 32\% from 8K to 128K (\mainref{sec:exp:drafters}).

\subsection{Native MTP settings}
\label{sec:app:mtp}
The MTP row of \cref{tab:stockref} uses 5-token chains. On the 150 short-text turns, we also run the target's built-in MTP head with four tree settings (steps, top-$k$, draft tokens) of (3, 4, 8), (5, 4, 16), (7, 4, 16) and (6, 8, 32), with CUDA graphs and overlap scheduling. \method is 84\% faster than the best setting, (5, 4, 16), and 84--103\% faster than the other three. The two largest trees narrow \method's AL lead to 8--9\%.

\section{Additional ablations and analysis}
\label{sec:app:analysis}

\subsection{Head ablations}
\label{sec:app:headabl}
\Cref{tab:headabl} compares our GDN head with DSpark's Markov head on the same DFlash backbone, both trained at 1.2M prompts. Speed also depends on the head kernels: ours reads the logit bias from an fp8 table, whereas our implementation of DSpark's head reads it from a bf16 table.

\begin{table}[!ht]
\centering
\caption{\textbf{On DFlash's backbone, our GDN head matches or beats DSpark's head on all sets except document QA, where it is 1.2\% slower (not significant).} Relative decode speed and AL (\%), (DFlash+GDN head)\,/\,DSpark$\,-\,1$, both at 1.2M prompts. Text rows: drafters before the multimodal phase; image and video rows: after it. \na: not measured.}
\label{tab:headabl}
\footnotesize
\begin{tabular}{@{}lrr@{}}
\toprule
Set & Speed (\%) & AL (\%) \\
\midrule
Short text (150 turns) & $+2.5$ & $+3.8$ \\
Long text, 105-prompt subset & $+3.9$ & $+5.2$ \\
\quad no synth.\ retrieval & $+4.2$ & $+5.5$ \\
Short-prompt AL set (1,263) & \na & $+0.0$ \\
\quad code and math prompts & \na & $+4.8$ \\
Single images (four standard sets + HR-Bench, 374) & $+1.1$ & $+2.3$ \\
Document QA, 128K & $-1.2$ & $-0.1$ \\
GovReport, 128K & $+0.4$ & $+1.6$ \\
Video-MME long + subtitles & $+2.0$ & $+3.1$ \\
\bottomrule
\end{tabular}
\end{table}

At 75K training prompts, we retrain the GDN head with its memory starting at zero, $\mathbf{M}_0=\mathbf{0}$, instead of at the target's layer-30 state $\mathbf{S}^{(30)}_{a-1}$ (\mainref{sec:head}). The retrained drafter matches the default in AL and speed, and neither difference is significant.
Also at 75K prompts, we replace the GDN head of \method (same inherited layers and pointer) with DSpark's Markov head. AL drops by 1.6\% on the 150 short-text turns and 3.7\% on the 105-prompt subset, and decode speed by 0.8\% and 2.8\%. Only the long-text AL drop is significant.

After the multimodal phase at 1.2M prompts, we add the GDN head and pointer to the ``Inherited + entry proj.'' drafter of \mainref{tab:roadmap}, which already has the successor read. Decode speed rises by 7.4\% on document QA, 9.5\% on GovReport and 9.2\% on Video-MME long with subtitles, and AL by 10.5\%, 12.1\% and 12.0\%.

\subsection{Serving with many requests}
\label{sec:app:serving}

With no draft KV cache, \method fits more tokens into its KV-cache pool at the same memory setting, and more requests run at once at full load. \Cref{tab:serving} summarizes the main concurrency sweep.

The sweep runs on A100 80GB GPUs (each comparison on a single host) and compares \method with two batched baselines: DSpark's batched fused drafter, and a batched DFlash whose single-request speed matches DFlash's fused batch-1 runtime (within 0.9\%). We use the 70 long-text prompts at 32K tokens at 1 to 32 concurrent requests and 12 of the 216 long multimodal prompts at 128K (6 document-QA, 3 GovReport and 3 Video-MME prompts) at 1 to 8. For client concurrency $c$, the server's running-request limit is $\max(4,c)$. With text at memory fraction 0.85, \method's KV-cache pool fits 962K tokens against DSpark's 555K (1.73 times as many); with the 128K multimodal prompts at memory fraction 0.60, it fits 778K against DSpark's 517K (1.51 times as many). All numbers below use these memory fractions, except where we vary the multimodal one.

With 32 concurrent 32K-token text requests, \method admits 29 requests against DSpark's 16. Requests whose KV cache does not fit wait in the queue; with more requests admitted, the mean time to first token falls from 41.5\,s (DSpark) to 18.6\,s. With 8 concurrent 128K multimodal requests, \method admits 6 against 4, and the mean time to first token falls from 82\,s to 70\,s. Total serving throughput rises by only 7.7\% and 5.0\% over DSpark. At full load the GPU is compute-bound, and the long prefills take the same time for both drafters.

The pool ratio follows from the per-token KV size. The target's 8 attention layers store 32\,KiB per token, and the draft layers of DFlash or DSpark add another 24\,KiB. At the same memory capacity, this leaves \method about 1.75 times the tokens, minus its fixed drafter memory. SGLang stores all six draft layers of DFlash and DSpark at full length. If the pool kept the five windowed layers only over their last 4,096 positions, the pool-size gap at 32 concurrent requests would shrink from 72\% to about 18\% against DFlash, and from 73\% to 19\% against DSpark. Even then, for these 32K-token text requests, \method's pool would hold about 18\% more tokens, because the baselines still cache the unwindowed layer and the 4,096-position windows.

Below the pool limit, \method and DSpark admit the same requests, and their mean times to first token differ by at most 8.1\%, except at 4 concurrent text requests (3.3\,s against 5.2\,s). Across 1 to 32 concurrent text requests, \method's throughput is 6.7--12.9\% higher than DSpark's. Against the matched batched DFlash, admitted requests and time to first token are nearly the same as against DSpark (\cref{tab:serving}), and \method's serving throughput is 7.7--14.6\% higher on text and 0.6--6.6\% higher on the 128K multimodal prompts. The batched multimodal version of \method reproduces the outputs and speed of the batch-1 runtime used for all other results.

The multimodal results change little at memory fractions of 0.70 and 0.75. At 0.75, \method's single-request lead over DFlash on 40 document-QA and GovReport prompts at 128K is 17.7\%, against 18.1\% at 0.60, with identical outputs and AL. At 0.70 and full load, \method admits 7 multimodal requests against DSpark's 5, with a 14.4\% lower mean time to first token.

\Cref{tab:efficiency} reports an earlier set of runs: 70 requests with 32K-token contexts, at most 32 running at once. In its tuned runs, the baselines' running-request limit is lowered to 21 (\method: 29), which frees memory for a larger KV pool. DFlash ran on SGLang's stock batched worker, so \cref{tab:efficiency} omits its throughput, which the sweep above covers instead. These runs used slightly different code from the sweep. Their text pool is about 1\% smaller (951K against 962K tokens) and fits 28 requests of 32K tokens instead of 29.

\begin{table}[!ht]
\centering
\caption{\textbf{Without a draft KV cache, \method fits more requests.} 70 requests of 32K tokens, default limit of 32 running requests unless marked \emph{tuned} (limit 21 for the baselines, 29 for \method). Running requests: peak number running at once. Throughput: default limits, \method and DSpark in the same run. \na: see text.}
\label{tab:efficiency}
\footnotesize
\setlength{\tabcolsep}{6pt}
\begin{tabular}{@{}lrrr@{}}
\toprule
& \method & DFlash & DSpark \\
\midrule
KV-cache pool (tokens) & 950,511 & 552,658 & 548,289 \\
\quad tuned & 1,030,788 & 720,697 & 716,268 \\
Running requests & 28 & 16 & 16 \\
\quad tuned & 28 & 20 & 20 \\
Throughput (tok/s) & 417.3 & \na & 390.2 \\
\bottomrule
\end{tabular}
\end{table}

\begin{table}[!ht]
  \centering
  \caption{\textbf{At full load, \method decodes more requests at once, and they wait less for their first token.} Running: decoded at once; the rest wait. TTFT: mean time to first token; 69\,/\,70: in the runs against DFlash\,/\,DSpark.}
  \label{tab:serving}
  \footnotesize
  \setlength{\tabcolsep}{3pt}
  \begin{tabular*}{0.6\linewidth}{@{\extracolsep{\fill}}lrrr@{}}
    \toprule
    & \method & DFlash & DSpark \\
    \midrule
    \multicolumn{4}{@{}l}{\emph{Text, 32K tokens, 32 concurrent requests}} \\
    \quad Running requests & 29 & 17 & 16 \\
    \quad TTFT (s) & 18.6 & 41.3 & 41.5 \\
    \addlinespace[2pt]
    \multicolumn{4}{@{}l}{\emph{Multimodal, 128K tokens, 8 concurrent requests}} \\
    \quad Running requests & 6 & 4 & 4 \\
    \quad TTFT (s) & 69\,/\,70 & 82 & 82 \\
    \bottomrule
  \end{tabular*}
\end{table}

\subsection{Round time}
\label{sec:roundsplit}
\Cref{tab:roundsplit} splits each round into draft, verification and host work. We time each part with CUDA events in SGLang, in a separate run whose outputs match those of the speed measurements. Verification accounts for 75--77\% of every round. Each drafter overlaps 1.2--1.4\,ms of its draft with the host's preparation of the verification, and the rest of the draft adds directly to the round. \method's draft takes 0.18--0.27\,ms longer than DFlash's, even though it has fewer parameters and reads about 10\% fewer weight bytes. Its head drafts the 15 tokens one after another. Swapping in a head without the GDN update shows that this update alone adds 0.08--0.11\,ms per round. DSpark's head adds 0.26--0.28\,ms to the DFlash backbone.

\begin{table}[!ht]
\centering
\caption{\textbf{Verification dominates every round.} Milliseconds per round. Draft: full draft time on the GPU, including the part hidden behind host work. Other: host work not hidden behind the GPU. 8K--128K: 105-prompt subset.}
\label{tab:roundsplit}
\footnotesize
\begin{tabular}{@{}llrrrr@{}}
\toprule
Set & Drafter & Draft & Verify & Other & Total \\
\midrule
Short text & \method & 2.20 & 9.31 & 0.75 & 12.26 \\
 & DFlash & 1.93 & 9.33 & 0.81 & 12.07 \\
 & DSpark & 2.21 & 9.33 & 0.84 & 12.38 \\
\addlinespace[3pt]
8K & \method & 2.23 & 9.48 & 0.73 & 12.44 \\
 & DFlash & 2.05 & 9.50 & 0.83 & 12.38 \\
 & DSpark & 2.31 & 9.50 & 0.80 & 12.61 \\
\addlinespace[3pt]
32K & \method & 2.39 & 9.99 & 0.75 & 13.12 \\
 & DFlash & 2.19 & 10.01 & 0.85 & 13.05 \\
 & DSpark & 2.45 & 10.01 & 0.82 & 13.28 \\
\addlinespace[3pt]
128K & \method & 2.91 & 12.02 & 0.85 & 15.78 \\
 & DFlash & 2.74 & 12.04 & 0.96 & 15.74 \\
 & DSpark & 3.00 & 12.04 & 0.93 & 15.97 \\
\bottomrule
\end{tabular}
\end{table}

\subsection{Logit lens by layer}
\label{sec:app:lens}
\Cref{tab:lens} applies the target's final norm and LM head to the input of several layers of Qwen3.5-4B, offline in PyTorch and with no drafter. We count how often the result equals the target's next token at the 15 draft positions after each of 55,758 anchors from short-text prompts. Agreement climbs steeply in the top layers, from 32\% at the input of layer 28 to 80\% at the input of layer 31.

\begin{table}[!ht]
\centering
\caption{\textbf{Most next-token agreement emerges in the target's top four layers.} Logit-lens agreement (\%) with the target's next token at the input of each layer; the output of layer 31 gives 100\% by definition.}
\label{tab:lens}
\footnotesize
\setlength{\tabcolsep}{5pt}
\begin{tabular}{@{}lrrrrr@{}}
\toprule
Input of layer & 24 & 28 & 29 & 30 & 31 \\
\midrule
Agreement (\%) & 12.4 & 31.7 & 39.1 & 49.2 & 80.1 \\
\bottomrule
\end{tabular}
\end{table}

\subsection{Attention of the target's layer 31}
\label{sec:app:tgtattn}
This offline PyTorch readout compares the attention of the target's layer 31 with that of the layer each multimodal drafter uses to read far context. For \method, this is inherited layer 31. For DFlash, it is the unwindowed layer, the one draft layer without a 4,096-position window (\mainref{sec:lead}). We use the far-dependent answer tokens (\mainref{sec:lead}) of the 32 multi-page document prompts at 128K. The target attends from the position before each token and the drafter from one position later. Since the queries differ, we compare where attention goes. The target's layer 31 puts 11\% of its attention on the answer page, \method's 17\% and DFlash's 3\%. \method mostly agrees with the target on the page. Its most-attended page is the target's for 79\% of the tokens, against 25\% for DFlash. Measured as one minus the total-variation distance, its distribution over pages overlaps the target's by 0.71, against 0.54 for DFlash.

Before training, inherited layer 31 has the target's weights and reads the target's keys and values. Yet it picks the target's page for only 28\% of these tokens (overlap 0.63), about as often as DFlash's trained layer (25\%). Unlike the target's layer 31, it forms its queries from the entry projection's estimate of the target's input. Fed the target's own layer-31 input instead, the inherited layer picks the target's page for 100\% of these tokens, since it then reproduces the target's layer 31. Training leaves the keys and values unchanged and adapts the query side: the entry projection, layers 28--30 and the query projection of layer 31. After training, inherited layer 31 also picks the target's page for 65\% of the other answer tokens (31\% before training). %

\begin{figure*}[t]
\centering
\includegraphics[width=\textwidth]{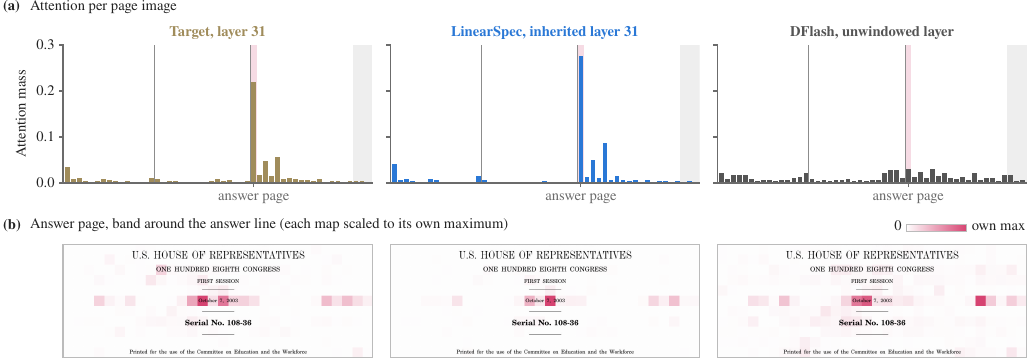}
\caption{\textbf{On this prompt, inherited layer 31 attends to the same page and line as the target's layer 31.} Attention averaged over heads and the six far-dependent answer tokens of the 97K-token prompt of \mainref{fig:attn}b. (a)~Attention mass per page image; gray lines: document boundaries; gray band: last 4,096 positions. (b)~Attention per image patch around the answer line (``October 7, 2003'').}
\label{fig:tgtattn}
\end{figure*}

For the far-dependent answer tokens, DFlash's layer puts more of its attention beyond the last 4,096 positions than \method's layer 31 does (66\% against 54\%), but spreads it over all pages. \Cref{fig:tgtattn} shows the example prompt of \mainref{fig:attn}b, a 97K-token prompt from the 128K document-QA set. On its answer page, the target's attention peaks on the line containing the answer, a hearing date, and \method's attention falls on the same line. Of the target's 19 most-attended image patches, 14 are also among \method's top 19 and 10 among DFlash's. \Cref{sec:app:ocr} splits the AL gain on the same 32 prompts by whether a far-dependent token appears as text on a page.

\subsection{Test-time memory interventions}
\label{sec:app:interv}
These tests extend \mainref{tab:interv}. The state-swap and state-zeroing tests leave the pointer enabled; the layer-31 window and image-removal results are those of \mainref{tab:interv}, with the pointer disabled. Swapping states between the two prompts of a size-2 batch lowers AL on the 150 short-text turns by 28.3\%. On the 216 long multimodal prompts, zeroing the inherited GDN states of \method after the multimodal phase lowers decode speed by 9.0\% and AL by 9.2\%. By set, decode speed falls by 6.9\% on document QA, 8.9\% on GovReport and 9.5\% on Video-MME long with subtitles. Limiting layer 31 and its successor read to the last 4,096 positions lowers AL on multi-page documents by 11.4\%, 16.4\% and 15.5\% at 32K, 64K and 128K. At 128K, this turns \method's AL gain over DFlash (drafters before the multimodal phase) from $+13.1\%$ into $-4.5\%$. We also remove the page images' keys and values from the cache read by layer 31, or by DFlash's draft layers. On 128K-token multi-page documents, this lowers AL by 18.0\% for \method and 4.2\% for DFlash and turns the gain into $-3.2\%$. Removing the frames of the 60 Video-MME long videos at 128 frames in the same way lowers AL by 1.4\% for \method and 1.9\% for DFlash.

\subsection{Retrained memory controls}
\label{sec:app:retrain}
The test-time interventions of \mainref{tab:interv} measure what the trained \method relies on. They do not measure what each part would contribute to a drafter trained without it. Retrained without the inherited GDN states, with read-only states or with layer 31 windowed, the drafter retains most of its long-text lead over DFlash. Retrained at 75K prompts without the successor read, it retains about 45\% of the lead. This is close to the 42--54\% retained by the in-place-read control below, which keeps the successor read, pointer and head but has neither the inherited weights nor the GDN states.

\paragraph{Single removals.} At 75K training prompts, we retrain \method, one seed each, in two variants: with its inherited GDN states zeroed (Z), and with layer 31 windowed to the last 4,096 positions in both training and inference (W). W keeps the successor read and the pointer over the whole context. On the 90 prompts of the 105-prompt subset outside synthetic retrieval, Z changes speed by $-5.4\%$ [$-10.4$, 0.8] and W by $-3.0\%$ [$-7.3$, 1.6] relative to \method. Against the 75K DFlash, Z is 14.9\% faster, W 18.0\% and \method 20.8\%; each comparison is a separate paired run, so the ratios do not multiply exactly. On all 350 long-text prompts, Z and W change speed by $-5.7\%$ [$-7.9$, $-3.3$] and $-3.3\%$ [$-5.3$, $-1.2$] relative to \method, and both changes are significant. On short text, Z is also 6.7\% slower, while W is unchanged. A drafter retrained without the successor read (one seed) loses almost no short-text speed ($-0.5\%$). On the same 90 prompts, it is 10.1\% slower than \method and 9.3\% faster than DFlash. After a 1-epoch multimodal phase, W is slower than \method trained the same way, by 4.8\% on document QA (not significant), 8.4\% on GovReport and 4.1\% on Video-MME long with subtitles. Its AL is lower by 4.8\%, 8.6\% and 4.2\%, and round times are unchanged. On single images, W matches \method.

\paragraph{Read-only states.} Inherited layers 28--30 advance copies of the target's GDN states over each draft block. At test time, we hold the states of the trained checkpoint fixed by setting the decay gates of layers 28--30 to 1 and their write gates to 0. Decode speed then drops by 31.1\% on the 90 prompts and 36.0\% on the 150 short-text turns, and AL on the short-prompt AL set drops by 32.5\%. Zeroing the states of the same checkpoint instead lowers speed on the 90 prompts by 9.4\%. A drafter retrained at 75K prompts with read-only states (one seed) changes speed on the 90 prompts by $-3.0\%$ [$-7.5$, 1.7] relative to \method, which is not significant. By length, the changes are $+3.0\%$, $-2.3\%$ and $-8.7\%$ [$-14.6$, $-1.4$] at 8K, 32K and 128K, and only the last is significant. This drafter is still 17.8\% [10.2, 25.7] faster than the 75K DFlash, and its AL on the short-prompt AL set changes by $-1.9\%$ [$-3.5$, $-0.3$]. The trained drafter relies on advancing the states, whereas a drafter trained without advancing them loses mainly at 128K.

\paragraph{In-place-read control.} At 75K training prompts, we also retrain, with two seeds, a control that keeps only the in-place read of the target's layer-31 KV cache. Every trainable tensor of layers 28--31 is randomly initialized, and the GDN states are zeroed. Layer 31 reads the target's cache through the target's frozen key and value projections. The head, pointer and successor read are as in \method. On the same 90 prompts, the control changes speed by $-10.3\%$ [$-15.2$, $-5.3$] and $-8.1\%$ [$-12.3$, $-3.7$] relative to \method trained with the same seed. Randomly initializing layers 28--31 alone changes speed by $-7.8\%$ on these 90 prompts (a separate paired run). Both drops are close to this value and smaller in magnitude than its sum with Z's $-5.4\%$. The ``Random-init.\ 28--31'' drafter of \mainref{tab:roadmap} is 13.9\% faster than DFlash on these 90 prompts. The control is still 8.8\% [0.9, 17.9] and 11.4\% [5.2, 17.8] faster than the 75K DFlash of the same seed. \method's leads are 20.8\% and 21.1\%, of which the control retains 42\% and 54\%. Over three seeds, \method's lead on these 90 prompts varies by 4.1 points (20.8--24.9\%). On all 350 long-text prompts, for which \mainref{tab:roadmap} reports seed 0, the control is 8.6\% slower than \method in both seeds. Round times match within 1\%, so the speed differences track AL. On short text, the control is 4.6\% and 7.3\% slower than \method and 2.5\% and 2.3\% slower than DFlash; both intervals against DFlash include 0. \Cref{sec:app:equipped} tests the converse: adding the pointer and successor read to DFlash+GDN head.

\paragraph{After a multimodal phase.} The seed-0 control and the seed-0 75K \method also each go through the same 1-epoch multimodal phase. Neither is the multimodal \method of \cref{tab:main}, which is trained on 1.2M prompts with a 3-epoch multimodal phase. Against the seed-0 75K \method, the control changes speed by $-9.8\%$ [$-12.0$, $-7.6$] on document QA, $-9.0\%$ [$-10.3$, $-7.8$] on GovReport and $-9.0\%$ [$-12.8$, $-4.6$] on Video-MME long with subtitles, all at 128K tokens. On the 374 single images (four standard sets and HR-Bench), it changes speed by $-10.6\%$ [$-11.3$, $-9.9$]. Round times match within 0.8\%, and the AL gaps are of the same size. Against the 75K DFlash with the same 1-epoch multimodal phase, the seed-0 75K \method is 19.9\% [16.0, 24.3] faster on the 216 long multimodal prompts, and the control 8.4\% [5.2, 12.3]. That is about 42\% of \method's lead, close to the 42--54\% on long text. By set, the leads of \method and the control are $+14.6\%$ and $+3.3\%$ (not significant) on document QA, $+21.4\%$ and $+10.7\%$ on GovReport, and $+20.2\%$ and $+8.4\%$ on Video-MME long with subtitles.

\subsection{Number of inherited layers}
\label{sec:app:depth}
\Cref{tab:depth} varies only the number of inherited top layers of Qwen3.5-4B, from two (layers 30--31) to six (layers 26--31), with the same 1.2M training prompts, schedule, seed, head and pointer. Each drafter's entry projection is fitted for its own lowest inherited layer. The five- and six-layer drafters also inherit full-attention layer 27. AL rises with depth, with diminishing returns: two to four layers add about 6\%, and four to six another 1--5\%. Each inherited layer also lengthens every round, and the second full-attention layer (27) reads the whole context, so its computation grows with length. Decode speed is within 4.3\% of \method's. No other depth is faster on long text or at 128K; of these deficits, only the six-layer drafter's on long text is significant.

\begin{table}[!ht]
\centering
\caption{\textbf{Four inherited layers are the fastest at long context.} Relative AL and decode speed (\%), drafter\,/\,\method$\,-\,1$. AL set: short-prompt AL set. Short: 150 short-text turns. Long: 105-prompt subset; 128K: its 128K-token prompts. \na: not measured.}
\label{tab:depth}
\footnotesize
\setlength{\tabcolsep}{5pt}
\begin{tabular}{@{}lrrrrr@{\hspace{12pt}}rrr@{}}
\toprule
& & \multicolumn{3}{c}{AL (\%)} & \multicolumn{3}{c}{Speed (\%)} \\
\cmidrule(lr){3-5}\cmidrule(l){6-8}
Inherited & Params & AL set & Short & Long & Short & Long & 128K \\
\midrule
2 (30--31) & 391M & $-5.9$ & $-5.5$ & $-5.8$ & $-2.1$ & $-3.1$ & $-3.1$ \\
\textbf{4 (28--31), \method} & 617M & \multicolumn{6}{c}{reference} \\
5 (27--31) & 725M & $+3.2$ & $+2.7$ & $+1.3$ & $+1.0$ & $-1.7$ & $-4.3$ \\
6 (26--31) & 837M & \na & $+4.7$ & $+0.9$ & $+1.3$ & $-3.9$ & $-3.8$ \\
\bottomrule
\end{tabular}
\end{table}

\subsection{Pointer and successor-read ablations}
\label{sec:app:pointer}
We turn off the successor read at test time, with the same checkpoint and the pointer enabled. \method's AL drops by 6.1\% on the short-prompt AL set, 8.2\% on the 150 short-text turns and 15.0\% on the 350 long-text prompts. Decode speed drops by 8.1\% on the short-text turns and 15.4\% on long text (11.3\% without synthetic retrieval). On the 216 long multimodal prompts, AL and decode speed both fall by 8.7\%, with unchanged round times. By set, speed falls by 6.3\% on document QA, 3.0\% on GovReport and 11.6\% on Video-MME long with subtitles. The trained drafter relies on the read. A drafter retrained without it is 10.1\% slower than \method on the 90 long-text prompts outside synthetic retrieval (\cref{sec:app:retrain}).

The pointer ablations of \mainref{sec:ablations} disable the pointer at inference with the weights unchanged and the successor read on. We pool 1,191 multimodal prompts: the 216 long multimodal prompts of \mainref{tab:main}, the 374 single images, and 601 prompts from the further sets of \cref{tab:longmm} and MP-DocVQA. On these, the pointer raises decode speed and AL by 2.0\%. On single images alone, it raises them by 1.0\% and 1.4\%. In the teacher-forced greedy check (\cref{sec:app:lossless}), outputs with the pointer disabled differ from the teacher-forced choice only where the target's top-two logit margin is at most 3.0; for autoregressive decoding, this bound is 3.2. On 514 scored multimodal prompts from seven sets, disabling the pointer leaves task scores unchanged ($+0.0$ points). With the pointer disabled, the drafter scores $-0.6$ points against autoregressive decoding, which is not significant. The pointer adds about 0.4\% to round time. With the pointer disabled, \method is still 13.5\% faster than DFlash on the 216 long multimodal prompts.

\subsection{Acceptance during training}
\label{sec:dataeff}
\begin{figure}[!ht]
\centering
\includegraphics[width=0.78\linewidth]{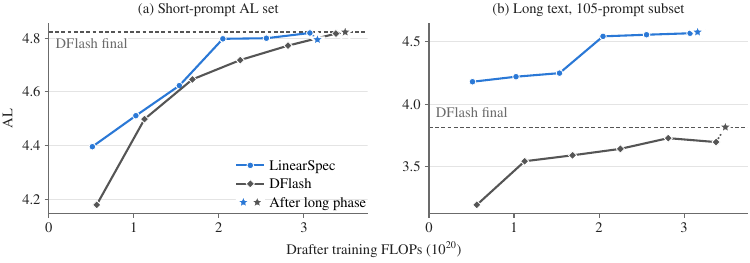}
\caption{\textbf{After one epoch, \method's long-text AL already exceeds DFlash's final AL.} AL after each short-phase epoch and after the long phase, against cumulative drafter training FLOPs. (a)~Short-prompt AL set. (b)~105-prompt subset.}
\label{fig:dataeff}
\end{figure}

\Cref{fig:dataeff} evaluates the checkpoint saved after each of the six short-phase epochs of the 1.2M runs, and the final checkpoint after the long phase, for \method and DFlash. These are the text-only training phases, before the multimodal phase, and all measurements use text prompts. Both runs use the same data, order, batch and schedule. The epoch checkpoints come from one cosine schedule, not from separately trained shorter runs. For the same number of training samples, \method uses about 9\% fewer drafter training FLOPs.

On the 105-prompt long-text subset, \method leads at every checkpoint, by 18--31\%. Its first checkpoint, at 15\% of DFlash's total drafter FLOPs, already accepts more tokens per round than DFlash's final one (4.18 against 3.82). DFlash gains 3\% from its 40K-token long phase, and \method 0.2\%. On the short-prompt AL set, \method leads by 5.2\% after the first epoch, and the two drafters are within 2\% of each other from the second epoch on. \Cref{sec:app:lcurve} tracks inherited against randomly initialized layers 28--31 in the same way.

At 75K training prompts, \method and DFlash each have three training seeds. Excluding prompts on which any drafter's output loops, \method accepts $8.9\pm1.4$\% (mean $\pm$ s.d.\@) more tokens than DFlash on the short-prompt AL set and 31.8\% more on 175 long-text prompts (35 at each of the five lengths). These three-seed runs give the spread cited in \mainref{tab:roadmap}, whose rows use seed 0. They cover only the total gain of \method over DFlash; the intermediate design steps are trained with one seed (\cref{sec:app:recipe}).

\begin{figure}[!ht]
\centering
\includegraphics[width=0.78\linewidth]{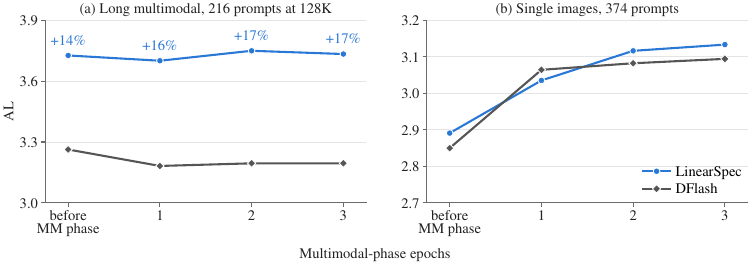}
\caption{\textbf{\method leads on long multimodal inputs before and throughout the multimodal phase.} AL before the multimodal phase (after the long phase) and after each of its epochs. (a)~216 long multimodal prompts, with \method's relative AL over DFlash. (b)~Single images (four standard sets and HR-Bench, 374 prompts).}
\label{fig:dataeffmm}
\end{figure}

\Cref{fig:dataeffmm} follows the multimodal phase in the same way, evaluating the multimodal drafters after each of its three epochs. Epochs 1 and 2 are intermediate checkpoints of one 3-epoch schedule. On the 216 long multimodal prompts, \method already accepts 14\% more tokens than DFlash after the text phases, before any multimodal data. During the multimodal phase, its AL there stays at 3.70--3.75, while DFlash's drops from 3.26 before the phase to 3.18--3.19. \method leads by 16--17\% at every multimodal checkpoint. On single images, both drafters gain about 8\% and stay within 1.4\% of each other.

\subsection{Output length and end-to-end time}
\label{sec:app:outlen}
Complementing \cref{sec:app:e2e}, \cref{tab:outlen} uses 9 Video-MME long prompts with subtitles (131--136K tokens) and forces exactly $L$ output tokens, at batch size 1. The time to first token is about 24\,s for every drafter and for autoregressive decoding. The end-to-end gain and the decode share of request time both grow with $L$.

\begin{table}[!ht]
\centering
\caption{\textbf{The end-to-end gain grows with the output length.} 9 Video-MME long prompts with subtitles at 128K, batch size 1, exactly $L$ output tokens. Relative decode and end-to-end (E2E: time to first token plus decode) speed (\%) of \method [95\% CI]. Decode share: \method's decode time over its request time. Two E2E cells over autoregressive decoding ($L=512$, 2,048) and the $L=2{,}048$ decode cell include delayed requests (see text).}
\label{tab:outlen}
\footnotesize
\begin{tabular}{@{}rrrrrr@{}}
\toprule
& & \multicolumn{2}{c}{Over DFlash} & \multicolumn{2}{c}{Over autoregressive decoding} \\
\cmidrule(lr){3-4}\cmidrule(l){5-6}
$L$ & Decode share & Decode & E2E & Decode & E2E \\
\midrule
128 & 2.8\% & $+7.3$ & $+0.6$ [0.3, 0.9] & $+92.7$ & $+3.0$ [2.2, 3.8] \\
512 & 8.9\% & $+13.8$ & $+2.0$ [1.1, 2.8] & $+129.9$ & $+8.5$ [3.8, 12.9] \\
1,024 & 14.8\% & $+12.4$ & $+2.5$ [1.2, 4.0] & $+163.4$ & $+24.3$ [21.9, 26.9] \\
2,048 & 23.0\% & $+10.0$ & $+3.1$ [1.0, 6.0] & $+224.1$ & $+44.4$ [25.4, 62.8] \\
\bottomrule
\end{tabular}
\end{table}
In two comparisons with autoregressive decoding, transient server slowdowns delayed a few requests (time to first token up to 58\,s) and, at $L=2{,}048$, one autoregressive decode. Excluding these prompts from both arms (a post hoc choice), \method is 12.1\% faster end to end at $L=512$ and 48.1\% at $L=2{,}048$, with decode gains of $+139\%$ and $+215\%$.

\subsection{Batched serving against autoregressive decoding}
\label{sec:app:batched}
\begin{table}[!ht]
\centering
\caption{\textbf{\method's throughput gain over autoregressive decoding exceeds DFlash's and DSpark's at 16 and 32 concurrent requests, and falls from 105\% at one request to 16\% at 32.} 70 long-text prompts at 32K tokens (24 at $c=1$); $c$: concurrent requests. Serving throughput: output tokens per second over all requests, relative to autoregressive decoding at the same $c$ (\%), each pair measured in the same job. \na: not measured in the same job.}
\label{tab:batched}
\footnotesize
\begin{tabular}{@{}lrrrrr@{}}
\toprule
Drafter & $c=1$ & 4 & 8 & 16 & 32 \\
\midrule
\method & $+105.4$ & $+59.3$ & $+35.9$ & $+21.3$ & $+16.2$ \\
DFlash & \na & \na & \na & $+11.7$ & $+7.0$ \\
DSpark & \na & \na & \na & $+14.5$ & $+8.7$ \\
\bottomrule
\end{tabular}
\end{table}
\Cref{tab:batched} compares serving throughput with autoregressive decoding, in paired runs separate from those of \cref{tab:serving}. At $c=32$, the KV pools of \cref{tab:efficiency} (about 951K tokens for \method) admit 28 concurrent requests for \method{} and 16 for DFlash and DSpark, and autoregressive decoding runs all 32. The mean time to first token is 20.7\,s for \method, 43.5\,s for DFlash and 16.6\,s for autoregressive decoding.

On 12 long multimodal prompts at 128K, \method's throughput exceeds that of autoregressive decoding by 14\%, 23\%, 9\% and 12\% at $c=1$, 2, 4 and 8. In separate jobs, DFlash's margins over autoregressive decoding at $c=4$ and 8 are 9.5\% and 8.5\%, and DSpark's 6.5\% and 8.2\%. Prefill dominates these runs, and throughput varies widely between repeats.

\section{Further controls}
\label{sec:app:added}
These controls complement the ablations of \cref{sec:app:analysis}. \Cref{sec:app:equipped,sec:app:ocr} probe the long-context lead, and \cref{sec:app:lcurve} follows the ``Random-init.\ 28--31'' comparison of \mainref{tab:roadmap} through training. \Cref{sec:app:dqsizes} extends document QA without the quote request to all targets, \cref{sec:app:tfal} compares AL on identical token sequences, \cref{sec:app:smp} uses top-$p$ and top-$k$ sampling, \cref{sec:app:eaglevl} compares with a retrained EAGLE-3-style VLM drafter, and \cref{sec:app:taskscore} lists the task scores on Qwen3.5-4B. All runs follow the protocol of \cref{sec:app:eval} unless noted.

\subsection{DFlash+GDN head with the pointer and successor read}
\label{sec:app:equipped}
No baseline in \mainref{tab:main} has the context pointer or the successor read. We add both to DFlash+GDN head, reading successors from the target's layer-31 KV cache as in \method. We train this \emph{equipped} baseline on 75K prompts with the same data, order and schedule as the 75K DFlash+GDN head (\cref{tab:equipped}). On the 90 prompts of the 105-prompt subset outside synthetic retrieval, the two components raise long-text speed by 5.1\%, and on the whole 105-prompt subset by 12.6\%. \method is still 22.1\% faster than the equipped baseline on the 90 prompts. On short inputs, \method's differences from the equipped baseline are not significant: $+2.2\%$ in speed on the 150 short-text turns and $+1.0\%$ in AL on the short-prompt AL set. The in-place-read control of \cref{sec:app:retrain} complements this test by removing the inherited weights and states instead.

To check that the equipped baseline is served correctly, we replay its served outputs offline on the short-prompt AL set. Served and replayed acceptance agree in 95.8\% of rounds, against 95.2\% for \method at 75K prompts.

\begin{table}[!ht]
\centering
\caption{\textbf{The pointer and successor read make DFlash+GDN head 5.1\% faster on 90 long-text prompts; \method remains 22.1\% faster.} 75K training prompts, one seed. Equipped: DFlash+GDN head with both components. Relative decode speed (\%), or relative AL where marked; [95\% CI] for the equipped baseline. 90 prompts: the 105-prompt subset outside synthetic retrieval.}
\label{tab:equipped}
\footnotesize
\begin{tabular}{@{}lrr@{}}
\toprule
Set & Equipped over DFlash+GDN head & \method over equipped \\
\midrule
Short-prompt AL set (1,263), AL & $+4.2$ [2.1, 6.6] & $+1.0$ \\
Short text (150) & $0.0$ [$-2.4$, 2.8] & $+2.2$ \\
Long text, 90 prompts & $+5.1$ [1.0, 9.4] & $+22.1$ \\
\quad 8K\,/\,32K\,/\,128K & $+4.6$\,/\,$+2.1$\,/\,$+8.4$ & $+18.6$\,/\,$+20.9$\,/\,$+25.9$ \\
Long text, 105-prompt subset & $+12.6$ & $+22.4$ \\
Long text, other 210 prompts outside synthetic retrieval & $+6.3$ [3.7, 9.1] & $+16.6$ \\
\bottomrule
\end{tabular}
\end{table}

\subsection{Page text in far-dependent answers}
\label{sec:app:ocr}
We use the 32 multi-page document prompts at 128K from \cref{sec:app:tgtattn}, whose DocVQA pages come with the dataset's OCR. We label a far-dependent answer token (\mainref{sec:lead}) as page text if the 5-token window centered on it appears in the OCR of a page in the prompt. By this rule, 35\% of far-dependent tokens are page text, and the AL gain concentrates on them. After the multimodal phase, \method's AL on these tokens is 64\% higher than DFlash's and 62\% higher than DSpark's. On the other far-dependent tokens, the gaps are 15\% and 9\%. A post hoc split shows that nearly all page-text tokens appear only in the page images, not in the prompt's text or the earlier output. These image-only tokens make up about 32 of the 35 percentage points, and the pointer cannot propose them. On these tokens, \method's AL is 77\% higher than DFlash's.

The concentration of the gain on page-text tokens persists within strata of answer position, answer length and token type (digits, words), with 3- and 9-token windows, and under a stricter far-dependence label. It disappears only in the last quarter of the answers and on punctuation. As a chance control, matching against the OCR of pages not in the prompt marks 7\% of tokens, which show no significant AL gain. About 30\% of the unmatched tokens begin or end a quote, where the 5-token window extends past the page text. On these, \method's AL is 30\% higher than DFlash's. On the remaining unmatched tokens it is 10\% higher than DFlash's and 4\% higher than DSpark's.

\subsection{Inherited and randomly initialized layers during training}
\label{sec:app:lcurve}
\begin{figure}[!ht]
\centering
\includegraphics[width=\linewidth]{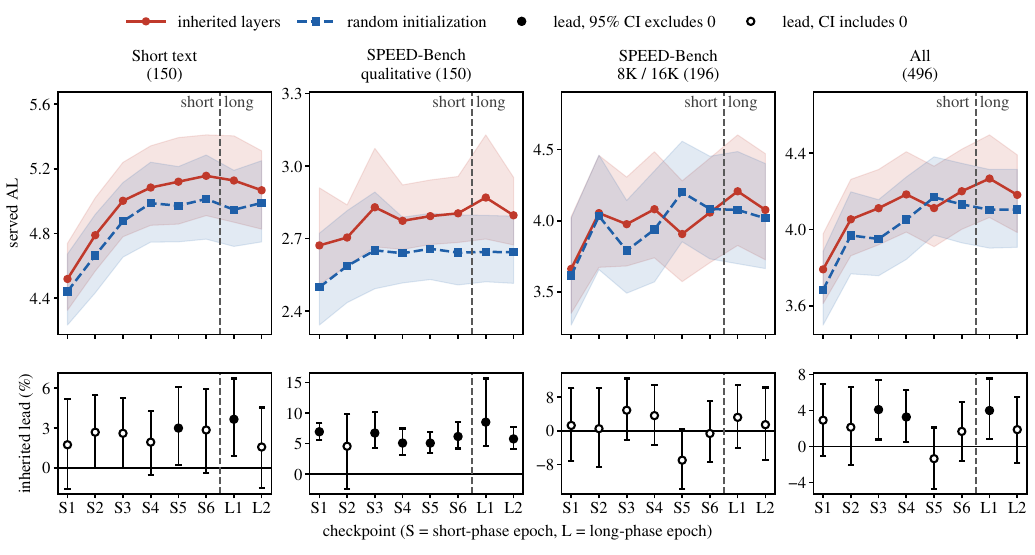}
\caption{\textbf{The inherited drafter leads slightly at 7 of 8 checkpoints.} Served AL after each short-phase (S) and long-phase (L) epoch at 75K training prompts, one seed per arm; bands: 95\% bootstrap CIs over prompts; y-scales differ between panels. Bottom: relative AL of the inherited drafter over the randomly initialized one; filled markers: CI excludes 0.}
\label{fig:lcurve}
\end{figure}

\Cref{fig:lcurve} tracks the ``Random-init.\ 28--31'' comparison of \mainref{tab:roadmap} over training. We train \method on 75K prompts with layers 28--31 either inherited from the target or randomly initialized (one seed each). After each epoch we measure served AL on the 150 short-text turns and on 346 SPEED-Bench prompts. Pooled over all 496 prompts, the inherited drafter leads by about 2--4\% at 7 of the 8 checkpoints, and the 95\% CI excludes 0 at 3 of them. The gap stays roughly constant over training, which is more consistent with a fixed offset than with faster convergence. After the first epoch, pooled AL moves by up to 3\% between consecutive epochs (up to 7\% on the 8K- and 16K-token prompts), comparable to the gap. The lead is largest, 5--8\%, on SPEED-Bench's qualitative (chat-style) prompts and is not significant on its 8K- and 16K-token prompts.

\subsection{Document QA without the quote request on all targets}
\label{sec:app:dqsizes}
\Cref{tab:dqsizes} extends the no-quote document-QA row of \cref{tab:quote} to all three targets and to DSpark. A rerun of the 4B comparison with DFlash reproduces the 20.2\% of \cref{tab:quote} (AL $+20.4\%$ against $+20.3\%$).

\begin{table}[!ht]
\centering
\caption{\textbf{Without the quote request, \method is 16--23\% faster than DFlash and 12--13\% faster than DSpark on document QA.} 100 document-QA prompts at 128K, drafters after the multimodal phase. Relative decode speed (\%) of \method over the baseline, relative AL in gray; [95\% CI] for all 100 prompts. By source: MMLongBench-Doc (60)\,/\,LongDocURL (20)\,/\,SlideVQA (20). 9B DSpark: not run for this comparison.}
\label{tab:dqsizes}
\footnotesize
\begin{tabular}{@{}llr>{\color{algray}}rr@{}}
\toprule
Target & Baseline & \multicolumn{2}{c}{All 100} & By source \\
\midrule
2B & DFlash & $+16.2$ [12.9, 19.8] & $+16.9$ & $+14.6$\,/\,$+15.7$\,/\,$+25.4$ \\
   & DSpark & $+12.5$ [9.4, 16.3] & $+9.9$ & $+10.2$\,/\,$+14.9$\,/\,$+19.5$ \\
4B & DFlash & $+20.2$ [16.5, 24.0] & $+20.4$ & $+21.4$\,/\,$+15.4$\,/\,$+23.4$ \\
   & DSpark & $+12.0$ [8.5, 15.6] & $+10.7$ & $+12.3$\,/\,$+7.9$\,/\,$+18.1$ \\
9B & DFlash & $+23.2$ [18.1, 29.4] & $+21.6$ & $+18.4$\,/\,$+27.4$\,/\,$+39.9$ \\
\bottomrule
\end{tabular}
\end{table}

\subsection{Teacher-forced acceptance}
\label{sec:app:tfal}
The drafters' outputs differ slightly (\cref{sec:app:lossless}), so each drafter's AL is measured on its own text. To compare all drafters on the same text, we force every drafter's verification in SGLang to commit the autoregressive greedy output of each prompt and measure AL along that path (\emph{teacher-forced AL}). Each drafter runs with its served kernels and CUDA graphs, and on every prompt the forced output equals the autoregressive one. Unlike the teacher-forced greedy check of \cref{sec:app:lossless}, which re-scores each drafter's own output, this test fixes the output and varies only the drafts. \Cref{tab:tfal} gives the ratios. For each whole set, teacher-forced AL is within 3\% of served AL for every drafter, and every ratio has the same sign as the served one. Per length, only the 8K ratio over DSpark differs: it is $-1.9\%$ [$-4.8$, $+2.2$] teacher-forced, while on the same prompts the served AL favors \method (4.67 against 4.30).

\begin{table}[!ht]
\centering
\caption{\textbf{On the same token sequences, the pooled AL ratios agree with the served ones.} Teacher-forced AL (\%) of \method over each baseline [95\% CI], drafters after the multimodal phase on long multimodal prompts and before it otherwise.}
\label{tab:tfal}
\footnotesize
\begin{tabular}{@{}lrr@{}}
\toprule
Set & Over DFlash & Over DSpark \\
\midrule
Short text (150) & $+1.7$ [1.0, 2.4] & $-7.7$ [$-8.2$, $-7.1$] \\
Long text, 105-prompt subset & $+19.9$ [14.0, 26.9] & $+12.7$ [6.8, 19.8] \\
\quad 8K\,/\,32K\,/\,128K & $+5.0$\,/\,$+17.9$\,/\,$+38.6$ & $-1.9$\,/\,$+10.1$\,/\,$+31.7$ \\
Long multimodal, all (216) & $+16.4$ [14.0, 19.3] & $+7.5$ [5.2, 10.0] \\
\bottomrule
\end{tabular}
\end{table}

\subsection{Sampling with top-\texorpdfstring{$p$}{p} and top-\texorpdfstring{$k$}{k}}
\label{sec:app:smp}
We call the target's own autoregressive sampling \emph{plain sampling}. \Cref{tab:smp} repeats the long multimodal comparison with DFlash, drafters after the multimodal phase, under the target's recommended sampling settings: temperature 0.7, top-$p$ 0.8 and top-$k$ 20 without thinking, and temperature 1.0, top-$p$ 0.95 and top-$k$ 20 with thinking. Each drafter runs with 4 seeds and plain sampling with one. With top-$p$ below 1, SGLang's verification applies top-$k$ before top-$p$, whereas plain sampling applies them jointly. In addition, bf16 noise in verification can flip tokens near the top-$p$ cutoff. Both drafters share this verification, so neither samples exactly from plain sampling's distribution. We also run plain sampling with the verification's top-$k$-first order.

\method is 14.3\% faster without thinking. With thinking, its lead drops to 9.0\%, and to 3.4\% on document QA. We compare five pairs: each drafter against both forms of plain sampling, and the two forms against each other. With two metrics and two settings, this makes 20 comparisons, and no task-score difference is significant after Bonferroni correction over them. Before correction, two of the 20 intervals exclude 0, both on GovReport ROUGE-L without thinking: \method is 0.71 [0.11, 1.32] below plain sampling, and plain sampling is 0.81 above its top-$k$-first form. For both drafters, thinking outputs average about 3,100 tokens, and a quarter reach the output limit (8,192 tokens for documents, 4,096 for Video-MME). About 21\% of the thinking outputs, for every drafter and for plain sampling, end without a final answer.

\begin{table}[!ht]
\centering
\caption{\textbf{Under the recommended sampling settings, \method stays 9--14\% faster than DFlash on long multimodal prompts, with task scores not significantly different from plain sampling after Bonferroni correction.} 216 long multimodal prompts at 128K, 4 seeds. Relative to DFlash: decode speed [95\% CI] and AL over all 216 prompts, then decode speed per set (\%). Task score: \method\,/\,DFlash\,/\,plain sampling; Doc.\ QA: relaxed-match accuracy (\%); GovReport: ROUGE-L F1. Plain sampling uses one seed.}
\label{tab:smp}
\footnotesize
\setlength{\tabcolsep}{4pt}
\begin{tabular}{@{}lrrrrrrr@{}}
\toprule
& \multicolumn{5}{c}{Relative to DFlash (\%)} & \multicolumn{2}{c}{Task score} \\
\cmidrule(lr){2-6}\cmidrule(l){7-8}
Setting & Speed & AL & Doc.\ QA & GovReport & Video-MME & Doc.\ QA & GovReport \\
\midrule
No thinking & $+14.3$ [11.9, 16.8] & $+15.9$ & $+19.7$ & $+17.7$ & $+11.3$ & 68.5\,/\,67.2\,/\,64.6 & 23.0\,/\,23.3\,/\,23.7 \\
Thinking & $+9.0$ [6.7, 11.4] & $+10.0$ & $+3.4$ & $+12.0$ & $+13.8$ & 64.6\,/\,67.4\,/\,65.9 & 22.6\,/\,23.0\,/\,22.7 \\
\bottomrule
\end{tabular}
\end{table}

\subsection{A retrained EAGLE-3-style VLM drafter}
\label{sec:app:eaglevl}
\begin{table}[t]
\centering
\caption{\textbf{\method and DFlash are faster than a retrained EAGLE-3-style VLM drafter on every set.} 75K training prompts, one seed. Text rows use the text-phase checkpoints, and multimodal rows the checkpoints after the multimodal phase. Relative decode speed and AL (\%) over the EAGLE-3-style drafter, [95\% CI] for \method's speed. $^\dagger$: a post hoc split.}
\label{tab:eaglevl}
\footnotesize
\begin{tabular}{@{}lrrrr@{}}
\toprule
& \multicolumn{2}{c}{\method} & \multicolumn{2}{c}{DFlash} \\
\cmidrule(lr){2-3}\cmidrule(l){4-5}
Set & Speed & AL & Speed & AL \\
\midrule
Short text (150) & $+29.0$ [26.0, 32.4] & $+13.9$ & $+26.3$ & $+9.8$ \\
Long text, all (350) & $+72.6$ [64.9, 81.1] & $+45.0$ & $+34.3$ & $+12.3$ \\
\quad no synth.\ retrieval (300)$^\dagger$ & $+59.7$ [53.3, 66.5] & $+34.7$ & $+33.5$ & $+11.8$ \\
\quad 8K\,/\,32K\,/\,128K (70 each) & $+46.6$\,/\,$+57.7$\,/\,$+143.5$ & $+29.2$\,/\,$+36.6$\,/\,$+100.1$ & $+25.3$\,/\,$+22.0$\,/\,$+77.7$ & $+8.9$\,/\,$+4.5$\,/\,$+45.0$ \\
Long multimodal, all (216) & $+38.9$ [33.8, 44.0] & $+14.7$ & $+16.8$ & $-5.4$ \\
Four single-image sets (324) & $+15.6$ [14.1, 17.2] & $+1.3$ & $+9.0$ & $-6.0$ \\
\bottomrule
\end{tabular}
\end{table}
We retrain an EAGLE-3-style drafter that also receives the target's vision embeddings. It uses one seed and the same data, schedule and serving protocol as our 75K drafters, except that its long phase used 32,768-token sequences, because 40,960-token sequences did not fit in memory. SGLang serves it as a 7-step chain (top-$k$ 1, 8 draft tokens) with a 32K-token draft vocabulary, not as EAGLE's dynamic tree. It drafts its 7 tokens in 7 sequential passes, whereas the block drafters draft a block in one pass. \Cref{tab:eaglevl} compares it with \method and DFlash at 75K prompts.

On images, the EAGLE-3-style drafter's AL exceeds DFlash's: 2.94 against 2.79 on the long multimodal prompts and 2.82 against 2.65 on the four single-image sets. Its rounds are 13--22\% longer than \method's (a post hoc measurement).

On long text, the EAGLE-3-style drafter's AL falls from 3.08 at 8K to 2.19 at 128K, while DFlash's goes from 3.35 to 3.17. Most of \method's AL lead over the EAGLE-3-style drafter at 128K coincides with this drop. We did not test whether the shorter long phase causes it.

\subsection{Task scores}
\label{sec:app:taskscore}
\Cref{tab:taskscore} lists the task scores behind \cref{sec:app:lossless} on Qwen3.5-4B, for each drafter against autoregressive decoding on the same prompts. Prompts without a parsable answer score 0; on the LongBench v2 no-thinking and thinking sets, autoregressive decoding gives a parsable answer on 7 and 0 of 50 prompts. The long multimodal sets of \mainref{tab:main} are not scored here; \cref{sec:app:t1,sec:app:smp} give their document-QA accuracy and GovReport ROUGE-L. \method's single-set differences range from $-3.3$ to $+3.3$ points on sets of 30 to 140 prompts, and every pooled interval includes 0. On Qwen3.5-9B, over the ten multimodal sets of \cref{tab:taskscore} (814 prompts), \method's pooled difference from autoregressive decoding is $+0.1$ [$-0.9$, $+1.1$] and DFlash's is $+0.3$ [$-0.7$, $+1.4$], both after the multimodal phase; autoregressive decoding comes from separate runs, and DSpark is not scored.

\begin{table*}[!ht]
\centering
\caption{\textbf{Task scores on Qwen3.5-4B.} Score of autoregressive decoding (AR, \%) and each drafter's score minus AR (points), greedy, on the same prompts; [95\% CI] on pooled rows. Multimodal rows use the drafters after the multimodal phase. Text intervals: paired bootstrap over prompts, 2,000 draws, seed 0. Multimodal pool: per-prompt scores in $[0,1]$ across the metrics; paired bootstrap stratified by set, 10,000 draws, seed 0. --: not run or not scored. $^\ast$: DSpark scored on 11 of the 100 prompts of each starred set; its multimodal pool has 327 prompts on 7 sets. The multimodal pool reports differences only.}
\label{tab:taskscore}
\footnotesize
\begin{tabular}{@{}lrrrrr@{}}
\toprule
Set (metric) & Prompts & AR & \method & DFlash & DSpark \\
\midrule
Synthetic retrieval (score) & 50 & 84.1 & $-0.1$ & $+0.4$ & $-0.2$ \\
RULER variable tracking (score) & 50 & 16.6 & $+0.0$ & $+0.0$ & $+0.0$ \\
LongBench v2, no thinking (acc.) & 50 & 4.0 & $+0.0$ & $-4.0$ & $+4.0$ \\
LongBench v2, thinking (acc.) & 50 & 0.0 & $+0.0$ & $+2.0$ & $+0.0$ \\
Long Code Arena completion (score) & 50 & 54.0 & $+0.0$ & $+0.0$ & $+0.0$ \\
GSM8K, thinking (acc.) & 30 & 63.3 & $+3.3$ & $+6.7$ & $+6.7$ \\
MATH-500, thinking (acc.) & 30 & 30.0 & $+0.0$ & $-6.7$ & $+0.0$ \\
LongBench v2, official CoT (acc.) & 140 & 27.1 & $+1.4$ & $+2.1$ & -- \\
Text pool, without official CoT & 310 & 34.6 & $+0.3$ [$-1.7$, 2.5] & $-0.3$ [$-2.8$, 2.3] & $+1.3$ [$-1.3$, 3.5] \\
Text pool, all eight sets & 450 & 32.3 & $+0.7$ [$-1.3$, 2.6] & $+0.5$ [$-1.5$, 2.5] & -- \\
\midrule
ScienceQA-IMG (acc.) & 100 & 93.0 & $+3.0$ & $+3.0$ & $+0.0^\ast$ \\
MME (yes/no acc.) & 84 & 81.0 & $+0.0$ & $+0.0$ & $+0.0$ \\
GQA (relaxed match) & 80 & 66.2 & $+0.0$ & $+0.0$ & $+0.0$ \\
VizWiz (VQA acc.) & 80 & 63.1 & $-3.3$ & $-1.1$ & $-1.9$ \\
TextVQA (VQA acc.) & 100 & 86.4 & $-0.3$ & $+0.1$ & $+0.0^\ast$ \\
ChartQA (relaxed acc.) & 100 & 93.0 & $-2.0$ & $-2.0$ & $+0.0^\ast$ \\
Video-MME long, 128 frames (acc.) & 60 & 63.3 & $+0.0$ & $-1.7$ & -- \\
LVBench, 1,152 frames (acc.) & 32 & 50.0 & $-3.1$ & $-3.1$ & -- \\
HR-Bench 8K (acc.) & 50 & 70.0 & $+2.0$ & $+2.0$ & $+2.0$ \\
Multi-page documents, 8K--128K (ANLS) & 128 & 80.8 & $-0.4$ & $-0.2$ & -- \\
Multimodal pool & 814 & & $-0.3$ [$-1.5$, 0.9] & $-0.1$ [$-1.2$, 1.0] & $-0.2$ [$-1.6$, 1.2] \\
\bottomrule
\end{tabular}
\end{table*}

\end{document}